%% file: main.tex
\documentclass{article}

\usepackage{neo_report}
\usepackage[utf8]{inputenc}
\usepackage[T1]{fontenc}
\usepackage{hyperref}
\hypersetup{
    colorlinks=true,
    linkcolor=neoLink,
    urlcolor=neoLink,
    citecolor=neoLink,
}
\usepackage{float}
\usepackage[section]{placeins}
\usepackage{url}
\usepackage{booktabs}
\usepackage{amsfonts,amsmath,amssymb}
\usepackage{nicefrac}
\usepackage{microtype}
\usepackage{graphicx}
\usepackage{natbib}
\usepackage{xspace}
\usepackage{enumitem}
\usepackage{multirow}
\usepackage{makecell}
\usepackage{subcaption}
\usepackage{cleveref}
\usepackage{pifont}
\usepackage{tikz}
\usetikzlibrary{arrows.meta,positioning,shapes.geometric,calc,fit,backgrounds,decorations.pathreplacing,patterns}

\setlist[itemize]{leftmargin=*}
\setlist[enumerate]{leftmargin=*}
\setlist[description]{leftmargin=*}

\newcommand{\modelname}{Baram}
\newcommand{\baram}{\modelname\xspace}
\newcommand{\neo}{Neosapience\xspace}

\newif\ifinternalreport
\internalreportfalse

\title{\baram Technical Report}
\subtitle{Real-Time Audio-Driven Talking-Avatar Video Generation}
\author{Geonsu Lee$^{*}$ \quad Hyuk-Gi Lee$^{*}$ \quad Junseo Park$^{*}$ \quad Seongtae Kim$^{*}$ \quad Taewoo Kim$^{*}$ \quad Younggun Lee$^{\dagger}$ \\[4pt]
  \normalfont\neo \\
  \normalfont\texttt{\{geonsu, hglee, junseo, seongtae, taewoo, yg\}@neosapience.com} \\[2pt] %
  \normalfont\small $^{*}$Equal contribution \quad $^{\dagger}$Corresponding author %
}
\renewcommand{\shorttitle}{\baram Technical Report}
\renewcommand{\reportdate}{December 2026}

\begin{document}
\maketitle

\begin{figure}[H]
    \centering
    \includegraphics[width=\textwidth]{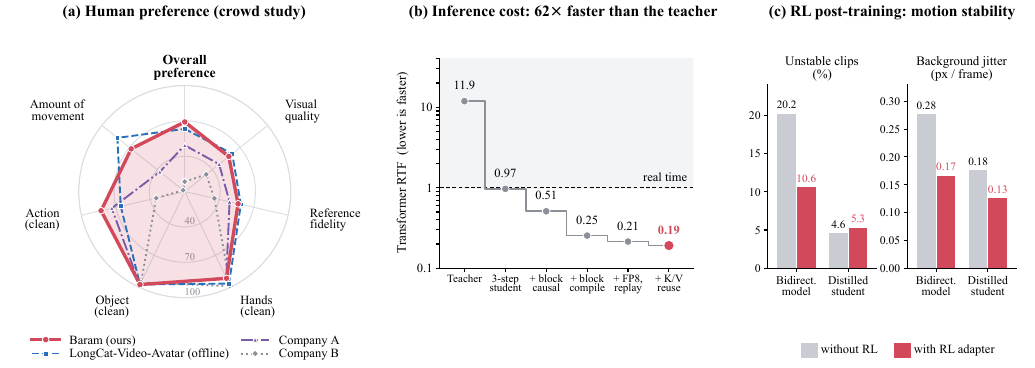}
    \caption{\baram{} at a glance. (a) Crowd win-shares (50\% is parity) and shares of appearances free of each flagged defect on 52 cases (radial scale 10--100\%; \cref{sec:human_pref}). (b) Transformer generation time per second of video on one H100 (\cref{tab:dit_optimization_ladder}). (c) Unstable clips (global motion instability above 0.8) and background jitter before and after RL on the bidirectional model and distilled student (\cref{sec:metrics,tab:rl_effect}).}
    \label{fig:benchmark_overview}
\end{figure}

\input{sections/00_abstract}
\clearpage
\tableofcontents
\clearpage

\input{sections/01_introduction}
\input{sections/02_dataset}

\input{sections/03_preprocessing}
\input{sections/04_training}
\input{sections/05_optimization}
\input{sections/06_evaluation}
\input{sections/07_results}
\input{sections/08_conclusion}
\input{sections/09_contributions}

\clearpage
\appendix
\input{sections/10_appendix}

\end{document}

%% file: sections/00_abstract.tex
\begin{abstract}
Talking avatars give conversational agents a visual presence, but their cost limits real-time deployment.
We introduce \baram, a real-time, 6.14B-parameter audio-driven talking-avatar video generator that turns one reference image, a speech track, and a text prompt into a lip-synchronized upper-body video at 480p.
\baram{} builds on a 5B-parameter diffusion transformer (\cref{sec:architecture}): the reference and the previous chunk enter through frame-replacement conditioning, speech enters through audio blocks added to every transformer block, and generation streams chunk by chunk through a block-causal three-step student obtained by self-forcing distillation.
The model is trained on 421k real clips (920 hours) curated from public, in-house, and self-collected video with the VideoSF pipeline, together with 11.2k synthetic animation clips from a human-reviewed corpus of 11.3k clips that we release (\cref{sec:dataset}).
Training proceeds in four phases: image-to-video adaptation of the backbone, an audio-conditioning stage, distillation of the bidirectional model into the causal few-step student, and reinforcement-learning post-training with identity, lip-sync, and stability rewards (\cref{sec:training}).
Two techniques improve the student without further distillation.
A reward-trained adapter reduces camera-like shake in the bidirectional model and, merged into the student, raises its identity similarity from 0.754 to 0.822 and lowers its background jitter; scheduled position updates to the cached reference keys keep 60-minute streams closer to the reference at sampled time points (LPIPS 0.272 to 0.132).
The serving stack sustains three concurrent real-time 480p streams on one GPU, measured on H100 and RTX PRO 6000 (\cref{sec:optimization}).
In a muted crowd study against one open-weight and two commercial avatar systems, raters prefer \baram{} to the two commercial real-time services (direct win-shares of 70.6\% and 89.0\%) and show no clear preference between \baram{} and the offline LongCat-Video-Avatar (47.8\%), which has $2.58\times$ the transformer parameters and, in the measured configurations, $59.4\times$ the real-time factor and remains preferred on stylized characters (\cref{sec:results}).
We release the distilled weights and the inference code for non-commercial use.

\textbf{Project page}: coming soon (demo samples, code, and weights)
\end{abstract}

%% file: sections/01_introduction.tex
\section{Introduction}
\label{sec:introduction}

Conversational agents can use talking avatars to convey speech through facial expressions, gestures, and body motion, giving users a visual counterpart in an interactive exchange. Recent audio-driven generators animate a portrait with expressive upper-body motion~\citep{yang2025infinitetalk,longcatavatar2026}, and hosted services offer real-time generation. Broader deployment requires both visual quality and efficient use of computing resources: serving many users calls for multiple concurrent streams per GPU and sustained generation over long conversations.

Audio-driven portrait animation has moved from lip-sync models that edit the mouth of an existing video to diffusion transformers that generate the whole upper body from a single image and a speech track. The best of these models produce natural head motion, gestures, and expressions, but they do so offline: high-quality diffusion models remain computationally demanding, and a bidirectional video diffusion model denoises a whole clip over tens of sampling steps, so a few seconds of video take minutes to produce, while an interactive avatar must continually generate video faster than playback. Commercial avatar services close the latency gap, but they expose neither their models nor their recipes. The gap that \baram{} targets is the combination of the two: generation that is good enough to stand next to current open-weight and commercial systems, and fast enough to be streamed as it is generated on a single GPU. Distilling a bidirectional teacher into a causal few-step student is a promising route~\citep{causvid2024,selfforcing2025,talkingmachines2025,liveavatar2025,joystreamer2025}. However, an accessible streaming system also needs training data, quality-preserving adaptation, and an efficient serving implementation. These components are difficult to study together in hosted services whose models and training procedures are proprietary. This report follows the structure of recent open technical reports~\citep{longcat2025} and describes the data, the training recipe, the inference stack, and the evaluation; we release the distilled weights, the inference code, and the reviewed synthetic animation clips, while the training code and the real training video stay private.

We develop \baram{} to reduce the computation required per stream while retaining the visual quality needed for expressive avatars. We start from a 5B backbone~\citep{wan2025}, generate at 480p, and distill the adapted model into a three-step causal student. \baram{} takes three inputs, a reference image of the character, a speech track, and a text prompt that describes the scene and the intended motion, and produces a 480$\times$832 portrait video at 25 fps in which the character speaks the audio. Generation is autoregressive over chunks: each chunk is conditioned on the reference and on the video generated before it, so the stream can continue for as long as the audio lasts. The model is a diffusion transformer with 5B backbone parameters and 1.14B audio-conditioning parameters, 6.14B in total, trained on 421k curated real clips and 11.2k synthetic animation clips, and served as a three-step causal student that generates faster than real time.

This approach raises several practical challenges. Limited stylized-character coverage in real video motivates synthetic training data; an earlier human-only student leaves mouths nearly static on selected stylized inputs (\cref{fig:human_only_failure}). The unadapted backbone exhibits camera-like shake at low resolution even without previous-chunk context (\cref{fig:shake_resolution_flow}). After audio adaptation, generated motion context can separately propagate shake across chunks (\cref{sec:stage2}). Long rollouts also require preserving reference appearance, while multi-stream serving depends on coordinating generation, caching, and decoding.

Our contributions span data, training recipe, deployment efficiency, and evaluation. Together they are an efficient streaming avatar system, two techniques that improve it without further distillation (reward post-training with adapter transfer, and scheduled reference-position updates for long streams), and resources for reproducing and extending it:

\begin{itemize}
  \item \textbf{Data at scale.} A real-video corpus of 421k clips (920 hours) drawn from public, in-house, and self-collected sources, and a synthetic animation corpus of 11.2k clips, taken from 11.3k human-reviewed clips that we release and that were curated to complement the limited stylized-character coverage of real portrait video, both produced by the VideoSF curation pipeline: face tracking, speaker and lip-sync gating, quality filtering, and caching of latents, captions, and audio features for every training window (\cref{sec:dataset,sec:preprocessing}).
  \item \textbf{Multi-stage training recipe.} Adaptation of a text-to-video backbone to portrait image-to-video generation, an audio-conditioning stage with frame-replacement conditioning and a face-weighted loss, self-forcing distillation of the bidirectional model into a block-causal three-step student, and reinforcement-learning post-training on the bidirectional model with a combined reward that penalizes optical-flow instability, whose adapter is merged into the student without further distillation: it lowers the share of unstable clips of the bidirectional model from 20.2\% to 10.6\%, and in the student it improves identity similarity and reduces background jitter, but does not lower the student's share of unstable clips (\cref{sec:training,sec:rl_effect}).
  \item \textbf{Real-time inference.} A serving stack for the causal student that coordinates low-precision transformer inference, cache reuse across denoising steps, a shared quantized decoder, and scheduling-overhead removal, so that causal distillation and these inference optimizations enable three concurrent real-time 480p streams per GPU, measured on H100 and RTX PRO 6000; scheduled rotary-position updates to the cached reference keys, the periodic recovery of the reference position, improve reference similarity at sampled time points over 60-minute streams, the illustrated recovery snapshots remain free of the background artifacts seen with fixed positions, and the reference and prompt can be swapped mid-stream, verified as a state update, to change expression (\cref{sec:optimization}). %
  \item \textbf{Evaluation.} An action-prompt evaluation set of 282 cases over 190 reference images, automatic metrics for lip sync, identity, image quality, and motion stability, and a crowd preference study against LongCat-Video-Avatar and two commercial services (\cref{sec:evaluation,sec:results}).
\end{itemize}

\baram{} serves three concurrent streams on one H100 at a generation-and-decoding real-time factor (RTF) of 0.896, with three-stream serving also measured on an RTX PRO 6000. In the measured H100 configurations, LongCat-Video-Avatar uses $2.58\times$ as many transformer parameters and has a $59.4\times$ higher RTF; the clip workloads differ. \baram{} obtains a 47.8\% direct visual win-share against it (95\% confidence interval (CI): 35.3--60.3), and raters prefer \baram{} to both hosted services (\cref{sec:human_pref}). On stylized characters, however, raters prefer LongCat-Video-Avatar (direct win-share 33.3\%; 95\% CI: 19.0--48.3). These results establish an efficient, reusable starting point for research on expressive streaming avatars.

\paragraph{Related work.}
Offline audio-driven avatar generators use large video diffusion transformers with tens of sampling steps~\citep{yang2025infinitetalk,longcatavatar2026}. CausVid~\citep{causvid2024} and Self Forcing~\citep{selfforcing2025} use distribution matching distillation~\citep{dmd2024,dmd2_2024} to convert bidirectional teachers into autoregressive few-step students. Talking Machines~\citep{talkingmachines2025}, LiveAvatar~\citep{liveavatar2025}, and JoyStreamer~\citep{joystreamer2025} apply this approach to avatars. We adopt this established approach and focus on complementary data, post-training, and inference methods. Reward-based post-training has been applied to video generators~\citep{videoalign2025,flowgrpo2025} and avatar models~\citep{longcatavatar2026}. We study low-resolution shake and adapter transfer from a bidirectional model to its distilled student.

\begin{figure}[htbp]
  \centering
  \resizebox{\textwidth}{!}{\input{figs/tikz_system_overview}}
  \caption{System overview of \baram. A reference image, speech audio, and a text prompt condition a diffusion transformer that generates video autoregressively. The bidirectional model of Stages 1--2 generates 45-frame chunks of 12 latents by frame replacement: latent 0 is the clean reference and latents 1--2 are motion latents re-encoded from the previous chunk (\cref{sec:architecture}). The deployed three-step student generates blocks of three latents causally and attends to a cached reference sink and the preceding block (\cref{sec:distillation}). Inputs and output frames are from one benchmark case.} %
  \label{fig:system_overview}
\end{figure}
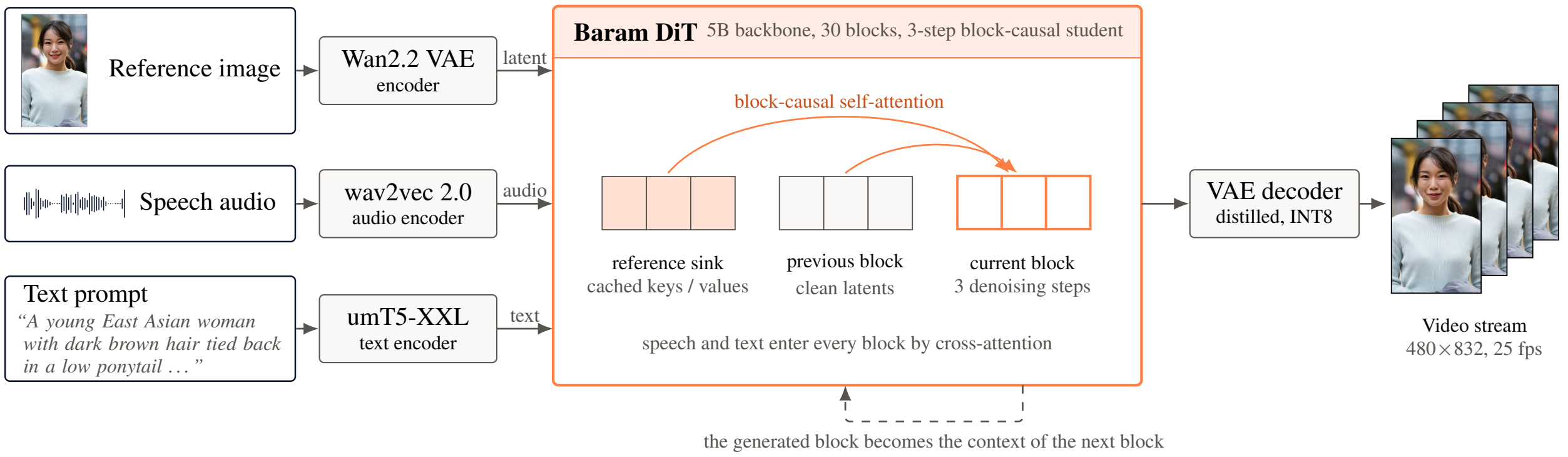

\begin{takeaway}
A 5B-class diffusion transformer, adapted to speech in two stages and distilled into a three-step causal student, streams 480p portrait video faster than real time, three streams per GPU. With the RL adapter merged, the student is level with its bidirectional teacher on Sync-C and above it on identity similarity in \cref{tab:main_results}, where the two are measured on different inference paths. In the crowd study raters prefer it to two commercial real-time services and show no clear preference between it and an offline model with a $59.4\times$ higher real-time factor, which remains preferred on stylized characters (\cref{sec:human_pref}).
\end{takeaway}

%% file: figs/tikz_system_overview.tex
\begin{tikzpicture}[x=1mm, y=1mm, font=\footnotesize, >={Latex[length=1.9mm, width=1.5mm]},
  card/.style={draw=neoPrimary, line width=0.55pt, rounded corners=1.6pt, fill=white, inner sep=0pt},
  enc/.style={draw=neoMuted, line width=0.45pt, rounded corners=1.6pt, fill=neoSurface, minimum width=22mm, minimum height=8.4mm, inner sep=0pt, align=center},
  flow/.style={->, line width=0.6pt, color=neoMuted},
  port/.style={font=\scriptsize, color=neoMuted, inner sep=1pt},
  cell/.style={draw=neoMuted, line width=0.4pt, minimum width=5.5mm, minimum height=6.6mm, inner sep=0pt, anchor=south west, font=\scriptsize},
  capt/.style={font=\scriptsize, color=neoInk, align=center, inner sep=0pt},
  thumb/.style={inner sep=0pt, draw=neoPrimary, line width=0.4pt}]

  \node[card, minimum width=36mm, minimum height=15.6mm] (img) at (18, 37) {};
  \node[thumb] at (6.1, 37) {\includegraphics[width=8.0mm]{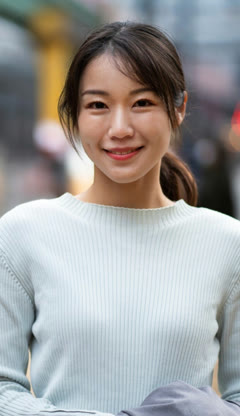}};
  \node[anchor=west, inner sep=0pt] at (12.8, 37) {Reference image};

  \node[card, minimum width=36mm, minimum height=9.4mm] (aud) at (18, 20.5) {};
  \node[inner sep=0pt] at (8.6, 20.5) {\includegraphics[width=13mm]{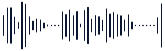}};
  \node[anchor=west, inner sep=0pt] at (16.6, 20.5) {Speech audio};

  \node[card, minimum width=36mm, minimum height=13mm] (txt) at (18, 5) {};
  \node[anchor=west, inner sep=0pt] at (2.2, 9.0) {Text prompt};
  \node[anchor=north west, inner sep=0pt, text width=32mm, font=\scriptsize\itshape, color=neoMuted, align=left] at (2.2, 6.9)
    {``A young East Asian woman with dark brown hair tied back in a low ponytail \dots''};

  \node[enc] (vae) at (50, 37)   {Wan2.2 VAE\\[-1.5pt]{\scriptsize encoder}};
  \node[enc] (w2v) at (50, 20.5) {wav2vec 2.0\\[-1.5pt]{\scriptsize audio encoder}};
  \node[enc] (t5)  at (50, 5)    {umT5-XXL\\[-1.5pt]{\scriptsize text encoder}};
  \foreach \a/\b in {img/vae, aud/w2v, txt/t5} \draw[flow] (\a.east) -- (\b.west);

  \fill[white] (68, -2) rectangle (141, 45);
  \fill[neoAccent!14, rounded corners=1.8pt] (68, 38.6) rectangle (141, 45);
  \fill[neoAccent!14] (68, 38.6) rectangle (141, 40.5);
  \draw[neoAccent, line width=0.95pt, rounded corners=1.8pt] (68, -2) rectangle (141, 45);
  \draw[neoAccent, line width=0.5pt] (68, 38.6) -- (141, 38.6);
  \node[anchor=west, inner sep=0pt] at (70.5, 41.8) {\textbf{\baram{} DiT}};
  \node[anchor=east, inner sep=0pt, font=\scriptsize, color=neoMuted] at (138.8, 41.8) {5B backbone, 30 blocks, 3-step block-causal student};

  \foreach \i in {0,1,2} {
    \node[cell, fill=neoAccent!24] at (74+5.5*\i, 17.2) {};
    \node[cell, fill=neoSurface]   at (96+5.5*\i, 17.2) {};
    \node[cell, fill=white, draw=neoAccent, line width=0.85pt] at (118+5.5*\i, 17.2) {};
  }
  \node[capt] at (82.25, 13.2)  {reference sink};
  \node[capt, color=neoMuted] at (82.25, 10.1)  {cached keys / values};
  \node[capt] at (104.25, 13.2) {previous block};
  \node[capt, color=neoMuted] at (104.25, 10.1) {clean latents};
  \node[capt] at (126.25, 13.2) {current block};
  \node[capt, color=neoMuted] at (126.25, 10.1) {3 denoising steps};
  \draw[->, neoAccent, line width=0.6pt] (82.25, 24.3) .. controls (90, 33.4) and (116, 33.4) .. (124.6, 24.3);
  \draw[->, neoAccent, line width=0.6pt] (104.25, 24.3) .. controls (110, 28.8) and (120, 28.8) .. (125.6, 24.3);
  \node[capt, color=neoLink] at (103.5, 33.2) {block-causal self-attention};
  \node[capt, color=neoMuted] at (104.5, 3.0) {speech and text enter every block by cross-attention};

  \draw[flow] (vae.east) -- (68, 37);
  \draw[flow] (w2v.east) -- (68, 20.5);
  \draw[flow] (t5.east)  -- (68, 5);
  \node[port, anchor=south] at (64.5, 37.4)   {latent};
  \node[port, anchor=south] at (64.5, 20.9) {audio};
  \node[port, anchor=south] at (64.5, 5.4)    {text};

  \node[enc, minimum width=21mm] (dec) at (157.5, 20.5) {VAE decoder\\[-1.5pt]{\scriptsize distilled, INT8}};
  \draw[flow] (141, 20.5) -- (dec.west);
  \foreach \i/\dx/\dy in {4/9.6/6.6, 3/6.4/4.4, 2/3.2/2.2, 1/0/0} {
    \node[inner sep=0pt, anchor=south west] (f\i) at (172+\dx, 9.4+\dy) {\includegraphics[width=11mm]{figs/overview/frame_\i}};
    \draw[black, line width=0.4pt] (f\i.south west) rectangle (f\i.north east);
  }
  \draw[flow] (dec.east) -- (171.4, 20.5);
  \node[capt] at (182.3, 5.4) {Video stream};
  \node[capt, color=neoMuted] at (182.3, 2.3) {480$\times$832, 25 fps};

  \draw[->, dashed, line width=0.6pt, color=neoMuted, rounded corners=1.5pt] (126.25, -2) -- (126.25, -6.5) -- (104.25, -6.5) -- (104.25, -2);
  \node[capt, color=neoMuted] at (115.25, -9.2) {the generated block becomes the context of the next block};
\end{tikzpicture}

%% file: sections/02_dataset.tex
\section{Dataset}
\label{sec:dataset}

\baram is trained on two kinds of video. The first is a real-video corpus assembled from three groups of sources: 16 public talking-face and speech-video datasets, 8 in-house studio recordings, and self-collected video, which we count as one source (\cref{sec:data_real}). %
The second is a synthetic animation corpus of stylized characters, generated with an open-weight audio-driven video model and screened by hand (\cref{sec:data_synthetic}). Every source passes through the same curation pipeline, VideoSF (\cref{sec:preprocessing}), which cuts raw video into single-speaker, lip-synchronized, face-anchored clips of up to 15 seconds and stores per-clip quality scores; for the synthetic clips a few of its stages are replaced or skipped (\cref{sec:latents}). After the final selection the real-video corpus contributes 421k clips (920 hours), selected from the 5{,}580 hours of clips that pipeline Jobs A--C produced from these 25 sources (\cref{tab:retention}); the separately generated animation corpus contributes 11.2k clips (30 hours). These figures describe the rebuilt catalog used from the second part of Stage 1 on; the first part of Stage 1 used 232k captioned windows (23.2k clips from 19 of the sources) of an earlier catalog built before the re-extraction (\cref{sec:data_phases}). %
Animation clips are oversampled in the second part of Stage 1 (\cref{sec:stage1}), where they account for 17.6\% of the samples although they are under 3\% of the unique clips. %
All training inputs are 480$\times$832 portrait video at 25 fps with structured text captions (\cref{sec:data_captions}). The evaluation set is described in \cref{sec:data_eval_sets}.

None of the real video is redistributed. What we release are the distilled weights and the inference code, for non-commercial use, and the reviewed synthetic clips of \cref{sec:data_synthetic}. %

\subsection{Real-Video Corpus}
\label{sec:data_real}

\paragraph{Source groups.}
The real-video corpus draws on three groups of sources, summarized in \cref{tab:data_sources}; \cref{fig:dataset_composition} (left) shows the training hours of the largest sources. %
\begin{itemize}
  \item \textbf{Public talking-face and speech-video datasets (16).} Talking-head and interview corpora, including VFHQ~\citep{xie2022vfhq}, CelebV-HQ~\citep{zhu2022celebvhq}, TalkingHead-1KH~\citep{wang2021talkinghead}, HDTF~\citep{zhang2021hdtf}, MultiTalk~\citep{sungbin2024multitalk}, and Lip2Wav~\citep{prajwal2020lip2wav}; studio corpora of consented participants and actors, including Casual Conversations v2~\citep{porgali2023ccv2}, MEAD~\citep{wang2020mead}, and RAVDESS~\citep{livingstone2018ravdess}; three Korean audio-visual speech corpora (lip-reading, emotional speech, and conversational speech) provided through AI~Hub by the National Information Society Agency of Korea; the Korean Election Broadcast Addresses dataset (KoEBA)~\citep{hwang2023discohead}; the presidential weekly-address footage of \citet{suwajanakorn2017obama}; PKU-KWS~\citep{li2023pkukws}, a Mandarin audio-visual keyword-spotting corpus; and the small Error-Concealed Video Dataset (ECVD)~\citep{kazemi2020ecvd}. Together they cover Korean, English, Chinese, Arabic, and several European languages. Most are single-shot studio or interview recordings with one visible speaker; the five collected from the web are processed as in-the-wild material (\cref{sec:avsync}). %
  \item \textbf{In-house studio recordings (8).} Recordings of professional performers made for this and earlier avatar projects in our own and partner studios, on a fixed camera with controlled lighting, including scripted emotional speech and custom-character sessions. They are mostly Korean, with some English. %
  \item \textbf{Self-collected video.} Video that we collected ourselves between 2021 and 2024 for this and earlier projects, mostly conversational and performance content in English and Korean. A 2024 collection campaign gathered 143k hours of candidate material, of which the 55.6k hours with the best predicted yield were retained for processing (\cref{tab:retention}). %
\end{itemize}

\begin{table}[htbp]
  \centering
  \caption{Composition of the \baram training corpus by source group after final selection through the metadata-catalog query (\cref{sec:catalog_gate}). Clips are unique clips before the per-epoch window sampling of \cref{sec:latents}; hours are clip durations at 25 fps; the sample share is that of the second part of Stage 1 (\cref{sec:stage1}), which oversamples the animation clips and, like every phase except the distillation pairs, leaves out MEAD (\cref{tab:phase_data}). Totals and shares are computed before rounding, so the rounded rows need not sum to the totals.} %
  \label{tab:data_sources}
  \begin{tabular}{lrrrr}
    \toprule
    \textbf{Source group} & \textbf{Sources} & \textbf{Clips} & \textbf{Hours} & \textbf{Sample share (\%)} \\
    \midrule
    Public talking-face and speech-video datasets & 16 & 215k  & 498 & 41.9 \\ %
    In-house studio recordings                     & 8  & 10.8k & 41  & 2.1 \\  %
    Self-collected video                           & 1  & 196k  & 382 & 38.4 \\ %
    \midrule
    Real video, subtotal                           & 25 & 421k  & 920 & 82.4 \\ %
    Synthetic animation (\cref{sec:data_synthetic}), oversampled & 1 & 11.2k & 30 & 17.6 \\ %
    \midrule
    \textbf{Total} & 26 & 433k & 950 & 100 \\ %
    \bottomrule
  \end{tabular}
\end{table}

\begin{figure}[htbp]
  \centering
  \includegraphics[width=0.95\textwidth]{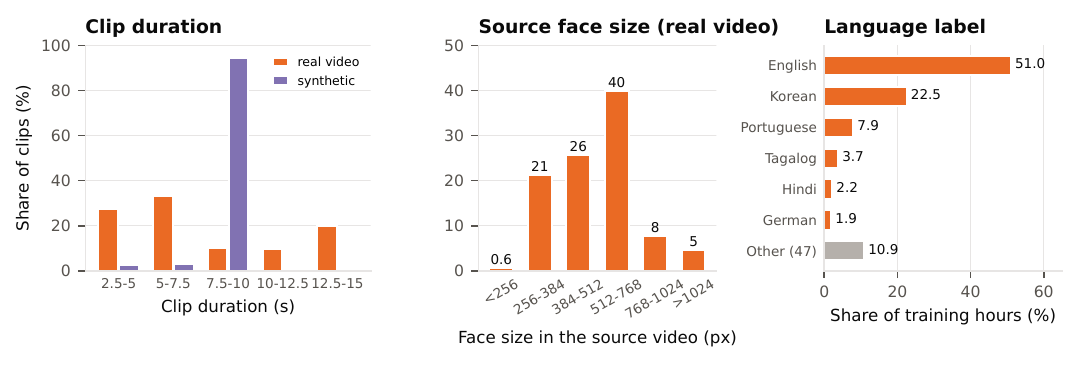}
  \caption{Statistics of the selected training corpus (unique clips): share of clips by duration for real video and synthetic animation (left), share of real-video clips by the size of the face in the source video (middle), and share of training hours by language label (right).} %
  \label{fig:corpus_statistics}
\end{figure}

\paragraph{Languages.}
The spoken language of every clip is recorded, either from dataset metadata or by automatic spoken-language identification (\cref{sec:avsync}), and, for real video, the language determines the sync threshold applied during filtering and final selection (\cref{sec:avsync,sec:catalog_gate}). By catalog language label, English accounts for 51.0\% of the training hours and Korean for 22.5\%; Portuguese (7.9\%), Tagalog, Hindi, German, Ukrainian, and Spanish follow, and the automatic identification assigns a long tail of some forty further languages to the remaining hours. \Cref{fig:corpus_statistics} summarizes the corpus that survives selection: hours are concentrated in a handful of large sources, most clips are short, and the source faces span a wide range of sizes. %

\subsection{Synthetic Animation Corpus}
\label{sec:data_synthetic}

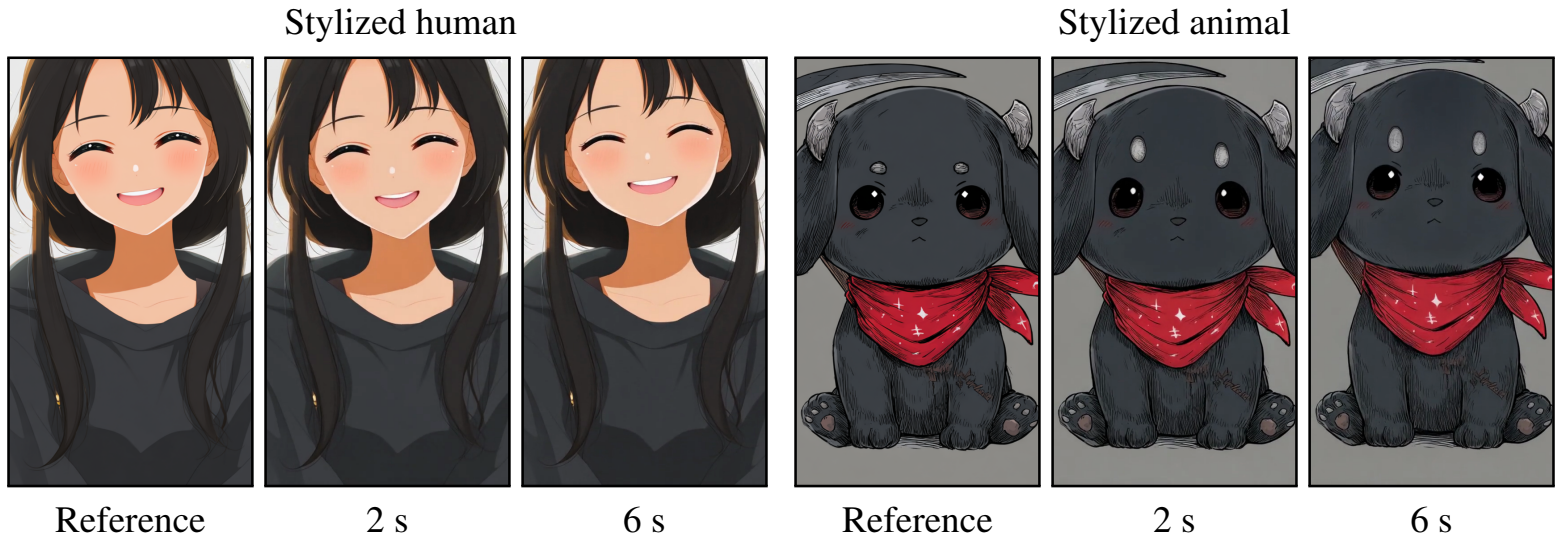
\begin{figure}[htbp]
  \centering
  \begin{minipage}{0.62\textwidth}
    \centering
    \input{figs/legacy540_stylized_snapshots.tex}
  \end{minipage}
  \caption{Failure of a model trained without stylized data. An earlier 540p causal student, adapted and distilled using human videos only, leaves mouths nearly static in two selected speech-conditioned stylized cases (references and frames at 2 and 6\,s). This is not a controlled synthetic-data ablation.}
  \label{fig:human_only_failure}
\end{figure}

Animated and stylized characters are a first-class use case for \baram, but real video offers only limited coverage of them, and animated footage with reliable lip sync is scarce. An earlier 540p causal student, adapted and distilled using human videos only, leaves mouths nearly static on selected stylized inputs (\cref{fig:human_only_failure}). We therefore built a synthetic corpus with an end-to-end generation pipeline. About 7.8k stylized character images (anime, cartoon, and art-style avatars), screened by eye from a pool of about 8k, are captioned with Qwen3-VL-8B-Instruct~\citep{qwen3vl2025}, paired with speech, and animated with the open-weight audio-driven video generator LongCat-Video-Avatar~1.5~\citep{longcatvideo2025,longcatavatar2026}. The driving speech is recorded human speech, not synthesized: excerpts from nine public speech corpora released under CC~BY or CC0 licenses, in English, Korean, German, French, Dutch, Spanish, Italian, Portuguese, and Polish, of which about ten seconds remain in each clip, each excerpt used at most once. The generator runs with an INT8 transformer and a distillation LoRA, eight sampling steps without classifier-free guidance, at $736\times1248$ and 25~fps; each clip is generated for 13.32~s and its first 3.32~s are cut, because the character can shift from the reference at the start of the first segment. %

The prompt joins a fixed static-camera instruction, the caption, and one of two motion sentences (``The character speaks animatedly with expressive movements.'' or ``The character speaks calmly with minimal movement.''); each image is animated once with each, which gives 15.5k ten-second clips.  %

\begin{figure}[htbp]
  \centering
  \includegraphics[width=0.95\textwidth]{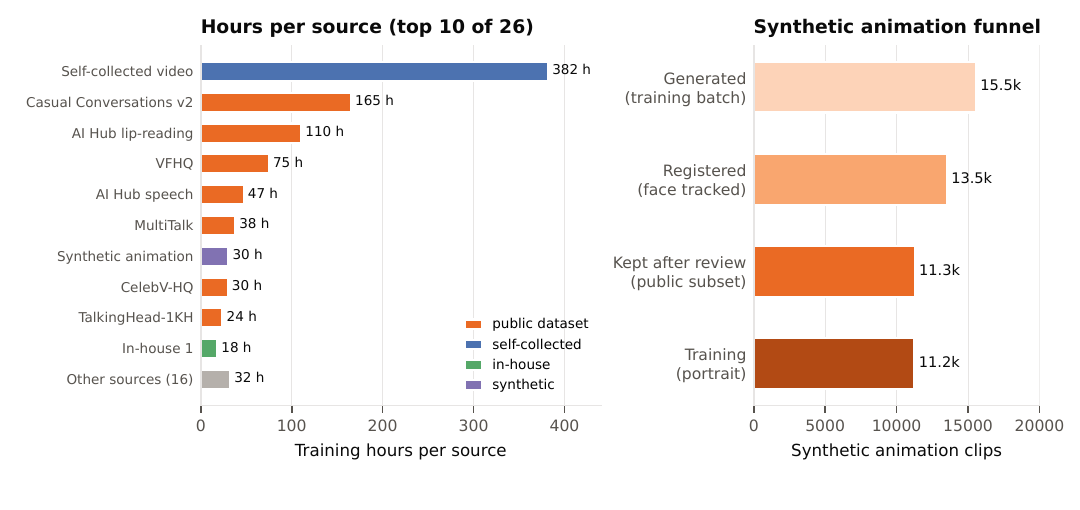}
  \caption{Training hours per source for the 10 largest sources, with the remaining 16 pooled (left; public datasets named, other sources labeled by group), and the funnel of the synthetic animation corpus (right): generated clips, clips registered after face tracking, clips kept after automatic flags and human review (the public subset), and the portrait-format clips that enter training.} %
  \label{fig:dataset_composition}
\end{figure}

The generated clips pass through VideoSF like real video, with the changes listed in \cref{sec:latents}. After face tracking, 13.5k of the 15.5k generated clips were registered in the catalog; the automatic motion and on-screen-text flags, computed as for real video, excluded 1{,}880 of them, leaving 11.6k for human review. Because automatic face analysis, face counting in particular, is unreliable on stylized characters, every one of these clips was reviewed by a person, who flagged clips whose character drifted from the reference identity or that showed on-screen text; 11.3k clips passed. The reviewer also flagged about 2{,}100 clips whose model-predicted facial landmarks were wrong. The flag is not used for selection: the 1{,}986 flagged clips in the training set are trained like any other clip in Stage 1, which uses no face mask, and in Stage 2 their audio mask is replaced by the all-ones mask of \cref{sec:architecture}, while the face-weighted loss of \cref{sec:stage2} still takes the face box from their landmarks. The 11.2k clips that fit the portrait format (30 hours) form the animation corpus, which the second part of Stage 1 oversamples (\cref{tab:phase_data}); \cref{fig:dataset_composition} (right) shows the funnel. %

Audio-enabled comparisons of a model trained on human video only with the final model, on stylized cases of the evaluation set, are described in \cref{sec:additional_qualitative} (\cref{fig:synthetic_comparison}); they show differences in speech articulation and body motion that still frames do not convey.

The 11.3k clips that passed review (30 hours, 6{,}487 reference images, 1280$\times$1280 with letterbox padding, 25 fps) were released under the Apache-2.0 license as \texttt{neosapience/TA2.0\_animation\_dataset} on Hugging Face, with per-corpus attribution of the driving speech. %

\subsection{Captions}
\label{sec:data_captions}

Every cached training window carries a text caption produced by Qwen3-VL~\citep{qwen3vl2025} in a single pass from sixteen frames of the window, taken after the crop and the augmentation of \cref{sec:latents} so that the caption describes exactly the view the model is trained on. A fixed seven-field template, [Subject] [Body motion] [Head] [Expression] [Hand] [Object] [Scene], with a controlled vocabulary for emotion and motion, makes every caption name the speaker's appearance, upper-body and head motion, facial expression, hand activity, hand-held objects, and background in the same order, as one paragraph (the template asks for 100 to 200 words). The paragraph is encoded once with the text encoder of the backbone (\cref{sec:architecture}) and stored next to the window's latents (\cref{sec:latents}), so neither the captioner nor the text encoder runs during training. The same model and template describe the reference images of the evaluation set, and each test prompt joins that description with a fixed action sentence (\cref{sec:benchmarks}), so test prompts share the descriptive structure of the training captions. A separate GPT-4o~\citep{openai2024gpt4o} recipe (a structured description followed by a fluent rewrite) captions the reference images of the lip-sync check that selects the Stage 2 checkpoint (\cref{sec:stage2}). These are 31 portraits, 26 of which are the original portraits of the evaluation set (\cref{sec:data_eval_sets}). %

\subsection{Training Data per Phase}
\label{sec:data_phases}

\Cref{tab:phase_data} lists the data that each training phase reads. Every phase reads cached windows (\cref{sec:latents}), so the reference frame, the speech and the caption of a sample always come from the same 45-frame window. The first part of Stage 1 used an earlier catalog: 232k captioned windows, about ten per clip, of 23.2k real clips from 19 of the 25 sources. Every later phase reads the rebuilt catalog, that is, the corpus of \cref{tab:data_sources}, which holds four windows per clip and includes the animation corpus. Every phase except the ODE regression of distillation leaves MEAD out of its dataset list, so MEAD enters training only through those pairs. Apart from these 4{,}000 fixed teacher trajectories, distillation and RL add no data of their own: their training samples are rollouts that the model generates from catalog conditions. %

\begin{table}[htbp]
  \centering
  \caption{Training data of each phase; ODE regression and distribution matching distillation (DMD) are the two parts of distillation (\cref{sec:distillation}). Windows are cached 45-frame training samples (\cref{sec:latents}); in the rollout phases a window supplies the reference frame, speech and caption that condition the rollout. Real sources are counted as in \cref{tab:data_sources}: every phase on the rebuilt catalog except the ODE regression reads all of them but MEAD (243 clips), that is 1.73M windows of 432k clips, and the ODE pairs come from 24 sources: they include MEAD but hold no pair from the AI Hub emotional-speech set, whose two clips were not drawn. Animation is the share of the samples, or of the pairs for the ODE regression.}
  \label{tab:phase_data}
  \small
  \begin{tabular}{@{}l>{\raggedright\arraybackslash}p{0.33\linewidth}cc>{\raggedright\arraybackslash}p{0.21\linewidth}@{}}
    \toprule
    \textbf{Phase} & \textbf{Data} & \textbf{Real sources} & \textbf{Animation} & \textbf{Sampling} \\
    \midrule
    Stage 1, first part  & First catalog: 232k windows of 23.2k clips          & 19 & none     & uniform \\
    Stage 1, second part & Rebuilt catalog                                      & 24 & 17.6\%   & animation oversampled \\
    Stage 2              & Rebuilt catalog                                      & 24 & 2.6\%    & uniform \\
    ODE regression       & 4{,}000 teacher trajectories on catalog conditions  & 24 & 50\%     & half animation, rest even over datasets \\ %
    DMD                  & Student rollouts on catalog conditions               & 24 & 2.6\%    & uniform \\
    RL                   & Policy rollouts on catalog conditions                & 24 & 2.6\%    & uniform, redrawn every epoch \\
    \bottomrule
  \end{tabular}
\end{table}

\paragraph{Monitoring and selection data.}
Checkpoints are monitored or selected on small fixed sets. Stage 1 tracks a loss on 1{,}812 clips, 1{,}788 of which are also training clips (\cref{sec:stage1}); Stage 2 selects by lip sync on 31 portraits, 26 of which are the original portraits of the evaluation set (\cref{sec:data_eval_sets}), with synthetic speech and separately written captions (\cref{sec:stage2}); and the RL checkpoint is selected on 48 windows of real video drawn from the rebuilt catalog itself, from all three source groups (\cref{sec:rl}). The evaluation set thus shares its original portraits with the Stage 2 selection, but no training phase reads it, and no test case is built from a catalog window: its references are still images, its speech is synthesized, and its prompts are written for the test. We did not check whether identities in the training clips overlap with those of the evaluation references. %

\subsection{Evaluation Set}
\label{sec:data_eval_sets}

The evaluation set is an action-prompt set of 190 reference images (26 original portraits, four outfit variants and two object variants of each, and eight animal characters) and 282 (reference, action) test cases; \cref{sec:benchmarks} describes its construction and composition. The outfit variants draw from a shared pool of styles so that no style is tied to one ethnicity, and all variants were produced with an image-editing model and reviewed in two rounds. The prompts are written with the training caption template (\cref{sec:data_captions}). When the set was built, a second vision-language model, Gemini~2.5~Flash, compared the prompts with their images, and we corrected every prompt that it marked as wrong; the expressive-talking prompts were added afterwards and were not part of this check. %

%% file: figs/legacy540_stylized_snapshots.tex
{\setlength{\fboxsep}{0pt}\setlength{\fboxrule}{0.00164726\linewidth}\color{black}
\begin{tabular}{@{}c@{\hspace{2pt}}c@{\hspace{2pt}}c@{\hspace{5pt}}c@{\hspace{2pt}}c@{\hspace{2pt}}c@{}}
\multicolumn{3}{c}{\scriptsize Stylized human} & \multicolumn{3}{c}{\scriptsize Stylized animal}\\[1pt]
\fbox{\includegraphics[width=\dimexpr(\linewidth-13pt)/6-2\fboxrule\relax]{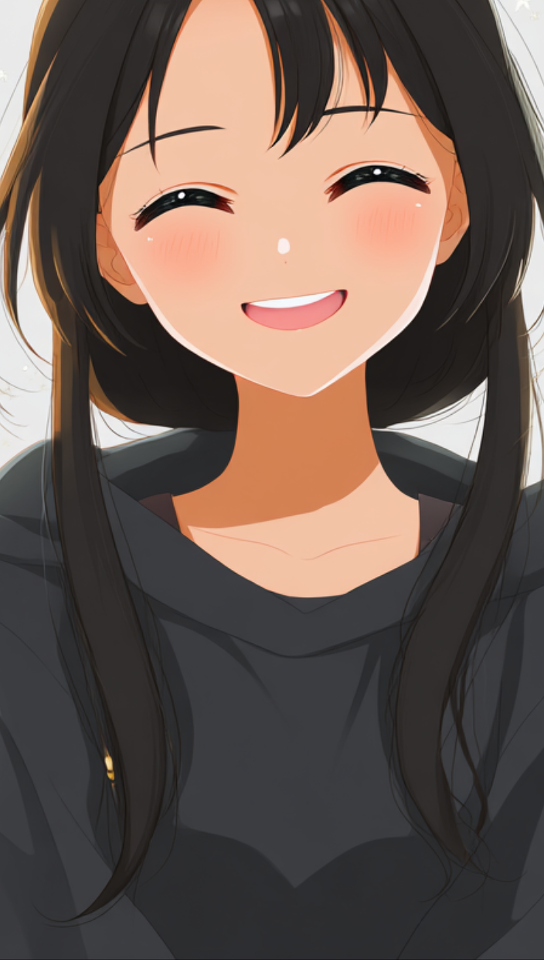}} & \fbox{\includegraphics[width=\dimexpr(\linewidth-13pt)/6-2\fboxrule\relax]{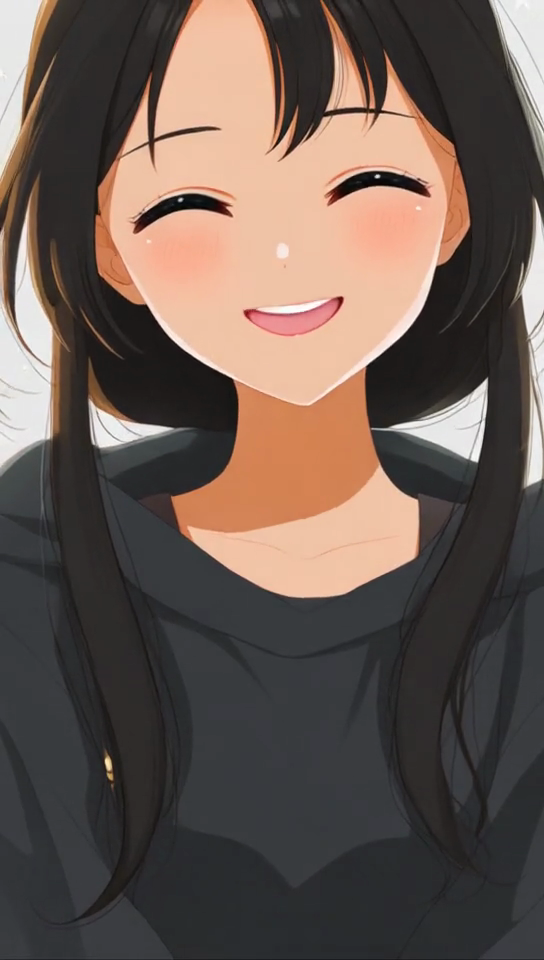}} & \fbox{\includegraphics[width=\dimexpr(\linewidth-13pt)/6-2\fboxrule\relax]{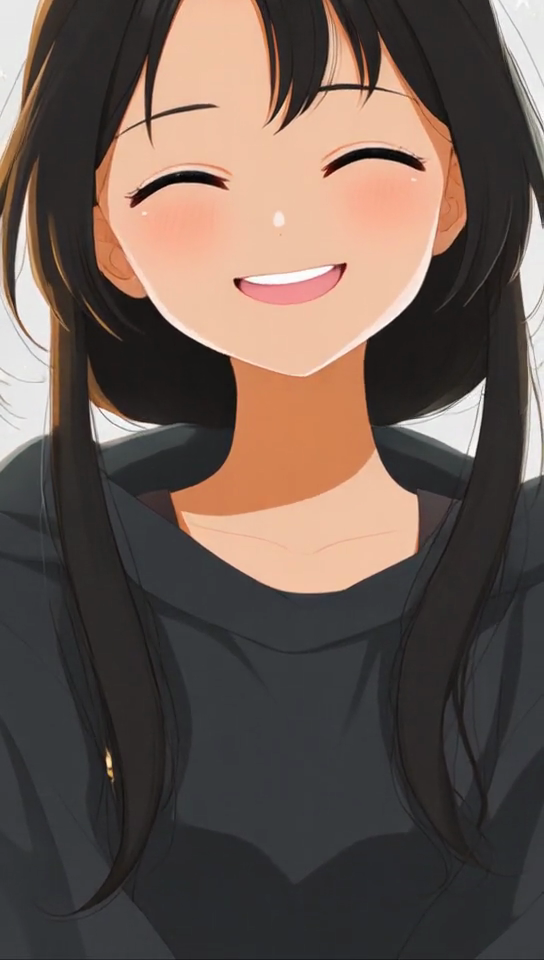}} & \fbox{\includegraphics[width=\dimexpr(\linewidth-13pt)/6-2\fboxrule\relax]{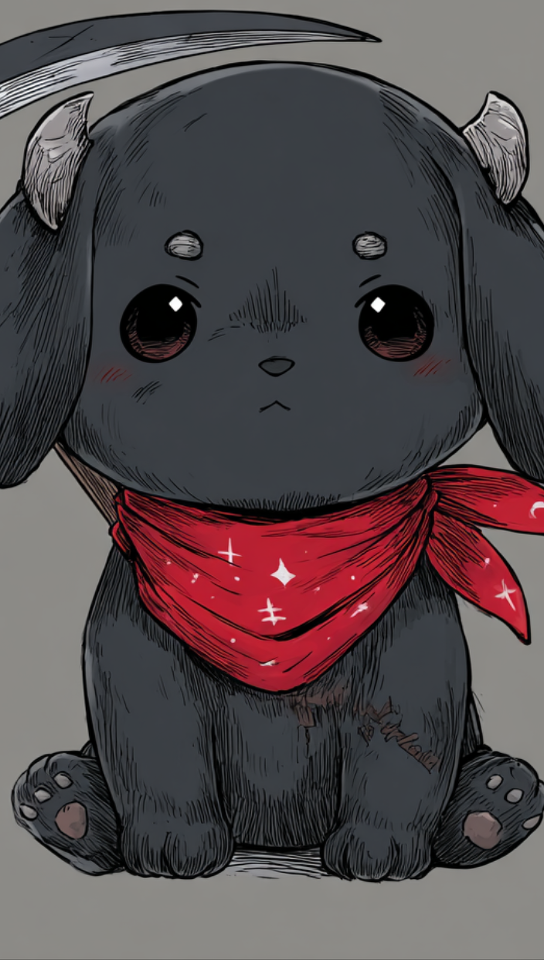}} & \fbox{\includegraphics[width=\dimexpr(\linewidth-13pt)/6-2\fboxrule\relax]{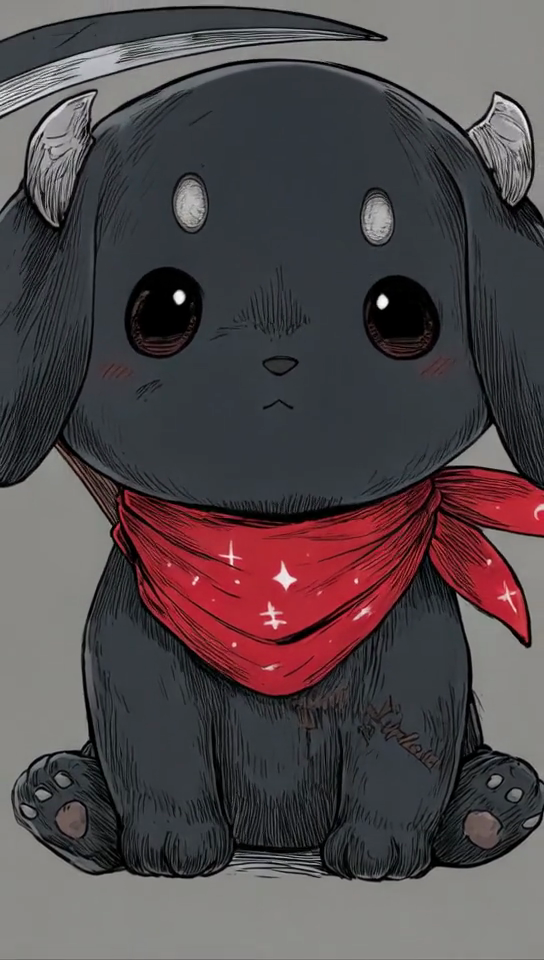}} & \fbox{\includegraphics[width=\dimexpr(\linewidth-13pt)/6-2\fboxrule\relax]{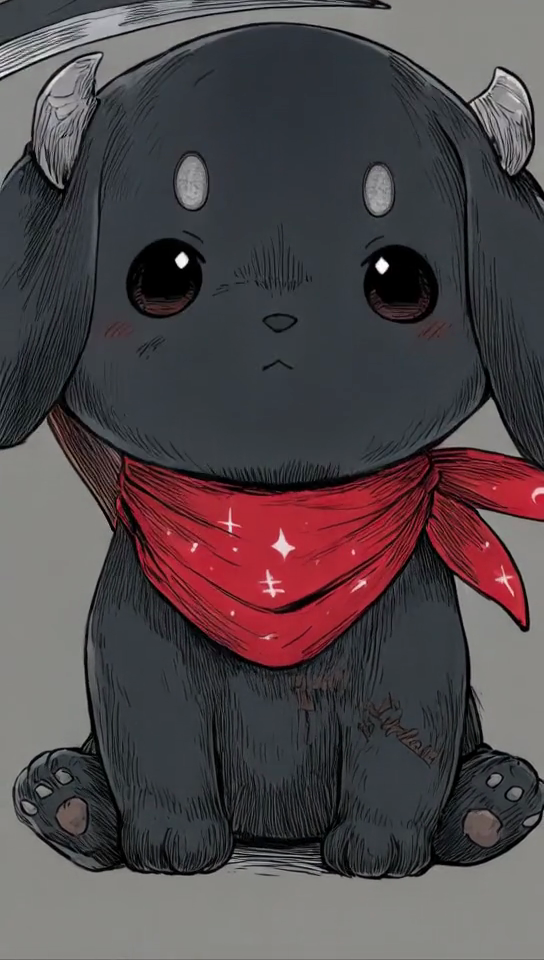}}\\[-2pt]
{\scriptsize Reference} & {\scriptsize 2 s} & {\scriptsize 6 s} & {\scriptsize Reference} & {\scriptsize 2 s} & {\scriptsize 6 s}
\end{tabular}
}

%% file: sections/03_preprocessing.tex
\section{Data Preprocessing}
\label{sec:preprocessing}

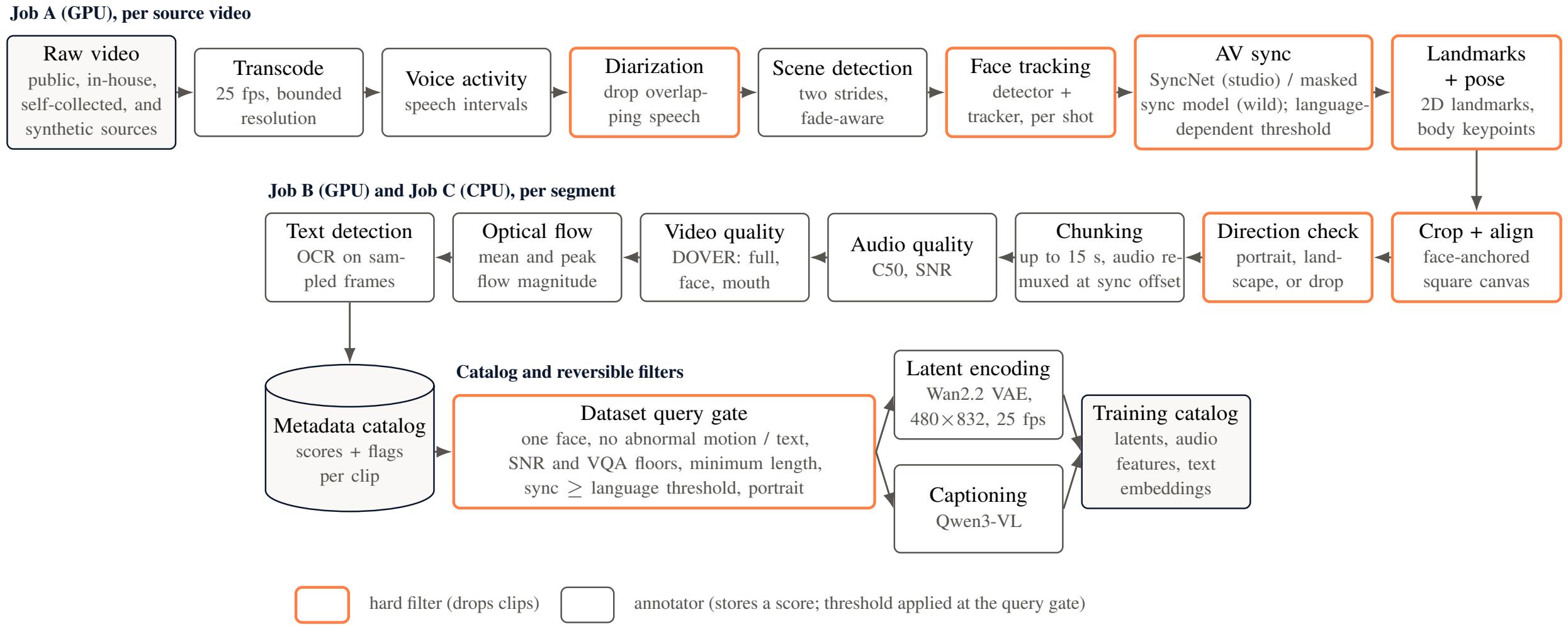
\begin{figure}[htbp]
  \centering
  \resizebox{\textwidth}{!}{\input{figs/tikz_data_pipeline}}
  \caption{VideoSF preprocessing pipeline. Job A runs once per source video, Job B once per diarized speech segment, and Job C adds text detection on CPU. Orange boxes discard material inline; grey boxes store a score that the dataset query applies later. Scores land in a metadata catalog, the training set is selected by a query, and latent encoding and captioning run as separate jobs on the selected clips. Synthetic animation clips enter at the face-tracking stage with the detector substitutions described in \cref{sec:latents}. Stage names are those of the pipeline release used for training; per-stage settings are omitted.}
  \label{fig:data_pipeline}
\end{figure}

All training video is produced by VideoSF, our in-house curation pipeline. Its job is to turn raw, unconstrained video into clips that a talking-avatar model can learn from: one visible speaker whose voice is the audio track, lips in sync with that voice, a stable face-anchored framing from a fixed camera, and a bounded duration of up to 15 seconds, with every clip annotated by quality scores. Two design rules shaped it. First, only the checks needed to construct a valid clip run inline: speech segmentation, face tracking, the audio-visual sync check (\cref{sec:avsync}), and the landmark-based crop check (\cref{sec:crop}). Every quality criterion, such as audio quality, video quality, motion, on-screen text, and face count, is instead stored as a score or flag in a per-clip metadata catalog and applied later as a query (\cref{sec:catalog_gate}), so the training set can be re-cut without re-running the pipeline. Second, the pipeline is split into three jobs by unit of work and hardware (\cref{fig:data_pipeline}): Job A runs once per source video on GPU and produces sync-filtered fragments with landmarks and pose, Job B turns the fragments of each segment into cropped clips with quality scores on GPU, and Job C adds text detection on CPU. The release used for \baram kept the stage structure and thresholds of the previous release and re-extracted the previously gate-selected material of every dataset with color-accurate decoding and a higher-quality encoder (\cref{sec:transcode}), after which the quality scores were re-measured and the gate applied again (\cref{tab:retention}); it also added the handling of synthetic clips (\cref{sec:latents}). The first part of Stage 1 (\cref{sec:stage1}) used the first version of the training catalog, which the previous pipeline release had built from its gate-selected clips of 19 of the same sources, without the animation corpus; all later training uses the rebuilt catalog described here. %

\subsection{Transcoding and Speech Segmentation}
\label{sec:transcode}

Job A starts by normalizing every source video to a common frame rate (25 fps) and a bounded resolution, with the audio resampled for the speech models. %
Two changes in the release used for \baram matter for data quality. Decoding was moved off the GPU path after we found that its color-space conversion distorted the colors of the extracted clips, and clips are now re-encoded at a much higher quality setting in both passes (the full-video transcode and the per-clip write) instead of at a default bitrate. The second change alone raised clip PSNR by several decibels, with the largest gains in the face and mouth quality scores of \cref{sec:quality}. %

Speech is then segmented on the audio track. A voice-activity detector marks speech, with minimum speech and silence durations tied to the minimum clip length so that only pauses long enough to split a clip end a segment. %
A speaker-diarization model then removes regions of overlapping speech, merges consecutive turns of the same speaker when no one else speaks in between, and drops very short blocks. Each remaining single-speaker block becomes a segment, and only the segments are decoded further. %
Sources recorded in a studio with a single known speaker (all eight in-house sets and six public corpora) skip segmentation and are processed as one segment per file. %

\subsection{Scene Detection and Face Tracking}
\label{sec:scene_face}

Segments are cut at shot boundaries by an in-house scene detector that runs a content-difference test at two temporal strides, a coarse one that catches slow fades and dissolves and a fine one for hard cuts. %
The shot index of every clip is stored so that fade-adjacent material can be excluded at query time; trimming a fixed margin from every shot instead would have discarded a large share of the web video. %
Single-shot studio recordings skip this stage or use manually annotated shot lists. %

Faces are detected on every frame with an open face detector, near-duplicate boxes are merged, and boxes are linked across frames into tracks within each shot. Very short tracks are discarded, and long tracks are cut into fixed-length pieces, the unit on which the sync models of \cref{sec:avsync} are scored. %

\subsection{Audio-Visual Sync Filtering}
\label{sec:avsync}

The sync stage decides which face track, if any, belongs to the voice on the audio track, and keeps only the frames where the two agree. It is the inline filter with the largest effect on yield. Two scorers are used, selected by the recording condition stored with each dataset. For studio sources, SyncNet~\citep{chung2016syncnet} scores each face track against the audio; the shift that best aligns the two is the audio-visual offset, which is stored and later used to re-align the audio (\cref{sec:crop}), and tracks whose offset exceeds a bound are dropped. %
For in-the-wild sources (the self-collected video and the public corpora whose authors collected them from the web), SyncNet could not catch the multi-speaker material that diarization misses, so the pipeline uses a transformer-based sync model with a frame-level voice-activity mask derived from the segmentation stage; its output is calibrated onto the SyncNet score scale so that one threshold applies to both scorers. On web video this scorer accepts noticeably fewer frames than SyncNet, which is the price of removing that material. %

The threshold depends on the spoken language, identified for wild sources with a spoken-language classifier and taken from metadata for studio sources: sync scores are not comparable across languages, so each language group has its own threshold calibrated on our data. %
In the calibration study, lowering the thresholds did not materially raise the retained non-English yield, so coverage of those languages comes from collecting more source video rather than from relaxing the gate. %
Contiguous runs of passing frames become fragments; a fragment is kept only if it reaches the minimum clip length and enough of its frames are voiced. The sync score is stored with every clip and applied again at the query gate (\cref{sec:catalog_gate}). %

\subsection{Landmarks, Pose, and Crop}
\label{sec:crop}

For every frame of a surviving fragment, a landmark model predicts dense 2D facial landmarks and a pose model predicts whole-body keypoints; the body that overlaps the tracked face is assigned to the speaker, and the fragment is dropped if any frame has no matching body. %

Job B then produces the training clip from the fragment. The crop is a fixed-camera, face-anchored square: a face box is derived from the landmarks, its size and center are derived from fragment-level landmark statistics so that the framing stays fixed, and the canvas extends below and to both sides of the face so that the frame holds the head and upper body with room for the hands. The face size in the source video is recorded with the clip, and clips whose face would need excessive upscaling are rejected. %
A fragment is dropped if the crop cannot be placed without padding. The orientation check then decides what the clip can be used for: if all landmarks stay inside a central vertical band, the clip can be cut to a portrait video, and if they stay inside the upper part of the canvas, it can be cut to a landscape video; a clip may support either orientation or both, and fragments that support neither are dropped. We call clips that pass the portrait check portrait-capable; this crop check is the other place where fragments are rejected inline. %
Fragments are finally cut into clips of up to 15 s, and the audio is re-muxed with the sync offset measured in \cref{sec:avsync}. Only portrait-capable clips enter \baram's training set (\cref{sec:catalog_gate}). %

\subsection{Quality Annotators}
\label{sec:quality}

The remaining stages of Jobs B and C measure rather than filter. Each clip receives:
\begin{itemize}
  \item \textbf{Audio quality.} Speech clarity (C50) and speech-to-noise ratio (SNR) estimates, averaged over the clip's speech. %
  \item \textbf{Video quality.} DOVER~\citep{wu2023dover} no-reference scores on the full clip and on face and mouth crops; the crops were added because the full-frame score, which samples patches, misses blur inside the mouth. %
  \item \textbf{Motion.} Optical-flow magnitude per frame; clips with unusually large mean or peak motion are flagged. %
  \item \textbf{On-screen text.} OCR text detection on sampled frames (Job C, on CPU); a clip is flagged by the fraction of the frame area covered by detected text in any sampled frame. Studio sources skip this stage. %
  \item \textbf{Face count.} The maximum number of faces visible in the crop over the clip. %
\end{itemize}

\subsection{Catalog and Query Gate}
\label{sec:catalog_gate}

Every clip is a document in a metadata catalog that holds its source, segment and shot indices, language, recording condition, sync score and offset, face count, orientation, frame count, the scores of \cref{sec:quality}, derived boolean flags, and the pipeline version that produced it. A training set is a query over this catalog, and \baram's set is selected by: %
\begin{itemize}[nosep]
  \item exactly one face in the clip;
  \item no abnormal-motion flag and no on-screen-text flag;
  \item an audio SNR floor and a video-quality floor; %
  \item a minimum length; %
  \item portrait orientation;
  \item a sync score at or above the language-dependent threshold.
\end{itemize}
Synthetic animation clips are selected instead by their animation flag, the absence of the identity-drift review flag of \cref{sec:data_synthetic}, the motion and text flags, and portrait orientation, because automatic face analysis, face counting included, is unreliable on stylized faces. %
The video-quality floor is deliberately permissive: it removes clearly degraded clips while keeping material that a stricter cut would exclude, and in a catalog comparison a markedly stricter cut roughly halved the retained hours. %
A separate high-quality flag marks a subset with sharp mouths, 186 hours of the training set; no training phase is restricted to it. %

\subsection{Latent Encoding and Captions}
\label{sec:latents}

Selected clips are converted into training samples by two separate jobs. The latent job reframes each square clip to \baram's 480$\times$832 portrait format by cropping the central band that the orientation check guarantees to contain the face (\cref{sec:crop}) and resizing it, then encodes the frames at 25 fps with the Wan2.2 VAE~\citep{wan2025}. The same job runs the audio encoder of \cref{sec:architecture} on the speech of the clip and stores its features with the latents, so that no encoder runs at training time. %
Each training sample is a 45-frame window (\cref{sec:architecture}) drawn at a random position in a clip; windows are pre-computed for four epochs over all 433k clips, and the animation clips are oversampled at training time (\cref{sec:data_synthetic}). %
The caption job reads the same window records, captions each window once as described in \cref{sec:data_captions}, and stores the embedding of the caption, computed with the text encoder of the backbone (\cref{sec:architecture}), beside the latents of that window.  Oversampling changes the sampling weights at training time, not the number of unique clips.

\paragraph{Synthetic clips.}
Synthetic clips (\cref{sec:data_synthetic}) pass through the same Jobs A and B as real video, with four changes. The 10-second generated clips are used whole, without speech segmentation; face detection and landmarks come from models that handle stylized faces; body pose is skipped; and the speaking face is the track with the best relative sync score, with no acceptance threshold, because sync scorers trained on real faces are unreliable on stylized ones. %
Crop, alignment, quality scores, and the motion and text flags are computed as for real video, and the identity-drift review flag of \cref{sec:data_synthetic} replaces the face-count criterion at the query gate.

\begin{table}[htbp]
  \centering
  \caption{Retention through collection and VideoSF. The self-collected rows come from the 2024 collection campaign and count hours of source video, which is not yet cut into clips at these stages (dashes). The real-video rows follow the 25 sources of \cref{tab:data_sources} from the clips produced by Jobs A--C (both orientations) through the query gate, the re-extraction (re-encoding and re-scoring of the gate-passing clips), and the final training catalog. Hours are clip durations at 25 fps. Kept is cumulative relative to the first row of each block, by hours for self-collected and real video and by clips for animation, and is computed before rounding; counts and hours are rounded independently.} %
  \label{tab:retention}
  \begin{tabular}{llrrr}
    \toprule
    \textbf{Material} & \textbf{Stage} & \textbf{Clips} & \textbf{Hours} & \textbf{Kept (\%)} \\
    \midrule
    Self-collected video, 2024 campaign & Candidate pool              & -- & 143k  & 100.0 \\ %
    Self-collected video, 2024 campaign & Retained by predicted yield & -- & 55.6k & 38.9 \\ %
    \midrule
    Real video, 25 sources & After Jobs A--C (both orientations)        & 2.55M & 5{,}580 & 100.0 \\ %
    Real video, 25 sources & Portrait-capable                           & 916k  & 1{,}900 & 34.1 \\ %
    Real video, 25 sources & After query gate                           & 468k  & 1{,}000 & 18.0 \\ %
    Real video, 25 sources & Re-extraction, registered                  & 454k  & 987     & 17.7 \\ %
    Real video, 25 sources & Gate re-applied = training catalog         & 421k  & 920     & 16.5 \\ %
    \midrule
    Synthetic animation & Generated                                       & 15.5k & 43  & 100.0 \\ %
    Synthetic animation & Registered after face tracking                  & 13.5k & 36  & 86.9 \\ %
    Synthetic animation & After flags, review, and portrait check          & 11.2k & 30  & 72.3 \\ %
    \bottomrule
  \end{tabular}
\end{table}

%% file: figs/tikz_data_pipeline.tex
\providecommand{\tool}[1]{{\tiny\color{neoMuted}#1}}
\begin{tikzpicture}[
  font=\scriptsize,
  node distance=2.5mm and 2mm,
  st/.style={draw=neoMuted, rounded corners=2pt, fill=white, minimum height=10mm, minimum width=19mm, text width=18.5mm, align=center, line width=0.5pt, inner xsep=1pt},
  filt/.style={st, draw=neoAccent, line width=0.9pt},
  io/.style={st, draw=neoPrimary, fill=neoSurface},
  db/.style={st, draw=neoPrimary, fill=neoSurface, cylinder, shape border rotate=90, aspect=0.25, minimum height=10mm, rounded corners=0pt},
  arr/.style={-{Latex[length=1.8mm]}, line width=0.6pt, color=neoMuted},
  lane/.style={font=\tiny\bfseries, color=neoPrimary, anchor=south west, inner sep=1pt},
  toolnote/.style={font=\tiny, color=neoMuted},
]
  \node[io] (raw) {Raw video\\\tool{public, in-house, self-collected, and synthetic sources}};
  \node[st, right=of raw] (tc) {Transcode\\\tool{25 fps, bounded resolution}};
  \node[st, right=of tc] (vad) {Voice activity\\\tool{speech intervals}};
  \node[filt, right=of vad] (sd) {Diarization\\\tool{drop overlapping speech}};
  \node[st, right=of sd] (scene) {Scene detection\\\tool{two strides, fade-aware}};
  \node[filt, right=of scene] (face) {Face tracking\\\tool{detector + tracker, per shot}};
  \node[filt, right=of face, minimum width=27mm, text width=26mm] (sync) {AV sync\\\tool{SyncNet (studio) / masked sync model (wild); language-dependent threshold}};
  \node[filt, right=of sync] (pose) {Landmarks + pose\\\tool{2D landmarks, body keypoints}};
  \node[lane, above right=1mm and 0mm of raw.north west] {Job A (GPU), per source video};
  \foreach \a/\b in {raw/tc, tc/vad, vad/sd, sd/scene, scene/face, face/sync, sync/pose}
    \draw[arr] (\a) -- (\b);

  \node[filt, below=7mm of pose] (crop) {Crop + align\\\tool{face-anchored square canvas}};
  \node[filt, left=of crop] (dir) {Direction check\\\tool{portrait, landscape, or drop}};
  \node[st, left=of dir] (chunk) {Chunking\\\tool{up to 15 s, audio re-muxed at sync offset}};
  \node[st, left=of chunk] (aq) {Audio quality\\\tool{C50, SNR}};
  \node[st, left=of aq] (vqa) {Video quality\\\tool{DOVER: full, face, mouth}};
  \node[st, left=of vqa] (flow) {Optical flow\\\tool{mean and peak flow magnitude}};
  \node[st, left=of flow] (ocr) {Text detection\\\tool{OCR on sampled frames}};
  \node[lane, above right=1mm and 0mm of ocr.north west] {Job B (GPU) and Job C (CPU), per segment};
  \draw[arr] (pose) -- (crop);
  \foreach \a/\b in {crop/dir, dir/chunk, chunk/aq, aq/vqa, vqa/flow, flow/ocr}
    \draw[arr] (\a) -- (\b);

  \node[db, below=7mm of ocr] (catalog) {Metadata catalog\\\tool{scores + flags per clip}};
  \node[filt, right=of catalog, minimum width=48mm, text width=46mm] (gate) {Dataset query gate\\\tool{one face, no abnormal motion / text, SNR and VQA floors, minimum length, sync $\ge$ language threshold, portrait}};
  \node[st, right=of gate, yshift=6.5mm] (lat) {Latent encoding\\\tool{Wan2.2 VAE, 480$\times$832, 25 fps}};
  \node[st, right=of gate, yshift=-6.5mm] (capt) {Captioning\\\tool{Qwen3-VL}};
  \node[io, right=of lat, yshift=-6.5mm] (train) {Training catalog\\\tool{latents, audio features, text embeddings}};
  \node[lane, above right=1mm and 0mm of gate.north west] {Catalog and reversible filters};
  \draw[arr] (ocr) -- (catalog);
  \draw[arr] (catalog) -- (gate);
  \draw[arr] (gate.east) -- (lat.west);
  \draw[arr] (gate.east) -- (capt.west);
  \draw[arr] (lat.east) -- (train.west);
  \draw[arr] (capt.east) -- (train.west);

  \node[filt, below=9mm of catalog.south west, anchor=north west, minimum width=6mm, minimum height=4mm, text width=5mm] (lf) {};
  \node[toolnote, right=1mm of lf] {hard filter (drops clips)};
  \node[st, right=24mm of lf, minimum width=6mm, minimum height=4mm, text width=5mm] (la) {};
  \node[toolnote, right=1mm of la] {annotator (stores a score; threshold applied at the query gate)};
\end{tikzpicture}

%% file: sections/04_training.tex
\section{Training}
\label{sec:training}

\begin{figure}[htbp]
  \centering
  \resizebox{\textwidth}{!}{\input{figs/tikz_training_stages}}
  \caption{Training recipe of \baram. Distillation and RL post-training both start from the Stage 2 model, and the RL adapter is merged into the distilled student.}
  \label{fig:training_stages}
\end{figure}
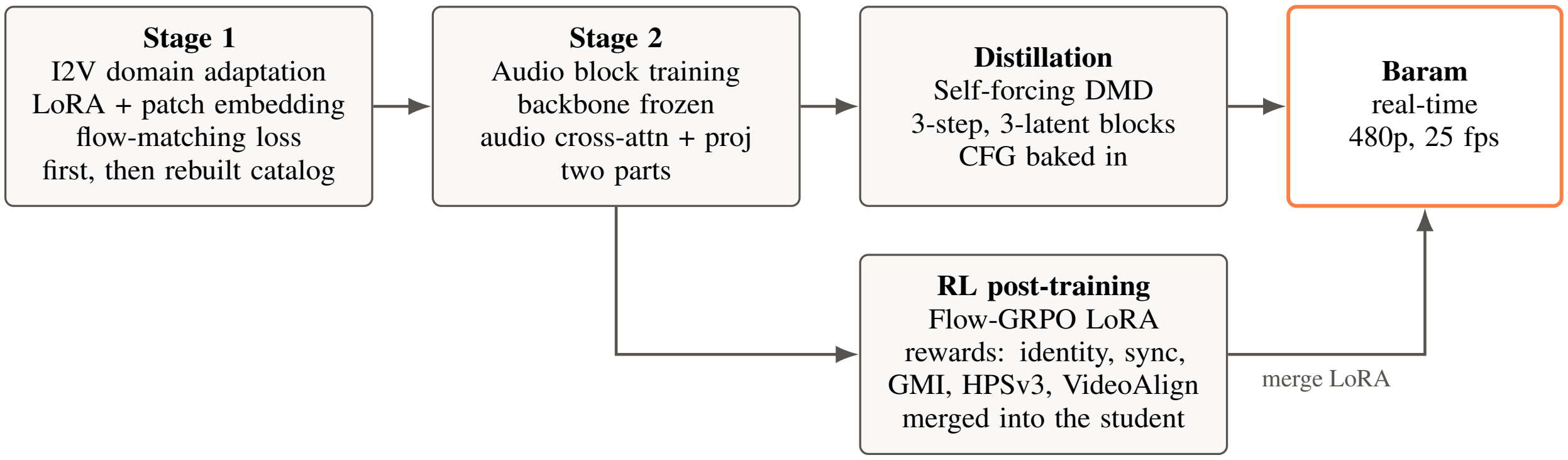

\baram is trained in four phases (\cref{fig:training_stages}).
Stage 1 adapts the public backbone to our generation format: portrait video at 480$\times$832 and 25~fps that continues from a reference latent and from motion latents.
Stage 2 freezes the Stage 1 model and trains added audio blocks, so that the model follows speech.
The Stage 2 model is bidirectional and needs several tens of sampling steps.
Distillation turns it into a block-causal student that denoises each block in three steps, which makes streaming possible.
RL post-training optimizes a low-rank adapter on the Stage 2 model with rewards for identity, lip sync, visual quality and motion stability.
Distillation and RL both start from the Stage 2 model and run independently; the final model is the distilled student with the RL adapter merged into it.
\Cref{tab:compute} lists the compute of each phase.

\subsection{Model Architecture}
\label{sec:architecture}

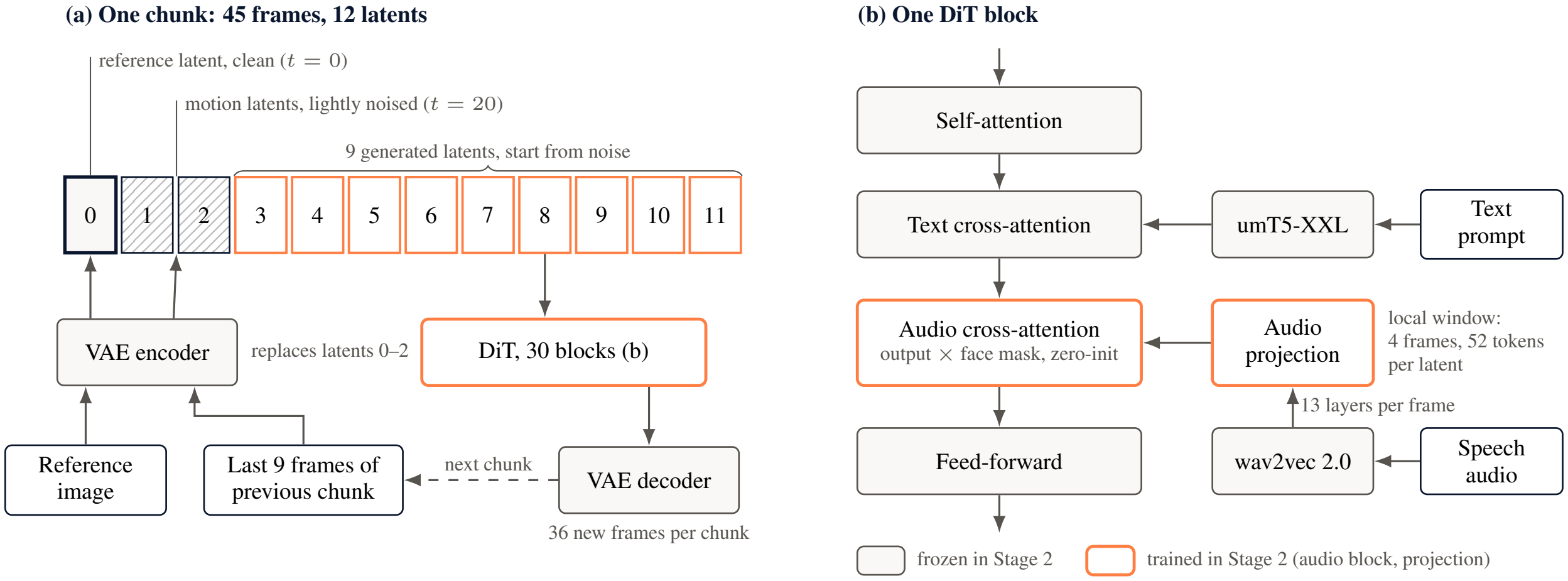
\begin{figure}[htbp]
  \centering
  \resizebox{\textwidth}{!}{\input{figs/tikz_architecture}}
  \caption{Architecture of \baram. (a) A chunk holds 12 latents. Latent 0 is the clean reference latent, latents 1--2 are motion latents re-encoded from the previous chunk, and the remaining 9 latents are generated. (b) Each DiT block gains an audio cross-attention layer between text cross-attention and the feed-forward layer. Its output is multiplied by a face-region mask and starts at zero. Stage 1 trains low-rank adapters on the gray layers. Stage 2 freezes those layers and trains only the audio blocks and the audio projection (orange).}
  \label{fig:architecture}
\end{figure}

\paragraph{Backbone.}
\baram builds on Wan2.2-TI2V-5B~\citep{wan2025}, a public text-and-image-to-video diffusion transformer (DiT) trained with a rectified-flow objective~\citep{lipman2023flow,liu2023rectified}.
The DiT has 30 blocks with a hidden size of 3072 and 24 attention heads.
Each block applies self-attention, text cross-attention, and a feed-forward layer.
The video VAE of the backbone compresses time by 4 and space by 16$\times$16 into 48 latent channels, and the DiT patchifies latents with a 1$\times$2$\times$2 patch.
A 480$\times$832 frame therefore becomes 390 tokens per latent.
A umT5-XXL encoder~\citep{chung2023unimax} embeds the text prompt, and a wav2vec~2.0 Base encoder~\citep{baevski2020wav2vec} embeds the speech audio.
The VAE and both encoders stay frozen in every training stage; we cache their outputs and train only on cached latents and embeddings.
\Cref{fig:architecture} shows the architecture, and \cref{tab:model_config} lists the configuration.

\paragraph{Chunked generation with frame replacement.}
\baram generates video in chunks of 45 frames, which the VAE encodes into 12 latents.
We condition each chunk by replacing latents in the input sequence instead of concatenating extra tokens.
Latent 0 always holds the clean \emph{reference latent}, which is the VAE encoding of the reference image, at diffusion time $t=0$.
For every chunk after the first, the last 9 output frames of the previous chunk are re-encoded, and the resulting \emph{motion latents} fill latents 1 and 2. These 9 frames give three latents, of which the last two are used, because latent 0 holds the reference latent. %
The motion latents receive a small fixed noise level ($t=20$ on a 1000-step scale), which makes the model less sensitive to errors in its own output.
The remaining 9 \emph{generated latents} start from noise.
Training samples without history have 11 generated latents.
At inference, the first chunk repeats the reference image over its first frames, which gives 2 clean latents and 10 generated latents; training never shows this layout.
Each latent carries its own diffusion time, so one forward pass sees clean, lightly noised, and noisy latents together.
The reference latent sits at temporal position $-1$ of the rotary position encoding, outside the generated range, so the model can read identity from it at every chunk without treating it as the preceding frame.
Because the reference latent returns unchanged in every chunk, identity does not depend on the accumulated history.

\paragraph{Audio block.}
We add audio conditioning with one new cross-attention layer per DiT block, placed after text cross-attention and before the feed-forward layer.
We call this layer and its normalization the \emph{audio block}.
The audio encoder produces one feature per video frame, and we keep all 13 hidden states of the encoder for each frame.
A linear projection followed by layer normalization maps each 768-dimensional feature to the DiT width.
Audio attention is local in time: the tokens of one latent attend only to the audio of the 4 frames that this latent encodes (zero-padded for the first latent, which encodes one frame), which gives 52 audio tokens per latent.
This local window ties each latent to its own speech interval and keeps the cost independent of clip length.
We restrict the effect of audio to the face.
A box around the facial landmarks, enlarged by 10\% per side, defines a spatial mask on the latent grid, and we multiply the output of the audio attention by this mask.
Tokens outside the box receive no audio update.
During training we replace the mask by an all-ones mask for a fraction of the samples and for samples without reliable landmarks; at inference we build the mask once from the reference image. %
We apply the padding in continuous image coordinates before converting the box to token-grid coordinates. On each axis we round the lower bound down and the upper bound up, using the latter as an exclusive endpoint.
We initialize the output projection of every audio attention layer to zero, so the model starts Stage 2 as the Stage 1 model.
The audio blocks and the audio projection add 1.14B parameters to the 5B backbone.

\paragraph{Objective.}
Let $x_0$ be the clean latents of a chunk, $\epsilon$ Gaussian noise, and $\sigma \in [0,1]$ the noise level of the generated latents.
The model $v_\theta$ predicts the velocity from the noisy input $x_\sigma$ and the conditions $c$ (reference latent, motion latents, text, and, from Stage 2, audio).
We minimize
\begin{equation}
\mathcal{L}_{\mathrm{FM}} = \mathbb{E}_{x_0, \epsilon, \sigma}\left[ \frac{\left\| m \odot \left( v_\theta(x_\sigma, \sigma, c) - (\epsilon - x_0) \right) \right\|_2^2}{\| m \|_1} \right],
\qquad x_\sigma = (1 - \sigma)\,x_0 + \sigma\,\epsilon ,
\label{eq:fm_loss}
\end{equation}
where the mask $m$ is 1 on generated latents and 0 on the reference latent and the motion latents.
We sample the time index uniformly from 1000 steps and map it to $\sigma$ with the shifted schedule of the backbone (shift 5.0).
We do not drop any condition during training.

\begin{table}[htbp]
  \centering
  \caption{Model configuration of \baram.}
  \label{tab:model_config}
  \begin{tabular}{lr}
    \toprule
    \textbf{Component} & \textbf{Value} \\
    \midrule
    Backbone                                & Wan2.2-TI2V-5B \\
    Transformer blocks / hidden size / heads & 30 / 3072 / 24 \\
    Feed-forward dimension                  & 14{,}336 \\
    Parameters: backbone DiT                & 5B \\
    Parameters: audio blocks and projection & 1.14B \\
    Parameters: total                       & 6.14B \\
    VAE compression (time $\times$ height $\times$ width), channels & 4 $\times$ 16 $\times$ 16, 48 \\
    Patch size / tokens per latent          & 1 $\times$ 2 $\times$ 2 / 390 \\
    Text encoder / maximum tokens           & umT5-XXL / 512 \\
    Audio encoder / audio tokens per latent & wav2vec 2.0 Base / 52 \\
    Output resolution / frame rate          & 480 $\times$ 832 / 25 fps \\
    Frames / latents per chunk              & 45 / 12 \\
    Latents per chunk (reference + motion + generated) & 1 + 2 + 9 \\
    \bottomrule
  \end{tabular}
\end{table}

\subsection{Stage 1: Image-to-Video Domain Adaptation}
\label{sec:stage1}

\paragraph{Purpose and trainable parameters.}
Stage 1 adapts the backbone to our generation format before any audio is involved.
The model learns to keep the person of the reference latent, to continue motion from the motion latents, and to produce portrait video at 480$\times$832 and 25~fps.
We freeze the backbone weights and train low-rank adapters (LoRA)~\citep{hu2022lora}. %
The adapters cover the query, key, value, and output projections of self-attention and text cross-attention, both feed-forward layers of every block, the text and time embedding layers, the time projection, and the output head.
We train the patch embedding in full, because frame replacement changes the statistics of its input.
The adapters have rank 128. In total, 329M parameters are trainable, 6.2\% of the 5.33B parameters of the backbone with its adapters.

\paragraph{Data schedule.}
Stage 1 runs in two parts.
The first part trains on the first version of the training catalog, using its 232k cached entries of 45 frames that carry a caption, about ten for each of 23.2k clips (\cref{tab:phase_data}). %
The second, much shorter part continues on the rebuilt catalog (\cref{sec:preprocessing}), which adds the synthetic animation data. %
The rebuilt catalog holds 1.73M cached entries: each of its 433k clips (421k real and 11.2k animation) is cached under four sampled windows (\cref{sec:latents}).
In the second part we oversample the animation entries, which raises their share of the samples from 2.6\% to 17.6\%. %
The second part starts from the merged weights of the first part with a fresh adapter and a fresh optimizer.
We merge the adapter into the backbone at the end of Stage 1 and call the result the Stage 1 model.

\begin{figure}[htbp]
  \centering
  \includegraphics[width=0.95\textwidth]{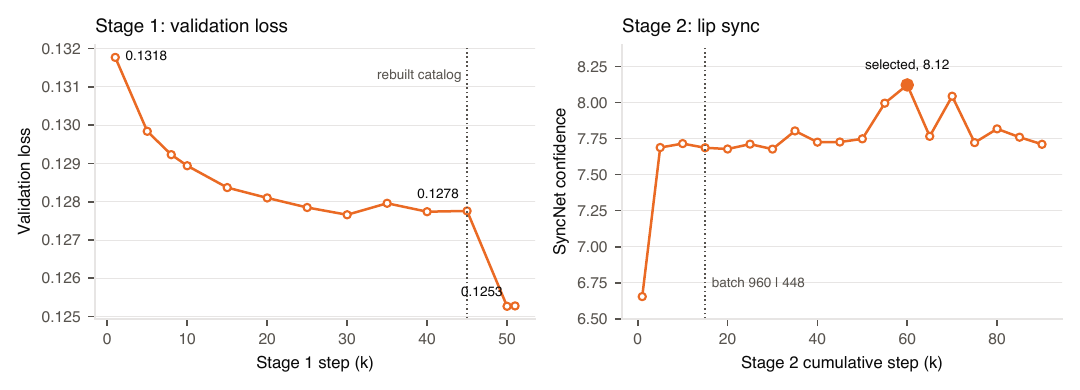}
  \caption{Left: Stage 1 loss on the fixed 1{,}812-clip monitoring set at logged checkpoints (mean over five time indices); the dotted line marks the switch to the rebuilt catalog. Right: Stage 2 mean SyncNet confidence at logged checkpoints (29 to 31 clips each); the dotted line marks the change of batch size, and the filled marker is the selected checkpoint.} %
  \label{fig:training_loss}
\end{figure}

\paragraph{Optimization and outcome.}
We minimize \cref{eq:fm_loss} with AdamW at a learning rate of $2\times10^{-5}$ and a weight decay of $10^{-2}$; the learning rate is constant after 100 warm-up steps, gradients are clipped at 0.5, and precision is bf16.
Both parts run on 24 GPUs with a global batch of 768: the first part for 45{,}000 steps and the second for 6{,}000 steps. %
We track the loss on a fixed monitoring set of 1{,}812 clips.
It is the loss of \cref{eq:fm_loss} averaged over five fixed time indices (1, 200, 400, 600, 800).
We leave out index 999, where the input is almost pure noise and the loss stays near 1.0 for every checkpoint.
The monitoring loss falls from 0.1318 at the first logged checkpoint to 0.1278 at the end of the first part, and to 0.1253 after the second part (\cref{fig:training_loss}, left).
Most of the gain in the first part arrives in its first half, and the loss is flat within $\pm0.0002$ afterwards. %
The drop in the second part has sources that we cannot separate: the larger catalog, the fact that the monitoring clips use the same preprocessing version as the rebuilt catalog, and the fact that most of them are themselves part of the rebuilt training set.

\subsection{Stage 2: Audio Block Training}
\label{sec:stage2}

\paragraph{Trainable parameters and objective.}
Stage 2 teaches the model to follow speech.
We freeze the whole Stage 1 model and train only the audio projection and the audio blocks, which amount to 1.14B of 6.14B parameters.
Because the output projections of the audio blocks start at zero, the first training step reproduces the Stage 1 model exactly.
The objective adds a face-weighted term to \cref{eq:fm_loss}:
$\mathcal{L} = \mathcal{L}_{\mathrm{FM}} + \lambda\,\mathcal{L}_{\mathrm{face}}$ with $\lambda=0.1$,
where $\mathcal{L}_{\mathrm{face}}$ is the same squared error with each token inside the face box weighted by the inverse of the box area fraction.
This term keeps the small mouth region from being dominated by the rest of the frame.
Optimizer settings match Stage 1.
Stage 2 uses the rebuilt catalog without animation oversampling.
We compared the checkpoints to confirm the freeze: all 825 tensors of the Stage 1 model are bit-identical in the selected Stage 2 checkpoint, and the 363 added tensors hold the 1.14B trainable parameters. %

\paragraph{Schedule.}
Stage 2 also runs in two parts.
The first part trains for 15{,}000 steps on 24 GPUs with a global batch of 960.
The second part continues from these weights on 8 GPUs with a global batch of 448 and a fresh optimizer, and we save a checkpoint every 1{,}000 steps.
The selected checkpoint lies 45{,}000 steps into the second part. %

\paragraph{Checkpoint selection.}
The monitoring loss does not separate Stage 2 checkpoints: it varies by less than 0.001 over the whole second part.
We therefore select by lip sync.
At regular intervals we generate one autoregressive clip for each of 31 portraits, 26 of which are the original portraits of the evaluation set (\cref{sec:benchmarks}), with synthetic speech and captions written separately with GPT-4o (\cref{sec:data_captions}). %
The clip length follows the speech (9.0 to 12.4~s), and we sample with the guided multi-step sampler that \cref{sec:distillation} later distills. %
The score of a checkpoint is the mean SyncNet confidence~\citep{chung2016syncnet} over the clips with a detected face.
The score rises quickly over the first few checkpoints, from 6.65 to 7.69, and then moves between 7.68 and 8.12 without a steady trend (\cref{fig:training_loss}, right).
We select the checkpoint with the highest score (8.12); the checkpoint directly before it scores 8.00. %
This choice is the maximum of a noisy curve and not the end point of a settled one.
Each score rests on 29 to 31 clips and one random seed, and neighboring checkpoints differ by up to 0.36.
Scores after the selected checkpoint are lower, between 7.71 and 8.04.
These scores use the inference face mask in use at the time, which was later corrected; with the corrected mask the checkpoint 75{,}000 steps into the second part scores 8.43 instead of 7.71, and the other checkpoints were not re-scored. %

\paragraph{Observed defects.}
Two defects appear in long autoregressive generation and are not resolved.
The first is a gradual brightness shift: in an affected sample, the mean luma of successive chunks falls from 177 to 120 over four chunks.
The second is camera shake, a global jitter of the whole frame that resembles handheld motion.
Both defects are absent in the first chunk and start when generated motion latents first re-enter the model.
We also observe that swapping only the 9-frame history between two runs swaps the brightness trajectory and the camera motion of the next chunk.
These observations are consistent with generated motion latents propagating the defects when they re-enter the model; they do not establish a root cause.
Generated motion latents also differ in distribution from the ground-truth motion latents seen in training (7\% higher RMS), so the model meets inputs at inference that it never saw in training.
Separately, the unadapted backbone already shakes more the further the generation resolution lies below the one it was released for, even in single-clip generation (\cref{sec:shake_details}); the single-clip and autoregressive observations do not establish a common root cause.
Simple interventions do not remove the defects: zeroing the output bias of the audio blocks, changing the noise level of the motion latents, and passing latents directly without the VAE round trip.
A controlled ablation shows that camera shake remains at a similar rate when audio is removed, so the audio blocks are not its source.
Longer Stage 2 training reduces both defects but does not remove them: over the second half of the run, the number of samples with visible shake falls from 15 to 10 of 31. %
At inference, appending a sentence that describes a locked-off camera to the prompt lowers the luma range by a median of 43\% over four seeds on an affected sample, without loss of texture.
The gain is not consistent across samples and later checkpoints, so we do not treat the prompt as a fix.
Two further limitations follow from the training setup.
We train without condition dropout but apply text and audio guidance at inference by switching the audio blocks off for the unconditional branch.
Training always shows one clean reference latent and ground-truth motion latents, whereas inference feeds back generated ones.
Closing this gap, for example by training on generated history, is future work, and the distillation stage (\cref{sec:distillation}) addresses part of it by training on the model's own rollouts.

\subsection{Distillation}
\label{sec:distillation}

Real-time streaming requires a generator to emit frames while later frames are still being computed, to sustain a stream whose per-chunk cost does not grow with its length, and to compute each chunk within its own playback duration. A bidirectional diffusion transformer such as the Stage 2 model (\cref{sec:architecture}) meets only the second of these: within a chunk every frame attends to every other frame, so nothing can be shown before the whole chunk is denoised, and the several tens of sampling steps leave it roughly an order of magnitude away from real time. Generation therefore has to become \emph{causal} at a finer granularity, with each block of a few latents conditioned on a bounded window of previous blocks, and the number of sampling steps has to be reduced by an order of magnitude. Rather than training such a causal few-step model from scratch, recent work obtains it by distilling a bidirectional teacher into a block-causal few-step student~\citep{causvid2024,selfforcing2025}, so that causality and the step reduction are obtained in a single procedure; real-time avatar systems have adopted the same recipe~\citep{talkingmachines2025,liveavatar2025,joystreamer2025}. We follow this route. The student is trained with distribution matching distillation (DMD)~\citep{dmd2024,dmd2_2024} in the causal formulation of CausVid~\citep{causvid2024}, and the training rollout follows Self Forcing~\citep{selfforcing2025}.

\begin{figure}[htbp]
  \centering
  \resizebox{\textwidth}{!}{\input{figs/tikz_distillation}}
  \caption{Distillation of the block-causal student. (a) The clip is generated in blocks of three latents; the current block attends to itself, to the previous block and to the first block, which holds the reference latent with the first generated latents during training and copies of the reference latent at serving time, and stays in the key--value cache as an attention sink, while older blocks are evicted. (b) The student generates its training rollout causally on its own context; a frozen guided teacher provides the real score and an online-trained network the fake score, both bidirectional over the whole clip, and their difference is the distribution-matching gradient of \cref{eq:dmd}.}
  \label{fig:distillation}
\end{figure}
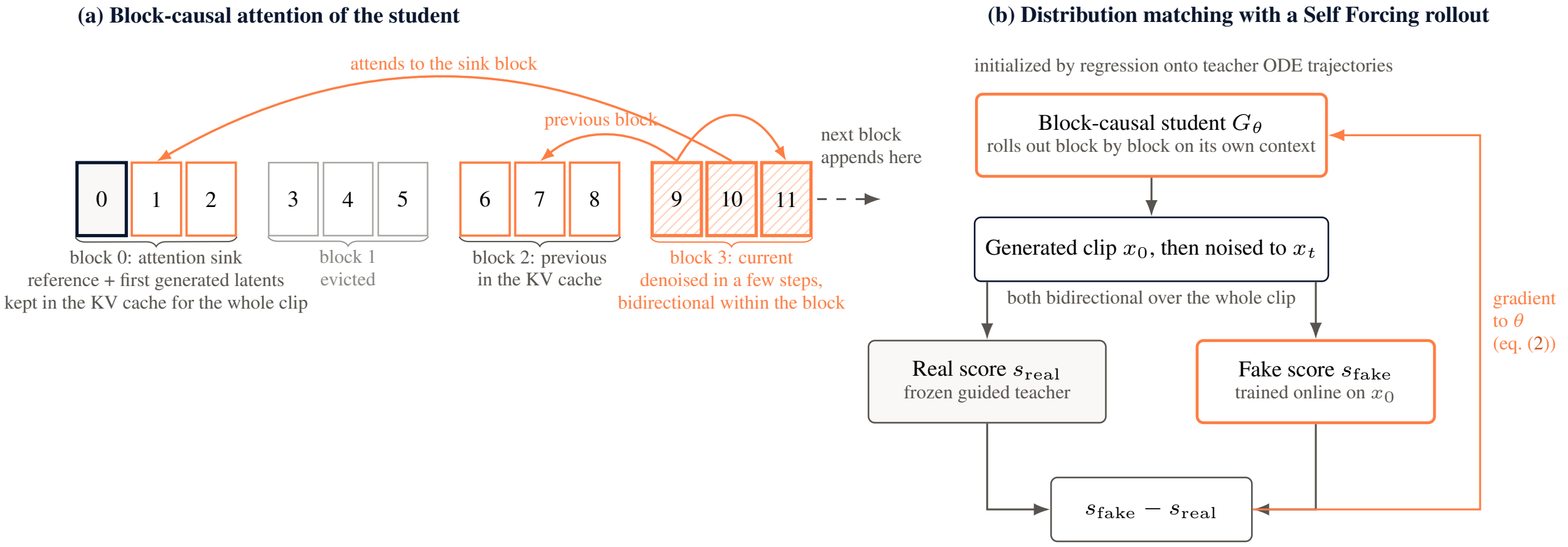

\paragraph{Block-causal student.}
The Stage 2 model serves as the teacher. The student $G_\theta$ is initialized from the teacher's weights and keeps its architecture, but replaces the teacher's bidirectional temporal attention with block-causal attention. The latent sequence is partitioned into blocks of three latent frames (\cref{fig:distillation}a). Attention within a block remains bidirectional; across blocks, each block attends only to itself, to the immediately preceding block, and to the first block of the clip, following \citet{talkingmachines2025}. The first block is kept in the key--value cache for the entire clip and acts as an attention sink~\citep{streamingllm2023}. During training it holds the clean reference latent together with the first latents the student itself generates, so it anchors both the identity of the subject and the initial pose and framing. At serving time the block is filled entirely with copies of the reference latent, which raises identity similarity and lowers motion instability at a small cost in lip sync; the two choices are compared in \cref{sec:ablations}. Since every block depends on at most two cached blocks, the per-block compute and memory of the student are independent of the stream length.

\paragraph{Objective.}
Let $p_{\mathrm{real}}$ denote the distribution of clean samples induced by the guided Stage 2 teacher and $p_{\mathrm{fake}}$ the distribution of the student's outputs, with the conditioning on the reference image, text and audio left implicit throughout. DMD minimizes the reverse KL divergence between the diffused versions of the two distributions, integrated over noise levels. Its gradient takes the form
\begin{equation}
  \nabla_\theta \mathcal{L}_{\mathrm{DMD}}
  = \mathbb{E}_{t,\,x_0 = G_\theta(\cdot),\,x_t \sim q_t(\cdot\mid x_0)}
  \Big[ w(t)\,\big(s_{\mathrm{fake}}(x_t, t) - s_{\mathrm{real}}(x_t, t)\big)\,\frac{\partial x_0}{\partial \theta} \Big],
  \label{eq:dmd}
\end{equation}
where $s_{\mathrm{real}}$ is the score of the frozen, guided teacher and $s_{\mathrm{fake}}$ is the score of a second network that is trained online, by the standard denoising objective, to track the student's current output distribution. Both score networks are bidirectional copies of the teacher that see the student's entire rollout, so the distribution-matching gradient is holistic even though the student generates causally. The real score combines the unconditional, audio-unconditional and fully conditional teacher predictions with the two guidance scales, which is how both axes of guidance are transferred to the student; the student then runs unguided, with the guidance scales fixed at distillation time.

\paragraph{Training procedure.}
Optimizing \cref{eq:dmd} directly from the bidirectional weights is unstable for a causal few-step student and converges to lower quality~\citep{causvid2024,causalforcingpp2026}, so we first regress the student onto ODE trajectories of the guided teacher. The regression minimizes a mean-squared error between the student's prediction from each intermediate point of a recorded trajectory and the clean endpoint of that trajectory. The regressed student is blurry, as expected from a mean-seeking objective, but provides a good initial point for DMD. During DMD the training sample is generated with the same autoregressive procedure used at inference, following Self Forcing~\citep{selfforcing2025} (\cref{fig:distillation}b), so that the student is supervised on its own generated context rather than on teacher-provided context. \Cref{tab:distill_config} lists the configuration of the student and of the training rollout. The speed of the distilled student is reported in \cref{sec:optimization} and its quality relative to the teacher in \cref{sec:results}.

\subsection{Post-training with Reinforcement Learning}
\label{sec:rl}

Reinforcement learning from reward models has become a standard post-training step for video generation, improving visual quality, motion naturalness and prompt adherence beyond what the likelihood objective delivers~\citep{videoalign2025,flowgrpo2025,longcatavatar2026}. For an avatar model the same mechanism also covers properties that are specific to the task and easy to score but hard to supervise with paired data, such as identity preservation, lip synchrony and the absence of camera-like shake. We post-train with Flow-GRPO~\citep{flowgrpo2025}, which adapts group relative policy optimization~\citep{grpo2024} to flow-matching models by turning the sampling ODE into an SDE with the same marginals, so that a clipped policy-gradient objective~\citep{ppo2017} can be applied. We use its windowed variant, in which only a short window of early sampling steps is made stochastic and receives gradient; the setup is summarized in \cref{tab:rl_config}. %

\paragraph{Objective.}
Rollouts are grouped by condition $c$. Each reward $R_i$ is centered by its group mean $\mu_{c,i}$ and normalized by the largest group standard deviation in batch $\mathcal{B}$. Weighted summation gives advantage $\hat A$; $\rho_k$ is the new-to-old policy ratio at stochastic step $k$:
\begin{align}
  \hat A &= \sum_i w_i\, \frac{R_i - \mu_{c,i}}{\max_{c'\in\mathcal{B}} \sigma_{c',i}}, \label{eq:rl_adv}\\
  \rho_k &= \frac{p_\theta(x_{k-1}\mid x_k, c)}{p_{\theta_{\mathrm{old}}}(x_{k-1}\mid x_k, c)}. \label{eq:rl_ratio}
\end{align}
The objective combines a clipped surrogate with a KL penalty of weight $\beta$ relative to the policy of the Stage 2 model without the adapter, $p_{\theta_0}$:
\begin{equation}
  J(\theta) = \mathbb{E}\bigg[ \frac{1}{|\mathcal{K}|} \sum_{k\in\mathcal{K}} \min\!\big( \rho_k \hat A,\, \mathrm{clip}_\epsilon(\rho_k)\, \hat A \big) \bigg] - \beta\, D_{\mathrm{KL}}\big(p_\theta \,\Vert\, p_{\theta_0}\big),
  \label{eq:rl_grpo}
\end{equation}
where $\sigma_{c',i}$ is the standard deviation of reward $i$ in group $c'$, $\mathrm{clip}_\epsilon$ limits its argument to $[1-\epsilon, 1+\epsilon]$, and $\mathcal{K}$ contains the early sampling steps made stochastic in the windowed variant.

\paragraph{Policy and rewards.}
RL is applied to the bidirectional Stage 2 model, which we call the base in what follows, and the resulting LoRA adapter~\citep{hu2022lora} on its attention projections is merged into the distilled student. We do so for two reasons. The few-step student is close to deterministic and leaves no room for the stochastic sampling that GRPO relies on; our attempts to optimize it directly, with GRPO and with reward-gradient and preference methods, are summarized in \cref{sec:appendix_rl}. The student shares its architecture and initial weights with the base, so a low-rank update learned on the base can be merged into the student without repeating distillation; the effect of the merged adapter is measured in \cref{sec:rl_effect}. The reward is a weighted sum of general video-quality terms, namely HPSv3~\citep{hpsv3_2025} and the motion-quality and text-alignment heads of VideoAlign~\citep{videoalign2025}, and avatar-specific terms: the ArcFace similarity~\citep{deng2019arcface} between the reference image and each generated frame, the SyncNet confidence~\citep{chung2016syncnet}, and a global motion instability (GMI) penalty on the high-frequency component of the frame-wide translation estimated from optical flow~\citep{zhang2024neuflow2}, which penalizes camera-like shake but not deliberate head motion (defined in \cref{sec:metrics}). The reward terms are listed in \cref{tab:rl_config}. Rollouts start from reference frames, captions and audio sampled from the training catalog of \cref{sec:dataset}, and a fixed selection set of 48 catalog windows, which are training windows rather than held-out data (\cref{sec:data_phases}), is scored at every saved checkpoint. The effects reported in \cref{sec:rl_effect} are those of the combined reward; no experiment isolates the GMI term. %

\begin{figure}[htbp]
  \centering
  \includegraphics[width=0.95\textwidth]{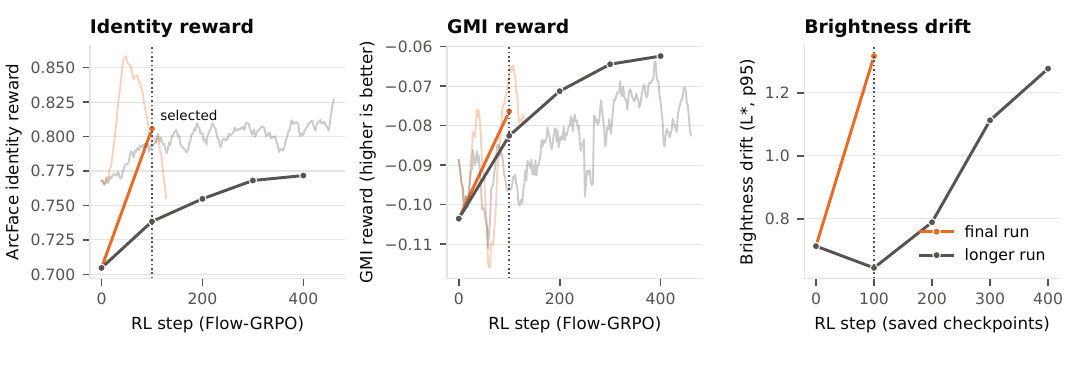}
  \caption{Rollout rewards during RL post-training for the final run and for a longer run with a lower identity reward weight and a higher KL coefficient (\cref{sec:appendix_rl}): identity reward (left) and GMI reward (middle), with the fixed selection set at saved checkpoints as dots, and brightness drift of the adapter on the base model at the evaluated checkpoints (right). The right panel is measured on a development set of 294 cases, built from the 31 portraits of \cref{sec:stage2} with their outfit and object variants and from the eight animal characters, so its values differ from those of \cref{tab:rl_effect}. Both rewards rise quickly and plateau, while the brightness drift grows with training; the dotted line marks the selected checkpoint.}
  \label{fig:rl_reward}
\end{figure}

\paragraph{Checkpoint selection.}
The identity and GMI rewards improve quickly and then plateau (\cref{fig:rl_reward}), but longer training is not beneficial: it introduces a slow brightness drift, which no reward term penalizes. We therefore select the checkpoint by its identity gain, subject to a GMI improvement and visual inspection, and stop early to limit the drift; at the selected checkpoint the adapter still increases the drift on both the base model and the merged student, less so on the student (\cref{sec:rl_effect}). The gain is measured on the selection set.

\subsection{Training Infrastructure}
\label{sec:infra}

\baram{} was trained on two generations of GPU, with Stage 1 and the beginning of Stage 2 on B200 nodes and the later phases on a single B300 node, as listed in \cref{tab:compute}. All phases use bf16 mixed precision and activation checkpointing. Stages 1 and 2 update only their designated modules, the adapters and the patch embedding in Stage 1 and the audio blocks in Stage 2, so plain data parallelism suffices; distillation keeps three full copies of the model in memory, namely the generator, the trainable fake score and the frozen real score, and shards them with FSDP across the node. No phase runs the text and audio encoders at training time, and only RL decodes video, to score its rollouts: the data pipeline of \cref{sec:preprocessing} precomputes latents, caption embeddings and audio features once, so the other phases read only tensors and are GPU-bound. Stage 1 accounts for about half of the GPU-hours, and distillation and RL together for less than a tenth, so the real-time student is a comparatively cheap addition to the bidirectional model.

\begin{table}[htbp]
  \centering
  \caption{Compute budget per training phase, counting only the runs that produced the final checkpoint. Wall-clock is measured between the first and last checkpoint of each run plus the estimated warm-up to the first checkpoint; the Stage 2 continuation includes two restarts. GPU-hours are computed from the unrounded wall-clock time. Totals are computed before rounding, so they can differ by one from the sum of the rounded rows.}
  \label{tab:compute}
  \begin{tabular}{llrrr}
    \toprule
    \textbf{Phase} & \textbf{GPU type} & \textbf{GPUs} & \textbf{Wall-clock (h)} & \textbf{GPU-hours} \\
    \midrule
    Stage 1 (first + rebuilt catalog) & B200 & 24 & 267 & 6{,}399 \\
    Stage 2, initial         & B200 & 24 & 94  & 2{,}260 \\
    Stage 2, continuation    & B300 & 8  & 354 & 2{,}835 \\
    Distillation (ODE + DMD) & B300 & 8  & 85  & 683 \\ %
    RL (Flow-GRPO)           & B300 & 8  & 42  & 334 \\
    \midrule
    \textbf{Total} & B200 & & 361 & \textbf{8{,}659} \\
    \textbf{Total} & B300 & & 482 & \textbf{3{,}852} \\
    \bottomrule
  \end{tabular}
\end{table}

%% file: figs/tikz_training_stages.tex
\begin{tikzpicture}[
  font=\scriptsize,
  node distance=4mm and 5mm,
  ph/.style={draw=neoMuted, rounded corners=2pt, fill=neoSurface, minimum height=17mm, minimum width=30mm, align=center, line width=0.5pt, text width=29mm},
  final/.style={ph, draw=neoAccent, line width=0.9pt, fill=white, minimum width=22mm, text width=21mm},
  arr/.style={-{Latex[length=2mm]}, line width=0.7pt, color=neoMuted},
  tag/.style={font=\tiny\bfseries, color=white, fill=neoPrimary, rounded corners=1pt, inner sep=2pt},
]
  \node[ph] (s1) {\textbf{Stage 1}\\I2V domain adaptation\\LoRA + patch embedding\\flow-matching loss\\first, then rebuilt catalog};
  \node[ph, right=of s1] (s2) {\textbf{Stage 2}\\Audio block training\\backbone frozen\\audio cross-attn + proj\\two parts};
  \node[ph, right=of s2] (dist) {\textbf{Distillation}\\Self-forcing DMD\\3-step, 3-latent blocks\\CFG baked in};
  \node[ph, below=of dist] (rl) {\textbf{RL post-training}\\Flow-GRPO LoRA\\rewards: identity, sync,\\GMI, HPSv3, VideoAlign\\merged into the student};
  \node[final, right=of dist] (out) {\textbf{\baram}\\real-time\\480p, 25 fps};

  \draw[arr] (s1) -- (s2);
  \draw[arr] (s2) -- (dist);
  \draw[arr] (s2.south) |- (rl.west);
  \draw[arr] (dist) -- (out);
  \draw[arr] (rl.east) -| node[font=\tiny, color=neoMuted, pos=0.25, below] {merge LoRA} (out.south);

\end{tikzpicture}

%% file: figs/tikz_architecture.tex
\begin{tikzpicture}[
  x=1cm, y=1cm,
  font=\scriptsize,
  lat/.style={draw=neoMuted, line width=0.5pt, minimum width=5.4mm, minimum height=8mm, inner sep=0pt, fill=white},
  ref/.style={lat, draw=neoPrimary, fill=neoSurface, line width=1pt},
  mot/.style={lat, draw=neoPrimary, pattern=north east lines, pattern color=neoMuted!40},
  gen/.style={lat, draw=neoAccent, line width=0.7pt},
  box/.style={draw=neoMuted, rounded corners=2pt, fill=white, line width=0.5pt, minimum height=7mm, align=center},
  frozen/.style={box, fill=neoSurface},
  new/.style={box, draw=neoAccent, line width=0.9pt},
  io/.style={box, draw=neoPrimary},
  arr/.style={-{Latex[length=1.8mm]}, line width=0.6pt, color=neoMuted},
  lead/.style={line width=0.4pt, color=neoMuted},
  note/.style={font=\tiny, color=neoMuted, align=left, inner sep=1pt},
  ttl/.style={font=\scriptsize\bfseries, color=neoPrimary, anchor=west, inner sep=0pt},
]
  \node[ttl] at (-0.27,5.0) {(a) One chunk: 45 frames, 12 latents};
  \foreach \i/\s in {0/ref,1/mot,2/mot,3/gen,4/gen,5/gen,6/gen,7/gen,8/gen,9/gen,10/gen,11/gen}
    \node[\s] (l\i) at (0.6*\i, 2.9) {\i};
  \draw[lead] (l0.north) -- ++(0,1.25);
  \node[note, anchor=west] at ($(l0.north)+(0.05,1.2)$) {reference latent, clean ($t=0$)};
  \draw[lead] ($(l1.north east)+(0.03,0)$) -- ++(0,0.8);
  \node[note, anchor=west] at ($(l1.north east)+(0.08,0.75)$) {motion latents, lightly noised ($t=20$)};
  \draw[decorate, decoration={brace, amplitude=3pt}, color=neoMuted] (l3.north west) -- (l11.north east)
    node[midway, above=3pt, note] {9 generated latents, start from noise};
  \node[frozen, minimum width=19mm] (vae) at (0.6,1.45) {VAE encoder};
  \node[io, minimum width=17mm] (img) at (-0.05,0.1) {Reference\\image};
  \node[io, minimum width=21mm] (prev) at (2.25,0.1) {Last 9 frames of\\previous chunk};
  \draw[arr] (img.north) -- (img.north |- vae.south);
  \draw[arr] (prev.north) -- ++(0,0.3) -| ($(vae.south)+(0.5,0)$);
  \draw[arr] (vae.north -| l0) -- (l0.south);
  \draw[arr] (vae.north -| l1.east) -- ($(l1.south east)+(0.03,0)$);
  \node[note, anchor=west] at ($(vae.east)+(0.1,0)$) {replaces latents 0--2};
  \node[box, draw=neoAccent, line width=0.9pt, minimum width=30mm] (dit) at (5.0,1.45) {DiT, 30 blocks (b)};
  \draw[arr] (l8.south) -- (l8.south |- dit.north);
  \node[frozen, minimum width=19mm] (dec) at (5.9,0.1) {VAE decoder};
  \draw[arr] (dit.south -| dec) -- (dec.north);
  \draw[arr, dashed] (dec.west) -- (prev.east) node[pos=0.45, above=1.5pt, note] {next chunk};
  \node[note, anchor=north] at ($(dec.south)+(0,-0.08)$) {36 new frames per chunk};

  \begin{scope}[xshift=9.6cm]
    \node[ttl] at (-1.5,5.0) {(b) One DiT block};
    \node[frozen, minimum width=30mm] (sa) at (0,3.9) {Self-attention};
    \node[frozen, minimum width=30mm] (ca) at (0,2.8) {Text cross-attention};
    \node[new, minimum width=30mm, minimum height=9mm] (aa) at (0,1.55) {Audio cross-attention\\[-1pt]{\tiny\color{neoMuted}output $\times$ face mask, zero-init}};
    \node[frozen, minimum width=30mm] (ff) at (0,0.3) {Feed-forward};
    \draw[arr] ($(sa.north)+(0,0.4)$) -- (sa.north);
    \draw[arr] (sa) -- (ca);
    \draw[arr] (ca) -- (aa);
    \draw[arr] (aa) -- (ff);
    \draw[arr] (ff.south) -- ++(0,-0.4);
    \node[frozen, minimum width=17mm] (t5) at (3.1,2.8) {umT5-XXL};
    \node[io, minimum width=15mm] (txt) at (5.2,2.8) {Text\\prompt};
    \node[new, minimum width=17mm, minimum height=9mm] (proj) at (3.1,1.55) {Audio\\projection};
    \node[frozen, minimum width=17mm] (w2v) at (3.1,0.3) {wav2vec 2.0};
    \node[io, minimum width=15mm] (aud) at (5.2,0.3) {Speech\\audio};
    \draw[arr] (txt) -- (t5);
    \draw[arr] (t5) -- (ca);
    \draw[arr] (aud) -- (w2v);
    \draw[arr] (w2v) -- node[note, right=1pt] {13 layers per frame} (proj);
    \draw[arr] (proj) -- (aa);
    \node[note, anchor=west] at ($(proj.east)+(0.1,0)$) {local window:\\4 frames, 52 tokens\\per latent};
    \node[frozen, minimum width=5mm, minimum height=3mm] (lg1) at (-1.25,-0.75) {};
    \node[note, anchor=west] (lt1) at ($(lg1.east)+(0.08,0)$) {frozen in Stage 2};
    \node[new, minimum width=5mm, minimum height=3mm, anchor=west] (lg2) at ($(lt1.east)+(0.3,0)$) {};
    \node[note, anchor=west] at ($(lg2.east)+(0.08,0)$) {trained in Stage 2 (audio block, projection)};
  \end{scope}
\end{tikzpicture}

%% file: figs/tikz_distillation.tex
\begin{tikzpicture}[
  x=1cm, y=1cm,
  font=\scriptsize,
  lat/.style={draw=neoMuted, line width=0.5pt, minimum width=5.4mm, minimum height=8mm, inner sep=0pt, fill=white},
  ref/.style={lat, draw=neoPrimary, fill=neoSurface, line width=1pt},
  gen/.style={lat, draw=neoAccent, line width=0.7pt},
  cur/.style={lat, draw=neoAccent, line width=1pt, pattern=north east lines, pattern color=neoAccent!35},
  old/.style={lat, draw=neoMuted!50, fill=white},
  box/.style={draw=neoMuted, rounded corners=2pt, fill=white, line width=0.5pt, minimum height=7mm, align=center},
  frozen/.style={box, fill=neoSurface},
  new/.style={box, draw=neoAccent, line width=0.9pt},
  io/.style={box, draw=neoPrimary},
  arr/.style={-{Latex[length=1.8mm]}, line width=0.6pt, color=neoMuted},
  att/.style={-{Latex[length=1.6mm]}, line width=0.7pt, color=neoAccent},
  lead/.style={line width=0.4pt, color=neoMuted},
  note/.style={font=\tiny, color=neoMuted, align=left, inner sep=1pt},
  ttl/.style={font=\scriptsize\bfseries, color=neoPrimary, anchor=west, inner sep=0pt},
]
  \node[ttl] at (-0.27,4.6) {(a) Block-causal attention of the student};
  \node[ref] (a0) at (0.0,2.6) {0};
  \node[gen] (a1) at (0.6,2.6) {1};
  \node[gen] (a2) at (1.2,2.6) {2};
  \foreach \i in {3,4,5} \node[old] (a\i) at (0.6*\i+0.3, 2.6) {\i};
  \foreach \i in {6,7,8} \node[gen] (a\i) at (0.6*\i+0.6, 2.6) {\i};
  \foreach \i in {9,10,11} \node[cur] (a\i) at (0.6*\i+0.9, 2.6) {\i};
  \draw[decorate, decoration={brace, amplitude=3pt, mirror}, color=neoMuted] (a0.south west) -- (a2.south east)
    node[midway, below=3pt, note, align=center] {block 0: attention sink\\reference + first generated latents\\kept in the KV cache for the whole clip};
  \draw[decorate, decoration={brace, amplitude=3pt, mirror}, color=neoMuted!60] (a3.south west) -- (a5.south east)
    node[midway, below=3pt, note, align=center, color=neoMuted!70] {block 1\\evicted};
  \draw[decorate, decoration={brace, amplitude=3pt, mirror}, color=neoMuted] (a6.south west) -- (a8.south east)
    node[midway, below=3pt, note, align=center] {block 2: previous\\in the KV cache};
  \draw[decorate, decoration={brace, amplitude=3pt, mirror}, color=neoAccent] (a9.south west) -- (a11.south east)
    node[midway, below=3pt, note, align=center, color=neoAccent] {block 3: current\\denoised in a few steps,\\bidirectional within the block};
  \draw[att] (a10.north) to[out=150, in=30] node[pos=0.5, above=1pt, note, color=neoAccent] {attends to the sink block} (a1.north);
  \draw[att] (a9.north) to[out=140, in=40] node[pos=0.55, above=0.5pt, note, color=neoAccent] {previous block} (a7.north);
  \draw[att] (a9.north) to[out=60, in=120, looseness=1.6] (a11.north);
  \node[note, anchor=west] at ($(a11.north east)+(0.05,0.15)$) {next block\\appends here};
  \draw[arr, dashed] ($(a11.east)+(0.05,0)$) -- ++(0.7,0);

  \begin{scope}[xshift=10.0cm]
    \node[ttl] at (-0.3,4.6) {(b) Distribution matching with a Self Forcing rollout};
    \node[new, minimum width=34mm, minimum height=9mm] (stu) at (1.5,3.3) {Block-causal student $G_\theta$\\[-1pt]{\tiny\color{neoMuted}rolls out block by block on its own context}};
    \node[io, minimum width=34mm] (x0) at (1.5,2.05) {Generated clip $x_0$, then noised to $x_t$};
    \draw[arr] (stu) -- (x0);
    \node[frozen, minimum width=26mm, minimum height=9mm] (real) at (-0.3,0.6) {Real score $s_{\mathrm{real}}$\\[-1pt]{\tiny\color{neoMuted}frozen guided teacher}};
    \node[new, minimum width=26mm, minimum height=9mm] (fake) at (3.3,0.6) {Fake score $s_{\mathrm{fake}}$\\[-1pt]{\tiny\color{neoMuted}trained online on $x_0$}};
    \draw[arr] (x0.south -| real) -- (real.north);
    \draw[arr] (x0.south -| fake) -- (fake.north);
    \node[note, anchor=north] at ($(x0.south)+(0,-0.05)$) {both bidirectional over the whole clip};
    \node[box, minimum width=22mm] (diff) at (1.5,-0.8) {$s_{\mathrm{fake}} - s_{\mathrm{real}}$};
    \draw[arr] (real.south) |- (diff.west);
    \draw[arr] (fake.south) |- (diff.east);
    \draw[arr, color=neoAccent] (diff.east) -- (5.1,-0.8) -- (5.1,3.3) -- (stu.east);
    \node[note, color=neoAccent, anchor=west, align=left] at (5.2,1.25) {gradient\\to $\theta$\\(\cref{eq:dmd})};
    \node[note, anchor=west] at ($(stu.west)+(-0.05,0.75)$) {initialized by regression onto teacher ODE trajectories};
  \end{scope}
\end{tikzpicture}

%% file: sections/05_optimization.tex
\section{Optimization}
\label{sec:optimization}

\baram targets continuous, audio-driven portrait video on a single GPU. Its block-causal student (\cref{sec:distillation}) bounds the attention context; the inference system must additionally preserve motion across condition changes and deliver decoded frames before their playback deadlines. We distinguish generation throughput, condition-response latency, and delivered-video continuity throughout this section.

\subsection{Inference Optimizations}
\label{sec:inference_optimizations}

\paragraph{Measured H100 component configurations.}
\Cref{tab:dit_optimization_ladder,tab:vae_optimization_ladder} report measured configurations on one full H100 at $480\!\times\!832$, without MIG partitioning. Mean milliseconds per 12 output frames and $\mathrm{FPS}_{\mathrm{eq}}=12{,}000/\overline{t}_{\mathrm{ms}}$ use each component's own boundary. These are neither the video's paced rate (25 fps) nor serving capacity; DiT and VAE times are not added. Gain is the teacher's mean time divided by each row's mean, and transformer RTF divides each mean by the 480~ms that 12 frames last at 25~fps. The rows are complete configurations rather than single-factor ablations, and the timings do not establish quality equivalence.

Each DiT row uses the same fixed portrait/audio/condition schedule: 120 actual 12-frame outputs from one fresh process, with the first four excluded, leaving 116 steady outputs (16 condition-applied and 100 normal). The teacher and block-causal timers end when the latent is available on the CPU. The BF16 bidirectional run uses eight allocated CPUs and the synchronized wall time until the producer returns, including audio features. Condition application and restart, VAE decoding and playback pacing are outside its samples. Its reference route is cold, and the resident shared VAE stays idle during timed pulls. The teacher uses multiple denoising steps with dual text/audio CFG; every student row uses three steps without CFG. The bidirectional student is the final distilled checkpoint run with full bidirectional attention, not a separately distilled model. Teacher and bidirectional student keep their 12-latent windows; generation is charged to the actual window-opening pull, while buffered outputs retain their measured call times. No clip or window time is divided to construct 12-frame samples.

\begin{table}[htbp]
  \centering
  \caption{DiT configurations on one H100. Gain is the teacher's mean time divided by each row's mean, from unrounded values; transformer RTF is the mean time per 12 frames divided by their 480~ms duration. Each row is a complete configuration; the settings that differ between rows are described below.}
  \label{tab:dit_optimization_ladder}
  \small\setlength{\tabcolsep}{4pt}
  \begin{tabular}{p{0.46\textwidth}rrrr}
    \toprule
    \textbf{Measured configuration} & \makecell{\textbf{Mean ms}\\\textbf{/12f}} & \textbf{FPS$_{\mathrm{eq}}$} & \makecell{\textbf{Transformer}\\\textbf{RTF}} & \makecell{\textbf{Gain vs.}\\\textbf{teacher}} \\
    \midrule
    \multicolumn{5}{l}{\textit{Configuration references}} \\
    Teacher, multi-step, dual CFG, BF16 & 5717.397 & 2.10 & 11.91 & $1.00\times$ \\
    Final student, bidirectional inference, 3-step, BF16 & 465.508 & 25.78 & 0.970 & $12.28\times$ \\
    \midrule
    \multicolumn{5}{l}{\textit{Block-causal student, cumulative implementation steps}} \\
    Block-causal, 3-step, BF16 eager & 245.219 & 48.94 & 0.511 & $23.32\times$ \\
    \quad + block-level \texttt{torch.compile} & 122.349 & 98.08 & 0.255 & $46.73\times$ \\
    \quad + FP8 DiT, graph/motion replay on & 103.098 & 116.39 & 0.215 & $55.46\times$ \\
    \quad + last-step K/V reuse & 92.015 & 130.41 & 0.192 & $62.14\times$ \\
    \bottomrule
  \end{tabular}
\end{table}

The guided multi-step teacher requires 5.7~s per 0.48~s of video, and the block-causal student with all listed steps 92.0~ms, a $62.14\times$ speedup; within the block-causal student the steps give a $2.67\times$ speedup over eager BF16, and block compilation alone doubles the throughput. The teacher's steady set contains 42 window-opening and 74 buffered calls; the BF16 bidirectional run contains 61 and 55. The latter's timed pass has no verification hooks; a separate replay check of its outputs passed. All 116 prespecified steady samples are retained, including condition-adjacent delays (p95 1553.739 ms per 12-frame output). The teacher additionally includes shape checks and attention counters, restarts from the condition reference at switches, and performs continuation-reference VAE work outside its timer. The causal runs can overlap decoding on the same GPU. Although the BF16 bidirectional run and the block-causal runs both allocate eight CPUs, their clock, reference/motion policy, noise/window handling, warmup and VAE load differ, so the step from the bidirectional row to the block-causal rows does not isolate distillation, precision or causal attention. \Cref{tab:causal_latency} compares the two attention patterns in a different harness, with FP8 and eager execution in both rows; the serving speed of the block-causal student with block compilation, CUDA graphs and last-step K/V reuse is reported in \cref{tab:serving}.

The causal eager baseline has compilation, graph/motion replay and last-step K/V reuse disabled. Three denoising steps do not imply only three model forwards: nonterminal causal blocks also run a clean-cache forward when reuse is off; terminal blocks skip it. Compilation increases observed FPS$_{\mathrm{eq}}$ by 100.43\% against eager. Graph/motion replay alone is mixed (mean FPS$_{\mathrm{eq}}$ falls from 98.08 to 96.88, or 1.22\%, while p95 time improves 3.05\%), so it is not a positive step; it remains enabled in the FP8 and reuse recipes. FP8's actual control is that graph-enabled run (123.861 ms/12f), yielding 20.14\% higher FPS$_{\mathrm{eq}}$; reuse yields 12.05\% against the FP8 row. The latter comparisons have placement/warmup differences.

\begin{table}[htbp]
  \centering
  \caption{VAE baseline and cumulative faster configurations on H100. The boundary is CPU BF16 latent through H2D, decode, uint8 postprocessing and pageable D2H; socket, queue and DiT are excluded. Each arm has three fresh processes with 384 requests each (1,152 total), decoding 12 frames per request. Internal compiled helpers of the Turbo-VAED decoder~\citep{turbovaed2026} and cuDNN benchmarking (limit 10) are enabled in every arm; outer decode compilation is off. True eager VAE was not measured.}
  \label{tab:vae_optimization_ladder}
  \small\setlength{\tabcolsep}{5pt}
  \begin{tabular}{p{0.49\textwidth}rrr}
    \toprule
    \textbf{Measured configuration} & \makecell{\textbf{Mean ms}\\\textbf{/12f}} & \textbf{FPS$_{\mathrm{eq}}$} & \makecell{\textbf{vs. BF16}\\\textbf{baseline}} \\
    \midrule
    BF16, internal compile on & 39.485 & 303.91 & $1.000\times$ \\
    \quad + calibrated INT8 VAE & 31.944 & 375.65 & $1.236\times$ \\
    \quad + uint8 postprocessing compile & 31.548 & 380.37 & $1.252\times$ \\
    \bottomrule
  \end{tabular}
\end{table}

INT8 increases observed FPS$_{\mathrm{eq}}$ by 23.61\% in the same-job BF16/INT8 comparison; only the 14 eligible convolutions are quantized and the remainder stays BF16. The postprocessing row keeps outer decode compilation off. Its actual same-job INT8 control is a separate remeasurement (31.927 ms/12f, 375.85 FPS$_{\mathrm{eq}}$), giving 1.20\% higher FPS$_{\mathrm{eq}}$; the overall $1.252\times$ ratio crosses jobs and is descriptive. Postprocessing compilation alone preserved all 384 control outputs exactly. On these 384 latents, which are also the INT8 calibration latents, INT8 decoding has a median per-frame PSNR of 51.89\,dB (minimum 50.09\,dB) and a mean SSIM of 0.9973 ($1-\mathrm{SSIM}=0.0027$) against BF16 decoding of the same latents (SSIM and PSNR as defined for \cref{tab:recovery_long60}); latents outside the calibration set are covered in the VAE and output pipeline paragraph below. Decoding under three-stream load and delivery to a receiver are reported in \cref{tab:serving,tab:receiver_serving}.

\begin{figure}[htbp]
  \centering
  \resizebox{\textwidth}{!}{\input{figs/tikz_streaming_state}}
  \caption{Condition updates in the evaluated streaming configuration. A new image, text condition, and face mask replace reference-dependent state; the previous motion block is retained, which we checked on the H100 serving path. Recovery counts outer iterations of two 12-frame blocks and restarts at each condition update.}
  \label{fig:taeu_streaming}
\end{figure}
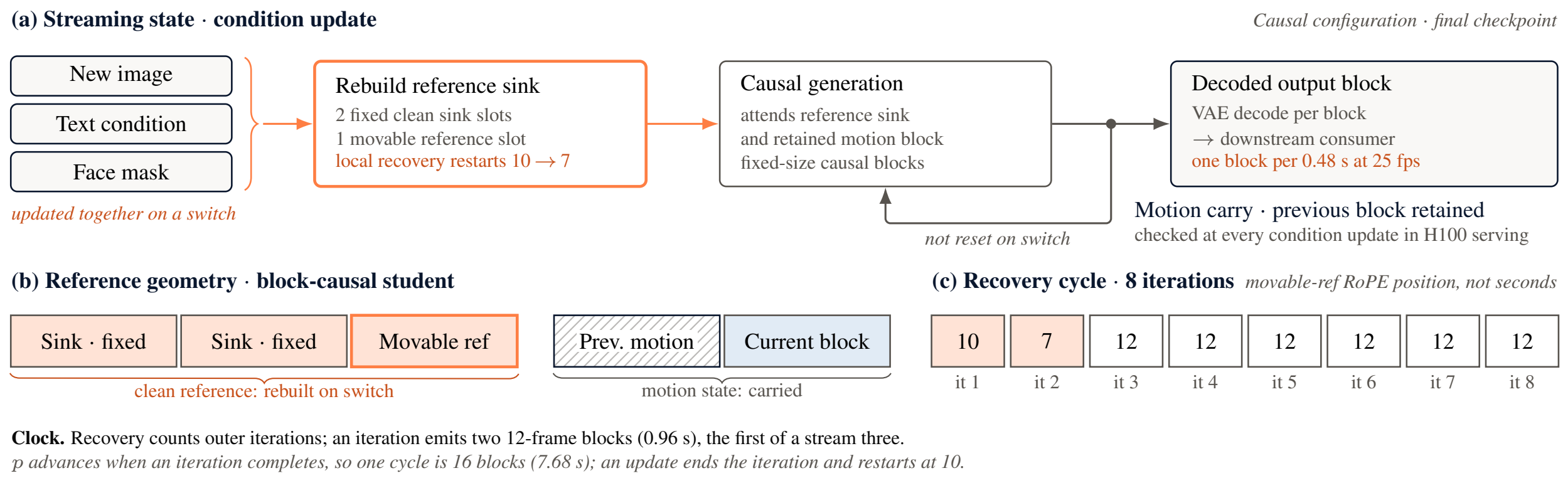

\paragraph{Streaming state and control.}
During distillation the sink block holds the reference latent and the first two generated latents; for serving we fill it with three reference copies, removing generated content from the permanent context, which improves reference similarity with a small lip-sync trade-off in the short-clip ablation (\cref{sec:ablations}). Each outer iteration reuses local rotary coordinates: the carried motion block occupies positions 1--3, and two new blocks use positions 4--6 and 7--9 (\cref{fig:sink_positions}); motion persists as coordinates are reused. The reference is cached at $(-1,0,1)$, and we \emph{re-key} only the third reference key to the read-time position $p$, leaving its value unchanged. A fixed $p=12$ improves reference similarity over $p=1$, and our \emph{recovery schedule} repeats $p=(10,7,12,\ldots,12)$ with period $P=8$ outer iterations, independently of the three denoising steps. The causal configuration retains a fixed reference sink and the preceding motion block while updating the reference's rotary position. Each outer iteration re-caches the carried motion block at positions 1--3 and then generates two 12-frame blocks (0.96\,s); the first iteration of a stream has no carried motion and generates three. The implementation sets the carried motion block to the last emitted block. The recovery phase advances when an iteration completes, so in steady state one cycle of $p=(10,7,12^{\times6})$ spans 16 blocks (7.68\,s): a short return toward the reference followed by a longer stable interval. A condition update ends the current iteration after the last emitted block, rebuilds the reference sink and restarts the local recovery phase at $p=10$; the carried motion block is kept, and the next iteration again generates two blocks. We checked this on the H100 serving path in the configuration of \cref{tab:serving}. In a per-block trace of one 120-block (57.6\,s) stream with 16 scheduled condition updates (14 with a new image and prompt, two re-applying the current ones), every outer iteration after the first started with a carried motion block (57 blocks continued an iteration, 62 started one), the read position $p$ of every block matched the phase of its iteration, and every update re-cached the sink and restarted at $p=10$ with an unchanged motion tensor. The serving harness also compares the carried motion tensor before and after each update and stops the run on a mismatch; all 840 updates (726 with a new image and prompt) in the 21 H100 streams behind the RTF rows of \cref{tab:serving} and the warm receiver row of \cref{tab:receiver_serving} passed this check (the nine streams run only for the cold receiver value are not included). Image and text conditions are updated together for emotion control. In the paired development examples, text-only updates changed some expressions but also produced artifacts; this is a qualitative observation rather than a measured alignment gain (\cref{tab:condition_control} reports automatic metrics for the two kinds of update). \Cref{fig:taeu_streaming} separates reference and motion state.  The H100 serving measurements of \cref{sec:serving} use the final checkpoint and the recovery sequence $p=(10,7,12^{\times6})$.

\begin{figure}[htbp]
  \centering
  \input{figs/tikz_sink_positions}
  \caption{Long-horizon inference. The current block attends to the preceding block and to a cached sink of three reference copies. A steady-state iteration uses motion positions 1--3 and generates blocks at positions 4--6 (shown) and 7--9. The third reference key uses position $p$, scheduled by outer iteration.}
  \label{fig:sink_positions}
\end{figure}
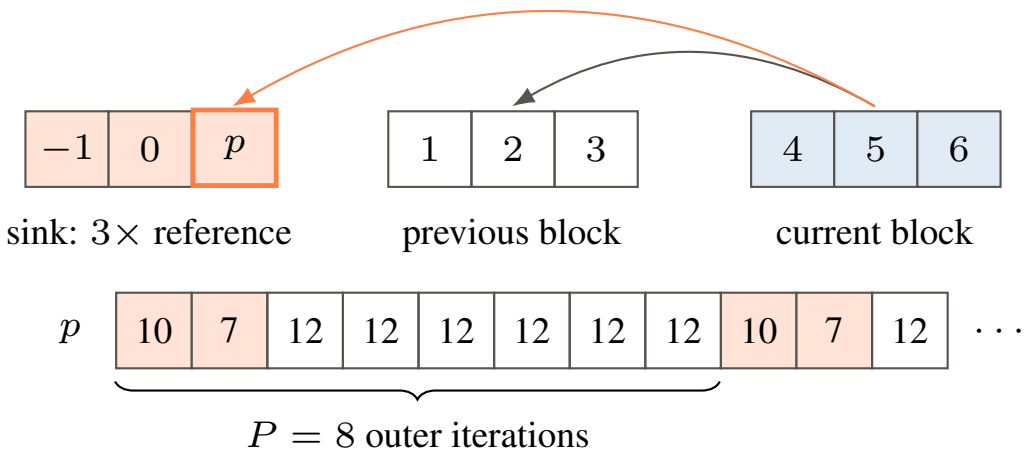

\paragraph{One-minute recovery ablation.}
We separate reference-position policy from recovery frequency on one full H100 at $480\!\times\!832$, with block-causal three-step inference. All arms prefill reference Q/K at the natural positions $[-1,0,1]$ and differ only in the position at which generated queries read the third reference key: $1$ for the fixed baseline, $12$ for fixed $p=12$, and the scheduled $p$ for recovery, re-keyed from its pre-RoPE K stash. The four policy arms share the final RL-merged checkpoint, BF16 eager DiT and BF16 VAE, reference, audio, prompt and block-indexed noise (seed 42), with compile, graph and cache approximations off; the fixed $p=12$ clips are shared between \cref{tab:recovery_drift,tab:recovery_events}. A fifth arm runs the optimized $P=8$ recipe (FP8 DiT, block compile, graph/motion replay, last-step K/V reuse, warm reference cache and INT8 VAE) and is a whole-configuration contrast. The $P=16$ arm differs from the others only in a longer warmup before generation, which covers its longer cycle; the scored generation logic is the same. The compared schedules were chosen from qualitative development sweeps over fixed positions and recovery periods.

We generate the 26 original benchmark portraits (\cref{sec:eval_sets}) in all five arms, 130 clips of 1524 frames (60.96\,s) with the original 61\,s audio, and sample identical PTS at 5\,fps in an initial $[1,5)$\,s and a final $[50,60)$\,s window. Identity distance $d_{\mathrm{ID}}=1-\cos(e(x_t),e(r))$ against the original PNG uses the 20 photorealistic references; full-frame LPIPS-AlexNet v0.1~\citep{zhang2018perceptual} uses all 26. $\Delta$ is the same case's final minus initial window mean. All samples are valid, and generation-record and decoding integrity checks passed. These are reference distances, not failure probabilities; a frozen face may also have low reference distance.

A fixed $p=12$ lowers final ID distance relative to $p=1$ by $0.0741$ (paired case-bootstrap 95\% CI $[0.0394,0.1139]$, $n=20$; \cref{tab:recovery_drift}). With recovery (\cref{tab:recovery_events}), $P=8$ has lower ID distance than fixed $p=12$ in both windows (initial $-0.0526$; final $-0.0226$, $[-0.0348,-0.0125]$), but its increase from the initial to the final window is larger by $0.0299$ ($[0.0189,0.0410]$), so the lower final distance does not show less accumulated drift than fixed $p=12$. $P=8$ and $P=16$ have identical initial windows; $P=8$ has lower final ID distance and a smaller increase by $0.0129$ ($[-0.0207,-0.0052]$, $n=20$) and lower final full-frame LPIPS by $0.0142$ ($[-0.0232,-0.0046]$, $n=26$). Intervals use 10,000 case-level bootstrap draws from one shared audio/noise condition. Lip sync, GMI and brightness drift of the 130 clips are reported in \cref{tab:recovery_sync_motion}. This protocol samples the first and last seconds of one minute, whereas the sixty-minute study below averages one frame per minute over an hour, so the two need not order the policies identically.

\begin{table}[htbp]
  \centering
  \caption{Reference-K read-position ablation without recovery on one full H100, 480p, three-step BF16 eager. Prefill Q/K is $[-1,0,1]$, with the first two read positions fixed at $-1,0$. Initial/final windows are $[1,5)$/$[50,60)$ s. ID uses 20 references and full-frame LPIPS uses 26. Lower means closer to the reference, not necessarily better animation. Across the four policy configurations of this table and \cref{tab:recovery_events}, the lowest final-window value and the lowest $\Delta$ are in \textbf{bold} and the second-lowest \underline{underlined}; initial values are not ranked.}
  \label{tab:recovery_drift}
  \small\setlength{\tabcolsep}{4pt}
  \begin{tabular}{llcccc}
    \toprule
    \textbf{Arm} & \textbf{Third K read} & \makecell{\textbf{ID}\\\textbf{initial $\to$ final}} & \textbf{$\Delta$ID} & \makecell{\textbf{LPIPS$_{\mathrm{ff}}$}\\\textbf{initial $\to$ final}} & \textbf{$\Delta$LPIPS$_{\mathrm{ff}}$} \\
    \midrule
    Fixed $p=1$ & $1$ fixed & $0.2618\!\rightarrow\!0.3022$ & $+0.0404$ & $0.1886\!\rightarrow\!0.2562$ & $+0.0675$ \\
    Fixed $p=12$ & $12$ fixed & $0.2210\!\rightarrow\!0.2281$ & $\mathbf{+0.0071}$ & $0.1501\!\rightarrow\!0.1705$ & $\mathbf{+0.0205}$ \\
    \bottomrule
  \end{tabular}
\end{table}

\begin{table}[htbp]
  \centering
  \caption{Recovery ablation with the controls and coverage of \cref{tab:recovery_drift}. Brackets repeat by outer iteration; $a^{\times k}$ means $k$ repeats. Four BF16 configurations across the two tables isolate position/recovery policy; the separated optimized row changes the whole implementation recipe. Marks as in \cref{tab:recovery_drift}; the optimized row is not ranked. The sixty-minute study is reported in \cref{tab:recovery_long60}.}
  \label{tab:recovery_events}
  \small\setlength{\tabcolsep}{4pt}
  \begin{tabular}{llcccc}
    \toprule
    \textbf{Arm} & \textbf{Third K read} & \makecell{\textbf{ID}\\\textbf{initial $\to$ final}} & \textbf{$\Delta$ID} & \makecell{\textbf{LPIPS$_{\mathrm{ff}}$}\\\textbf{initial $\to$ final}} & \textbf{$\Delta$LPIPS$_{\mathrm{ff}}$} \\
    \midrule
    Fixed $p=12$ (shared) & $[12]$ & $0.2210\!\rightarrow\!0.2281$ & $\mathbf{+0.0071}$ & $0.1501\!\rightarrow\!0.1705$ & $\mathbf{+0.0205}$ \\
    Ours ($P=8$) & $[10,7,12^{\times6}]$ & $0.1684\!\rightarrow\!\mathbf{0.2054}$ & $\underline{+0.0370}$ & $0.1056\!\rightarrow\!\mathbf{0.1385}$ & $\underline{+0.0330}$ \\
    Recovery $P=16$ & $[10,7,12^{\times14}]$ & $0.1684\!\rightarrow\!\underline{0.2183}$ & $+0.0499$ & $0.1056\!\rightarrow\!\underline{0.1527}$ & $+0.0471$ \\
    \midrule
    Optimized $P=8$ & $[10,7,12^{\times6}]$ & $0.1677\!\rightarrow\!0.1918$ & $+0.0241$ & $0.0956\!\rightarrow\!0.1128$ & $+0.0172$ \\
    \bottomrule
  \end{tabular}
\end{table}

\paragraph{Sixty-minute reference-distance study.}
We separately evaluate the same 26 references at $480\!\times\!832$, 25\,fps on one full H100 with block-causal three-step inference. The four policy configurations share the final checkpoint, BF16 eager implementation, prompt, reference, seed~42 and block-indexed noise. The first two reference K read positions remain $[-1,0]$ and the third is $p$. Fixed $p=1$ and fixed $p=12$ keep $p$ constant. Ours repeats $[10,7,12^{\times6}]$ every eight outer iterations; Recovery $P=16$ repeats $[10,7,12^{\times14}]$ every sixteen. Here $p$ is a movable \emph{read-time RoPE coordinate}: the third reference key is rebuilt from its stored pre-RoPE K at $p$, with V, cache writes, carried motion, query positions and the attention window held fixed. All arms retain the natural reference prefill $[-1,0,1]$. The cycle length counts outer iterations, independently of the three denoising steps. An outer iteration generates two 12-frame blocks (0.96\,s) after the first, which generates three, so in steady state one cycle spans 7.68\,s for Ours and 15.36\,s for Recovery $P=16$; the serving path counts iterations the same way.

Each native clip contains 90,012 frames (3600.48\,s). The source audio is approximately 61\,s of PCM repeated to the target duration, while model and motion state continue without a mid-clip reset. This is a controlled long-rollout stress test. We extract one native RGB frame at each $t_k=60k$\,s, $k=1,\ldots,60$, at the same actual PTS in every configuration: 104 clips and 6,240 snapshots. Input and frame-extraction integrity checks passed. The optimized $P=8$ recipe of \cref{tab:recovery_events} was run on the same 26 references and is reported in a separate row (26 further clips); it changes the whole implementation, so it is not part of the policy comparison.

Identity distance uses L2-normalized ArcFace embeddings~\citep{deng2019arcface}, $d_{\rm ID}(x,r)=1-e(x)^\top e(r)$, after SCRFD detection and five-landmark alignment to $112\!\times\!112$. The largest face must have a short side of at least 40\,px; a second face larger than half its area or failed alignment rejects the sample. The detector uses a $640\!\times\!640$ input and threshold~0.5. The supported ID domain is 20 human references; six stylized references are excluded from ID only. All 4,800 supported ID samples of the four policy configurations and the 1,200 of the optimized row are valid, with zero sampled detection or alignment failures. Each case must have at least 54/60 valid ID samples; rejected samples are not zero-filled.

Full-frame metrics use all 26 references and 6,240 snapshots, without crop, registration or resize. LPIPS uses the official AlexNet v0.1 calibration~\citep{zhang2018perceptual}, RGB normalization $x/127.5-1$ applied once and \texttt{normalize=False}. SSIM~\citep{wang2004ssim} uses a Gaussian window with $\sigma=1.5$, population covariance, range~255 and an RGB-channel average; we report $1-\mathrm{SSIM}$. For RGB mean squared error $\mathrm{MSE}(x,r)$, $\mathrm{PSNR}=10\log_{10}(255^2/\mathrm{MSE})$ is computed per snapshot in dB before averaging. For every metric, we first average the 60 samples of each clip, then average cases with equal weight ($N=20$ for ID, $N=26$ otherwise). All five configurations have complete common case--minute coverage. Thus \cref{tab:recovery_long60} compares measured reference distances; it does not estimate continuous failure probability, motion quality or lip sync. Lower reference distance can also favor a static image.

\begin{table}[htbp]
  \centering
  \caption{Sixty-minute reference-similarity ablation on H100, 480p, three-step inference. Each entry averages scores against the original reference over sixty frames sampled at one-minute intervals per clip, then equally across cases. ID uses 20 human cases; full-frame metrics use all 26 cases. Among the four matched policy configurations, the best value is in \textbf{bold} and the second-best \underline{underlined}; the optimized row is not ranked. Ours uses the eight-iteration movable-reference schedule; Recovery $P=16$ doubles that period. The separated optimized row uses the same schedule with the FP8 DiT and INT8 decoder recipe of \cref{tab:recovery_events} and changes the whole implementation.}
  \label{tab:recovery_long60}
  \small\setlength{\tabcolsep}{7pt}
  \begin{tabular}{lrrrr}
    \toprule
    \textbf{Configuration} & \textbf{ID distance} $\downarrow$ & \textbf{LPIPS} $\downarrow$ & $\mathbf{1-SSIM}$ $\downarrow$ & \textbf{PSNR (dB)} $\uparrow$ \\
    \midrule
    Fixed $p=1$ & 0.2955 & 0.2722 & 0.3808 & 17.01 \\
    Fixed $p=12$ & 0.2265 & 0.1917 & 0.3263 & 19.39 \\
    Recovery $P=16$ & \underline{0.2075} & \underline{0.1507} & \underline{0.2938} & \underline{20.51} \\
    Ours ($P=8$) & \textbf{0.1925} & \textbf{0.1321} & \textbf{0.2733} & \textbf{21.32} \\
    \midrule
    Optimized $P=8$ & 0.1730 & 0.1091 & 0.2542 & 22.24 \\
    \bottomrule
  \end{tabular}
\end{table}

A distant fixed position ($p=12$) improves every reported reference-similarity metric over the initial reference position ($p=1$). Recovery with $P=8$ further reduces mean identity distance from 0.2265 to 0.1925 and LPIPS from 0.1917 to 0.1321, also outperforming $P=16$. Reference-distance metrics alone do not capture the visual evidence of the timelines below or establish continuous artifact rates and hour-long lip-sync quality. Per-frame distances and per-case means are retained, and all coverage and integrity checks passed. These measurements describe the stated sixty-minute protocol.

\begin{figure}[!htbp]
  \centering
  \includegraphics[width=\textwidth,height=0.73\textheight,keepaspectratio]{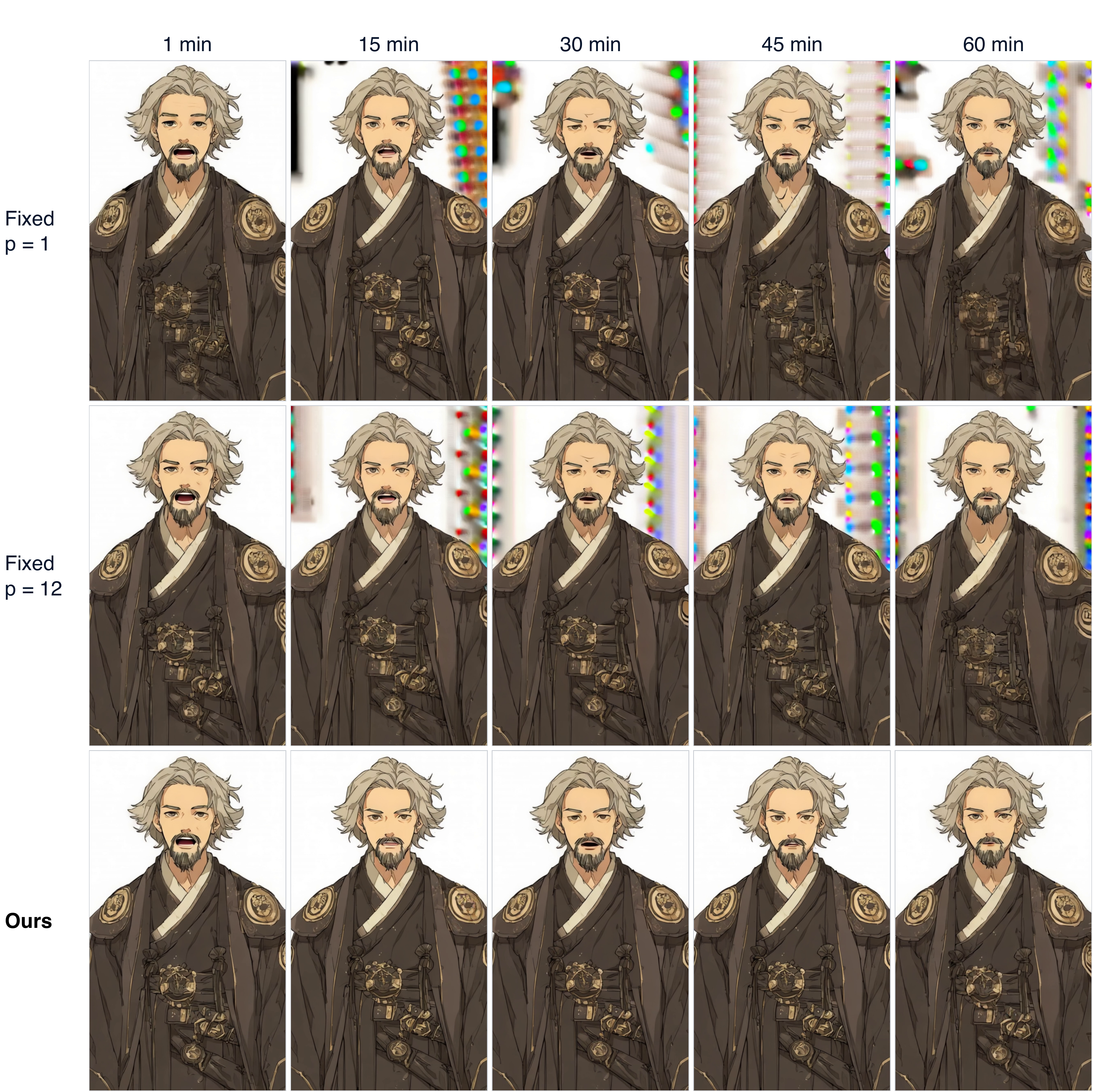}
  \caption{Selected sixty-minute qualitative comparison of a stylized character. Columns are 1, 15, 30, 45 and 60 minutes; rows are fixed reference-K read position $p=1$, fixed $p=12$, and Ours with $[10,7,12^{\times6}]$ repeated every eight outer iterations. The first two K positions remain $[-1,0]$. Original full-frame snapshots are matched across all three rows. This stylized case is included in full-frame metrics, but is outside the human-face ID domain.}
  \label{fig:recovery_long60_case032}
\end{figure}

\begin{figure}[!htbp]
  \centering
  \includegraphics[width=\textwidth,height=0.73\textheight,keepaspectratio]{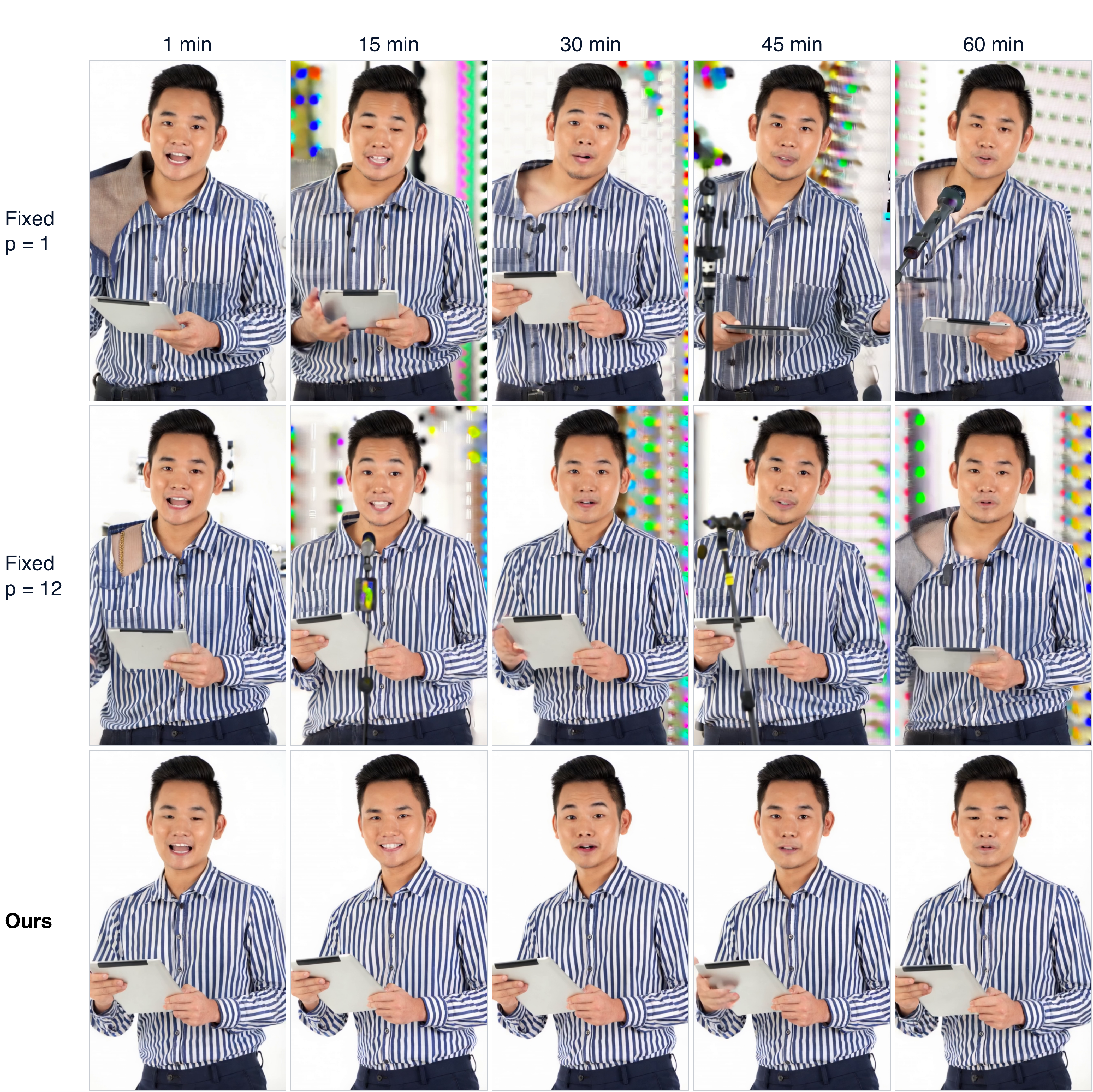}
  \caption{Selected sixty-minute qualitative comparison of a human reference, with the same rows, columns and controls as \cref{fig:recovery_long60_case032}. Each column uses the same elapsed timestamp in every row. These selected snapshots are qualitative illustrations; the population-level reference-distance means are reported separately in \cref{tab:recovery_long60}.}
  \label{fig:recovery_long60_case023}
\end{figure}

\paragraph{Selected qualitative timelines.}
\Cref{fig:recovery_long60_case032,fig:recovery_long60_case023} show two selected cases, a stylized character and a human reference, at 1, 15, 30, 45 and 60 minutes. Both figures compare fixed $p=1$, fixed $p=12$ and Ours using exactly matched native frames from the same sixty-minute cohort; no frame is cropped or retouched. The examples illustrate sampled appearance across time. In the displayed frames, the rollouts with a fixed position develop colored streaks and background corruption, which are absent from the recovery frames, and the mouth shape changes across the recovery snapshots rather than repeating a static image. They are not a failure-rate estimate, and shaking or lip-sync requires the associated video rather than isolated frames.

\FloatBarrier

\paragraph{Precision and cache reuse.}
The measured H100 recipe runs the DiT linear layers in FP8 and keeps the Q/K projections of blocks 0--9 in BF16; these blocks are a fixed choice, not the result of a sensitivity search. RTX PRO 6000 uses selective NVFP4 that keeps 69 of 420 linear layers in BF16, the text cross-attention K/V of all 30 blocks and the nine linear layers with the largest single-layer NVFP4 error; text K/V is cached for an unchanged condition and refreshed when that condition changes. A separate optimization reuses the last denoising step's K/V for the next block instead of issuing an additional clean-cache forward. This approximation changes the context seen by that block; it is enabled in the serving configuration that generates all \baram{} clips of the main comparison. CUDA-graph replay reduces launch overhead, while asynchronous VAE decoding and device-to-host transfer overlap generation with output preparation. Reference preprocessing can cache the latent, landmarks, and mask; an image-file cache alone does not remove this work. These mechanisms address different boundaries, and gains from different runs are not added together. The precision arms also differ in their BF16 keep sets and quantization granularity, so FP8 versus NVFP4 is not a single-factor comparison. 

\paragraph{Compilation, kernels and memory.}
The optimization stack combines block-level \texttt{torch.compile} with static incremental-attention paths, cached real-valued RoPE tables, compact timestep embeddings where enabled, and whole-generator CUDA Graph replay. These are distinct mechanisms: compilation fuses eligible operations, while replay removes repeated host dispatch. Nested helper compilation is disabled on the static path so the enclosing block can fuse it. Attention backend selection is hardware-specific; the PRO 6000 implementation prioritizes cuDNN SDPA. Graphs require stable K/V and cross-attention storage updated in place. Graph signatures bind shape, dtype, mask, rotary-position map, per-block reference positions and movable-slot layout; changing reference/motion contents live in stable buffers updated in place. Cached real RoPE tables must preserve movable-reference re-keying, so their numerical precision is part of the configuration.

\Cref{tab:optimization_stack} records the remaining mechanisms. In the measured MIG serving, T5 runs in the shared decoder process (VAE and T5 about 14.4\,GiB in a 1g.20gb slice), and each FP8 DiT lane with 32 graphs and four warm references peaks at 17.9\,GiB reserved inside a 2g.20gb slice. Graph memory-pool sharing and reference-preprocessing caching are listed in \cref{tab:optimization_stack}. Graph and compiler runtime-signature coverage, including same-condition reapplication and changes to a new condition, is checked before and after measurement. Cold start, warmup and steady-state timings are reported separately.

\paragraph{VAE and output pipeline.}
The shared decoder is the distilled Turbo-VAED decoder~\citep{turbovaed2026}; its INT8 recipe quantizes 14 heavy $3\!\times\!3\!\times\!3$ stride-one Conv3D layers with input channels at least 128. Input/output convolutions, the middle block and other ineligible convolutions remain BF16. SmoothQuant~\citep{smoothquant2023} uses channel-wise activation calibration with $\alpha=0.5$, output-channel weight scales and cuDNN INT8 tensor-core convolutions with BF16 output. Calibration is tied to actual latent shapes and distributions; decoder, geometry or DiT/RL changes require renewed checks. The serving decoder was recalibrated on 384 actual latents; its acceptance was not exact pixel equality. To measure its distance from BF16 decoding, we decoded 624 final-checkpoint latents captured from the FP8 DiT path (12-frame chunks at $480\times832$ with one context latent) with both the BF16 and the INT8 decoder on H100 under the serving decoder options, and compared the uint8 RGB outputs frame by frame (7,488 frames), using the SSIM and PSNR definitions given for \cref{tab:recovery_long60}. On the 384 calibration latents (three characters), the median per-frame PSNR is 51.89\,dB (5th percentile 51.04\,dB, minimum 50.09\,dB) and the mean SSIM is 0.9973 (minimum 0.9967). On 240 latents from two repeated runs of one further single-stream scenario, none of which occurs in the calibration set but which use one of its three characters, the median PSNR is 51.36\,dB (5th percentile 50.68\,dB, minimum 50.07\,dB) and the mean SSIM is 0.9971 (minimum 0.9966). Over all frames the mean absolute difference is 0.40 of 255 levels, at least 99.1\% of the values in every frame differ by at most two levels, and the largest single difference is 37 levels; PSNR decreases by about 1\,dB from the first to the last frame of a chunk. These are numerical distances to BF16 decoding; they are not a perceptual study and do not cover characters outside the calibration set.

Decoder compilation covers full/chunk entry points where enabled; uint8 postprocessing fusion is a separate option. Direct uint8 handoff avoids redundant CPU float conversion and requantization. Async requests, pinned D2H rings, completion-event waits outside the GPU lock, raw uint8 responses and flush priority reduce distinct parts of queue/decode/transfer/serialization cost. They are separate options, not all enabled in every measured configuration. Standalone decode throughput does not establish capacity under load. The shared decoder serves the streams with batch-size-one requests rather than one three-stream batch.

\begin{table}[htbp]
  \centering
  \caption{H100 / RTX PRO 6000 optimization mechanisms. This is a mechanism and applicability map, not a claim that every option is enabled together or that independent speedups multiply.}
  \label{tab:optimization_stack}
  \small\setlength{\tabcolsep}{4pt}
  \begin{tabular}{p{0.18\textwidth}p{0.37\textwidth}p{0.37\textwidth}}
    \toprule
    \textbf{Boundary} & \textbf{Mechanism} & \textbf{Applicability / retained limitation} \\
    \midrule
    DiT precision & H100: per-row FP8 with BF16 Q/K in blocks 0--9; RTX PRO 6000: selective NVFP4 with 69 of 420 linears in BF16 & Keep set and granularity differ between the two recipes. \\
    DiT calls / cache & Skip redundant reference-only forwards and unread terminal cache fills; last-step K/V reuse & K/V reuse changes the context and is an approximation. \\
    Compiled execution & Block-static compile, static chunk attention, real RoPE tables, compact time embedding, SDPA & Position maps and RoPE precision are part of the configuration; backend is hardware-specific. \\
    Graph / memory & Whole-forward replay; stable in-place caches; shared graph pools; T5 in the shared decoder process & Pool sharing requires non-overlapping replays. \\
    Inputs / overlap & Reference latent/landmark/mask cache; prefetch; pinned noise H2D; async decode and stream-tail draining & Run-ahead is bounded; condition changes stay ordered. \\
    Decoder compute & Turbo-VAED; calibrated 14-layer SmoothQuant INT8; optional full/chunk compile & Measured with batch-size-one requests; calibration is specific to latent shapes and distributions. \\
    Temporal decode & Chunking, context reuse and $K$-iteration aggregation & The RTX PRO 6000 recipe decodes chunks with one context block. Larger chunks trade latency/memory for throughput. \\
    Output / server & GPU uint8 postprocess; pinned D2H ring/event; wait outside lock; raw frames; non-preemptive flush priority & Buffer leases keep per-stream order across ring reuse. \\
    Host / warmup & Async save, bounded FIFO/backpressure; shape/stride warmup; persistent compiler caches & Cold start, warmup and steady state are timed separately. \\
    \bottomrule
  \end{tabular}
\end{table}

\paragraph{Rejected or conditional alternatives.}
The H100 decoder measurements did not justify aggregating more iterations per decode, cross-stream batching, forced channels-last/FP16, max-autotune, cuDNN benchmarking alone, slab re-decoding or the tested TensorRT conversion as general improvements; FP8 convolution and per-stream partial decoding were not adopted either. On RTX PRO 6000, a $1g\!\times\!4$ MIG layout could not meet the three-stream demand of 75 output fps: the decoder reached about 70 fps and the DiT chunk RTF reached 1.00. On H100, MPS with graph replay gave no gain for three loaded streams, and SM caps improved timing only while producing invalid black frames.

\subsection{Serving}
\label{sec:serving}

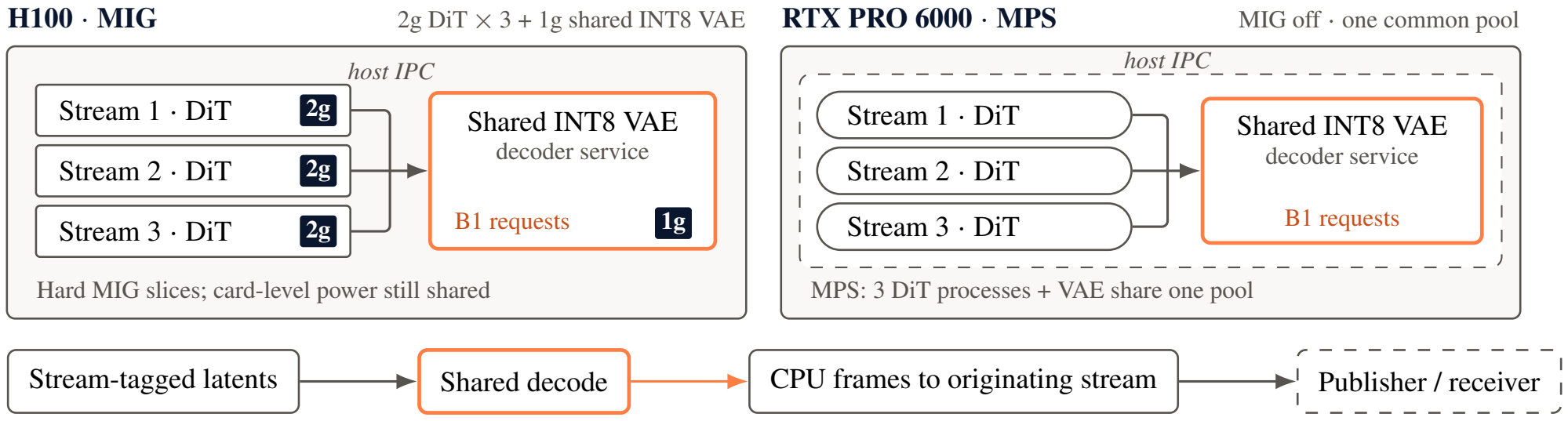
\begin{figure}[htbp]
  \centering
  \resizebox{0.8\textwidth}{!}{\input{figs/tikz_serving_layout}}
  \caption{Three DiT streams with one shared VAE decoder on a single physical GPU. H100 assigns separate MIG instances to three DiTs ($2g$ each) and the decoder ($1g$); RTX PRO 6000 runs three DiT processes and the shared decoder under MPS with MIG disabled. MPS has no fixed three-way hardware partition. Queueing, decode and D2H remain shared costs. These are the measured serving layouts of \cref{tab:serving,tab:receiver_serving}.}
  \label{fig:shared_vae_architecture}
\end{figure}

\paragraph{Three DiTs, one decoder.}
\Cref{fig:shared_vae_architecture} makes decoder sharing explicit. Each DiT stream retains its own reference, motion and attention state and submits its latent blocks, tagged with the stream, to one decoder service; decoded frames return to the originating stream. H100 MIG partitions assigned compute/memory resources, while card-level resources such as power remain shared. Both layouts use a socket decoder; the H100 MIG path stages latents and frames through host memory rather than MIG peer-to-peer transfer. PRO 6000 MPS shares the same card's resources among all four processes; three streams do not imply three fixed GPU thirds. Separating decoding releases DiT resources, but can move the bottleneck into a shared decode queue. On RTX PRO 6000 the initial full decode of each request is also submitted asynchronously to the decoder.

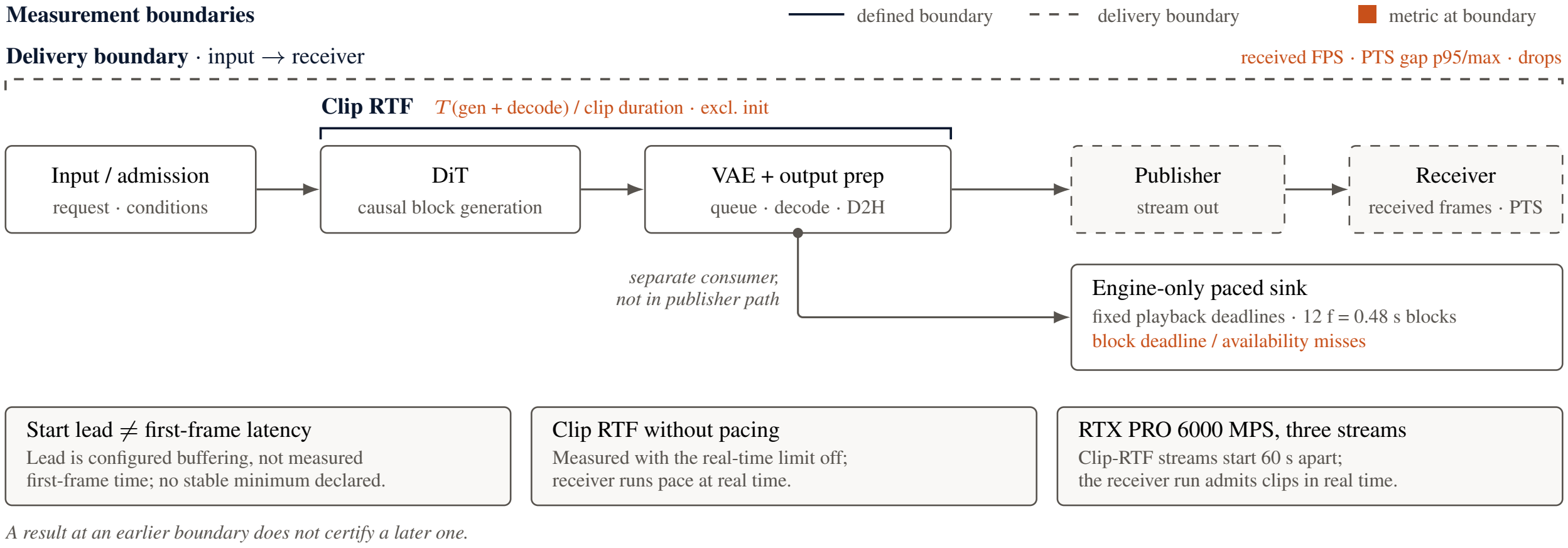
\begin{figure}[htbp]
  \centering
  \resizebox{\textwidth}{!}{\input{figs/tikz_measurement_boundaries}}
  \caption{Measurement boundaries. Clip RTF ends at decoded output; an engine-sink deadline adds a paced consumer; delivery measurements extend through the publisher to the receiver. A result at an earlier boundary does not certify a later one.}
  \label{fig:measurement_boundaries}
\end{figure}

We define clip real-time factor as $\mathrm{RTF}_{\mathrm{clip}}=T_{\mathrm{generation+decode}}/(N_{\mathrm{frames}}/f_{\mathrm{out}})$, excluding initialization unless stated. This quantity does not measure publisher or receiver delay (\cref{fig:measurement_boundaries}). For paced streaming we separately measure chunk availability against a fixed playback clock and receiver frame timestamps. Condition-response latency is the time from a scheduled condition change to the first frame generated under the new condition, measured at the decoded output and at the receiver; the clock starts either once the change has been applied to the stream or, where stated, when the stream takes up the change, before any draining, installation or switch between listening and speaking. Start lead is configured buffering, not measured first-frame latency. MIG and MPS allocate resources differently, so each layout is measured separately with one shared decoder.

\Cref{tab:serving,tab:receiver_serving} report the final-checkpoint serving measurements.

\begin{table}[htbp]
  \centering
  \caption{Final-checkpoint clip RTF and time to first decoded output on H100 and RTX PRO 6000. RTF is unpaced generation and decoding time divided by video duration. Cold and warm start times use the backend-specific clocks described below.}
  \label{tab:serving}
  \small\setlength{\tabcolsep}{4pt}
  \begin{tabular}{llcccc}
    \toprule
    \textbf{GPU / allocation} & \textbf{DiT / cache} & \textbf{Streams} & \textbf{RTF mean} & \textbf{RTF p95} & \makecell{\textbf{First frame (s)}\\\textbf{cold / warm}} \\
    \midrule
    H100 / full GPU       & FP8 / last-step K/V & 1 & 0.293 & 0.294 & 0.17 / 0.33 \\
    H100 / $2g\!\times\!3+1g$ MIG & FP8 / last-step K/V & 3 & 0.896 & 0.910 & 0.42 / 0.84 \\
    RTX PRO 6000 / full   & NVFP4 / last-step K/V & 1 & 0.382 & 0.387 & 22.06 / 1.90 \\
    RTX PRO 6000 / MPS    & NVFP4 / last-step K/V & 3 & 0.930 & 0.961 & 24.53 / 3.96 \\
    \bottomrule
  \end{tabular}
\end{table}

Every H100 stream runs the frozen H100 configuration (FP8 per-row DiT with BF16 Q/K in blocks 0--9, block compile, 32 CUDA graphs, last-step K/V reuse at $t{=}636$ with terminal skip, four warm reference entries) and all streams share one calibrated INT8 Turbo-VAED decoder process. The three H100 streams use three different characters with their own references, audio and condition schedules, warm up on one default reference, pass a 32-chunk post-READY warm barrier and then start at one common admission time, so their scored windows overlap in real time. Clip RTF is measured with the worker's real-time rate limit disabled, so it is generation plus decode time without pacing sleep; receiver measurements pace output at real time with a 1\,s lead and a paced publisher that sends each decoded frame over a local socket to a separate receiver process. That boundary excludes WebRTC encoding and the network. On the H100 MIG layout the shared $1g$ decoder, not the $2g$ DiT instances, sets the pace: a chunk spends about 0.31\,s in a DiT instance and 0.13\,s in the decoder, so three streams keep the decoder busy for about 0.40\,s of every 0.48\,s chunk period. The RTX PRO 6000 rows run a separate implementation path with the same receiver boundary, not the H100 configuration: selective NVFP4 that keeps 69 of 420 linears in BF16 (the text cross-attention K/V of all 30 blocks and the nine linears with the largest single-layer NVFP4 error), last-step K/V reuse at $t{=}636$, cuDNN-prioritized SDPA, chunk decoding with one context block, the initial full decode submitted asynchronously to the shared decoder, and streams started 60\,s apart under MPS. There each clip is one request and three warm clips precede the scored clips in every stream; clip RTF is again measured without pacing, while the receiver run admits each clip in real time. The H100 serving path with the same selective NVFP4 recipe does not reach real time on this card: on one RTX PRO 6000 it measured a mean clip RTF of 0.457 with one stream and 1.06 with three MPS streams (1.03 with cuDNN SDPA), with the GPU saturated. The remaining changes of that path (chunk decoding with one context block, the asynchronous initial full decode and the request-level stream structure) bring the three-stream value to 0.930. The full-GPU H100 run uses a different physical GPU and host than the MIG runs, which limits its interpretation to capacity, and the GPU configurations differ in implementation, workload and first-output timing boundaries; they are not matched hardware or startup-latency comparisons. For comparison, LongCat-Video-Avatar measured at the same generation-plus-decode boundary on one H100 without pacing, after one model load and one excluded warm-up run (\cref{sec:baselines}), takes 231.83~s for 13.32~s of video, an RTF of 17.40. The clip workloads differ. 

\paragraph{Clip workloads.}
On the full H100 we measured three stream-clips with the same harness as on MIG. The DiT and decoder overlap on the same SMs, taking 0.12\,s and 0.065\,s per chunk, respectively. On MIG we measured nine stream-clips of 1440 frames (57.6\,s) each.
On RTX PRO 6000 (600\,W, MIG disabled), requests were admitted back to back. Each covered about 28\,s of audio (697 frames on average). Clip RTF was measured from admission to the last decoded chunk, divided by $N_{\mathrm{frames}}/25$\,s. We scored 30 clips per stream after warm-up, giving 30 clips on the full GPU and 90 under MPS. One MPS server served all streams and the decoder, with \texttt{CUDA\_MPS\_ACTIVE\_THREAD\_PERCENTAGE} unset (100\%). The three stream means were 0.928, 0.910 and 0.953, with a maximum of 0.967 and no scored clip at or above 1.

\paragraph{Receiver workloads and delivery.}
For \cref{tab:receiver_serving}, each of the nine H100 MIG streams received 6900 frames over 276\,s. In each group of three, the streams overlapped for 275\,s (6886--6893 frames per stream). All nine had the same fps and PTS gaps. Drop and duplicate counts cover 62{,}100 expected frames. Receiver arrival gaps were 41.5\,ms at p95 and 59.9\,ms at maximum. Publisher-side underflows were also zero. All 575 decoded-chunk hashes of each stream matched at the receiver.

\begin{table}[htbp]
  \centering
  \caption{Final-checkpoint receiver measurements with three overlapping streams. Frame gaps use presentation timestamps. Drops and duplicates count frames, and underflows count playout events with a 100\,ms lead. First-frame times include the 1\,s publisher lead.}
  \label{tab:receiver_serving}
  \small\setlength{\tabcolsep}{4pt}
  \begin{tabular}{lccccc}
    \toprule
    \textbf{GPU / allocation} & \textbf{Received fps} & \makecell{\textbf{PTS gap (ms)}\\\textbf{p95 / max}} & \makecell{\textbf{Drop /}\\\textbf{duplicate}} & \textbf{Underflow} & \makecell{\textbf{First frame (s)}\\\textbf{cold / warm}} \\
    \midrule
    H100 / $2g\!\times\!3+1g$ MIG & 25.00 & 40 / 40 & 0 / 0 & 0 & 1.64 / 1.64 \\
    RTX PRO 6000 / MPS   & 25.00 & 40 / 40 & 0 / 0 & 4 & 26.28 / 4.12 \\
    \bottomrule
  \end{tabular}
\end{table}

On RTX PRO 6000 MPS, each stream had its own publisher process and admitted the next clip when the preceding audio ended. The 90 scored stream-clips covered 62{,}730 expected frames. The lowest per-clip received rate was 24.88 fps, and receiver arrival gaps were 48.4\,ms at p95 and 148.9\,ms at maximum. The four underflows totaled 137\,ms. One frame had not been decoded when due, and the publisher sent the other three late. All 1{,}410 decoded-chunk hashes matched at the receiver. Each hash is the SHA-256 of the exact frame bytes offered for one decoder job (about 44 frames).

\paragraph{First-output timing by backend.}
First-output timings of the two backends use different boundaries (\cref{tab:serving,tab:receiver_serving}), so we compare the backends by clip RTF only.
\begin{itemize}
  \item \textbf{H100, decoded output.} Warm is common admission to the first scored decoded chunk after a 32-chunk post-READY warm barrier. Cold is READY to the first decoded output of a freshly started service. Model load and compilation precede READY (1442--1807\,s on MIG and 1056--1144\,s on the full GPU) and are excluded from both values.
  \item \textbf{H100, receiver.} Admission to the first frame at the receiver, including the 1\,s configured publisher lead. Warm admits after the 32-chunk barrier, cold after 10 post-READY chunks. We measured the shorter barrier on nine streams on another H100 with the same MIG layout, with all CPUs on one NUMA node. The mean was 1.64\,s and p95 was 1.91\,s, versus a warm p95 of 1.85\,s. The shorter barrier did not delay the first received frame.
  \item \textbf{RTX PRO 6000, decoded output.} Admission to the first decoded chunk of a request. Cold is the first clip of a freshly started stream process, which includes the compilation and graph capture done on the first request. Warm is the mean over the scored clips.
  \item \textbf{RTX PRO 6000, receiver.} Admission to the first received frame, including the 1\,s publisher lead. Warm is the first scored clip, cold the first clip of a fresh stream process. Later clips of a stream also wait for the previous clip's playback, so they are not used.
\end{itemize}
H100 cold values therefore exclude compilation and RTX PRO 6000 cold values include it. Neither column is a startup-latency ranking of the two GPUs.

\paragraph{Condition-response latency.}
Condition-response latency is measured in the H100 runs of \cref{tab:serving,tab:receiver_serving}. Each stream's schedule changes its condition at a 12-frame chunk boundary every 4--14 chunks, and the first frame generated under the new condition always belongs to the next chunk. The clock (one host's monotonic clock) starts once the change has been applied, that is, after in-flight decodes are drained, the new reference and text conditioning is installed, and the stream has switched between listening and speaking where the change requires it. Changes are scheduled at chunk boundaries, so the wait of a request that arrives while a chunk is being generated, and any pacing wait before the next chunk, are not included. Over the 567 changes to a different reference image and text in the nine paced H100 MIG streams of \cref{tab:receiver_serving}, the first affected frame is decoded after a median of 0.64\,s (p95 0.73\,s, maximum 0.80\,s; 1.3--1.7 chunk periods of 0.48\,s) and reaches the receiver after a median of 1.95\,s (p95 2.06\,s, maximum 2.14\,s). The receiver value is set by the 1\,s publisher lead and the frames already queued for playback: each such frame reached the receiver 0.3--9.4\,ms after the publisher's scheduled send time. In these paced streams, before the clock starts, draining waits at most 0.72\,s (about 21\,ms on average over all scheduled changes). Measured from the end of draining over all scheduled changes, which adds installation and the switch between listening and speaking to generation and decoding, the first affected frame is decoded after 0.67\,s on average (at most 1.02\,s) for a reference the stream has already used and after 1.02\,s on average (at most 1.49\,s) the first time a stream uses a reference, the latter including the nine initial conditions. In an additional paced run with one stream on the full H100 (same serving configuration, 575 chunks, 66 such changes), the clock starts when the stream takes up the change, before draining, installation and the switch between listening and speaking: the first affected frame is decoded after a median of 0.24\,s (p95 0.28\,s, maximum 0.36\,s at the stream's first change; 0.5--0.8 chunk periods) and reaches the receiver after a median of 1.30\,s (p95 and maximum 1.33\,s). Nothing was in flight at these changes, so draining took no time, and applying the change, including installation and the switch between listening and speaking, took 23\,ms at the median (at most 0.11\,s, at the stream's first change). Without pacing, the decoded-output median/p95/maximum are 0.71/0.84/0.87\,s over the 117 such changes in the nine H100 MIG stream-clips of \cref{tab:serving} and 0.25/0.28/0.30\,s over 42 such changes with one stream on the full H100; there the drain before the clock is longer, about 0.47\,s on average (at most 0.79\,s) on MIG and about 0.05\,s (at most 0.07\,s) on the full H100. None of these values is an end-to-end latency: they exclude network transport and audio-encoder lookahead.

%% file: figs/tikz_sink_positions.tex
\providecolor{figBlue}{rgb}{0.21,0.49,0.74}
\begin{tikzpicture}[font=\scriptsize, x=1mm, y=1mm, >={Latex[length=1.5mm]},
    cell/.style={draw=neoMuted, line width=0.4pt, minimum width=5.5mm, minimum height=5mm, inner sep=0pt, anchor=south west},
    pcell/.style={cell, minimum width=5mm}]
  \node[cell, fill=neoAccent!22] at (0, 0) {$-1$};
  \node[cell, fill=neoAccent!22] at (5.5, 0) {$0$};
  \node[cell, fill=neoAccent!22, draw=neoAccent, line width=0.9pt] at (11, 0) {$p$};
  \foreach \i/\v in {0/1,1/2,2/3} { \node[cell] at (24+\i*5.5, 0) {$\v$}; }
  \foreach \i/\v in {0/4,1/5,2/6} { \node[cell, fill=figBlue!15] at (48+\i*5.5, 0) {$\v$}; }
  \node[anchor=north] at (8.25, -0.8) {sink: $3\times$ reference};
  \node[anchor=north] at (32.25, -0.8) {previous block};
  \node[anchor=north] at (56.25, -0.8) {current block};
  \draw[->, neoMuted] (56.25, 5.4) to[bend right=30] (32.25, 5.4);
  \draw[->, neoAccent] (56.25, 5.4) to[bend right=30] (13.75, 5.4);
  \node[anchor=east] at (5, -9.5) {$p$};
  \foreach \i/\v in {0/10, 1/7, 8/10, 9/7} { \node[pcell, fill=neoAccent!22] at (6+\i*5, -12) {\v}; }
  \foreach \i in {2,3,4,5,6,7,10} { \node[pcell] at (6+\i*5, -12) {12}; }
  \node[anchor=west] at (61.5, -9.5) {$\cdots$};
  \draw[decorate, decoration={brace, mirror, amplitude=1.2mm}] (6, -12.8) -- (46, -12.8) node[midway, below=1.4mm] {$P=8$ outer iterations};
\end{tikzpicture}

%% file: figs/tikz_streaming_state.tex
\providecolor{figBlue}{rgb}{0.21,0.49,0.74}
\begin{tikzpicture}[x=1mm, y=1mm, font=\scriptsize,
  box/.style={draw=neoMuted, line width=0.5pt, rounded corners=2pt, fill=white, inner sep=0pt},
  new/.style={box, draw=neoAccent, line width=0.9pt},
  io/.style={box, draw=neoPrimary, fill=neoSurface},
  inp/.style={io, minimum width=24mm, minimum height=4.3mm},
  cell/.style={draw=neoMuted, line width=0.5pt, fill=white, minimum width=18mm, minimum height=5.6mm, inner sep=0pt},
  pcell/.style={draw=neoMuted, line width=0.5pt, fill=white, minimum width=7.9mm, minimum height=5.6mm, inner sep=0pt},
  arr/.style={-{Latex[length=1.8mm]}, line width=0.6pt, color=neoMuted},
  acc/.style={arr, color=neoAccent},
  note/.style={font=\tiny, color=neoMuted, inner sep=0pt},
  ttl/.style={font=\scriptsize\bfseries, color=neoPrimary, anchor=base west, inner sep=0pt}]

  \node[ttl] at (0, 50.6) {(a) Streaming state $\cdot$ condition update};
  \node[note, font=\tiny\itshape, anchor=base east] at (168, 50.6) {Causal configuration $\cdot$ final checkpoint};

  \node[inp] (i1) at (12, 45.2) {New image};
  \node[inp] (i2) at (12, 40.0) {Text condition};
  \node[inp] (i3) at (12, 34.8) {Face mask};
  \draw[decorate, decoration={brace, amplitude=1.4mm}, color=neoAccent, line width=0.5pt] (25.4, 47.2) -- (25.4, 32.8);
  \node[note, font=\tiny\itshape, color=neoLink, anchor=base west] at (0, 29.6) {updated together on a switch};

  \node[new, minimum width=36mm, minimum height=13.6mm] (b2) at (51, 40) {};
  \node[anchor=west, inner sep=0pt] at (35.2, 44.2) {Rebuild reference sink};
  \node[note, anchor=west] at (35.2, 41.0) {2 fixed clean sink slots};
  \node[note, anchor=west] at (35.2, 38.4) {1 movable reference slot};
  \node[note, anchor=west, color=neoLink] at (35.2, 35.8) {local recovery restarts 10\,$\rightarrow$\,7};

  \node[box, minimum width=36mm, minimum height=13.6mm] (b3) at (95, 40) {};
  \node[anchor=west, inner sep=0pt] at (79.2, 44.2) {Causal generation};
  \node[note, anchor=west] at (79.2, 41.0) {attends reference sink};
  \node[note, anchor=west] at (79.2, 38.4) {and retained motion block};
  \node[note, anchor=west] at (79.2, 35.8) {fixed-size causal blocks};

  \node[io, minimum width=42mm, minimum height=13.6mm] (b4) at (147, 40) {};
  \node[anchor=west, inner sep=0pt] at (128.2, 44.2) {Decoded output block};
  \node[note, anchor=west] at (128.2, 41.0) {VAE decode per block};
  \node[note, anchor=west] at (128.2, 38.4) {$\rightarrow$ downstream consumer};
  \node[note, anchor=west, color=neoLink] at (128.2, 35.8) {one block per 0.48 s at 25 fps};

  \draw[acc] (27.4, 40) -- (b2.west);
  \draw[acc] (b2.east) -- (b3.west);
  \draw[arr] (b3.east) -- (b4.west);
  \fill[neoMuted] (119.5, 40) circle (0.55);
  \draw[arr, rounded corners=1.5pt] (119.5, 40) -- (119.5, 29.2) -- (95, 29.2) -- (b3.south);
  \node[anchor=base west, inner sep=0pt, color=neoPrimary] at (122, 29.9) {Motion carry $\cdot$ previous block retained};
  \node[note, anchor=base west] at (122, 27.3) {checked at every condition update in H100 serving};
  \node[note, font=\tiny\itshape, anchor=north] at (107.2, 28.4) {not reset on switch};

  \node[ttl] at (0, 22.2) {(b) Reference geometry $\cdot$ block-causal student};
  \node[cell, fill=neoAccent!22] (s1) at (9, 16.4) {Sink $\cdot$ fixed};
  \node[cell, fill=neoAccent!22] (s2) at (27.5, 16.4) {Sink $\cdot$ fixed};
  \node[cell, fill=neoAccent!22, draw=neoAccent, line width=0.9pt] (s3) at (46, 16.4) {Movable ref};
  \node[cell, draw=neoPrimary, pattern=north east lines, pattern color=neoMuted!40] (m1) at (68, 16.4) {};
  \node[fill=white, inner sep=0.9pt] at (68, 16.4) {Prev.\ motion};
  \node[cell, fill=figBlue!15] (c1) at (86.5, 16.4) {Current block};
  \draw[decorate, decoration={brace, amplitude=3pt, mirror}, color=neoLink] ($(s1.south west)+(0, -0.6)$) -- ($(s3.south east)+(0, -0.6)$)
    node[midway, below=3pt, note, color=neoLink] {clean reference: rebuilt on switch};
  \draw[decorate, decoration={brace, amplitude=3pt, mirror}, color=neoMuted] ($(m1.south west)+(0, -0.6)$) -- ($(c1.south east)+(0, -0.6)$)
    node[midway, below=3pt, note] {motion state: carried};

  \node[ttl] at (100, 22.2) {(c) Recovery cycle $\cdot$ 8 iterations};
  \node[note, font=\tiny\itshape, anchor=base east] at (168, 22.2) {movable-ref RoPE position, not seconds};
  \foreach \i/\v/\f in {1/10/neoAccent!22, 2/7/neoAccent!22, 3/12/white, 4/12/white, 5/12/white, 6/12/white, 7/12/white, 8/12/white} {
    \node[pcell, fill=\f] (p\i) at (95.35+8.6*\i, 16.4) {\v};
    \node[note, anchor=base] at (95.35+8.6*\i, 11.3) {it \i};
  }

  \node[note, color=neoInk, anchor=base west] at (0, 5.2) {\textbf{Clock.} Recovery counts outer iterations; an iteration emits two 12-frame blocks (0.96 s), the first of a stream three.};
  \node[note, font=\tiny\itshape, anchor=base west] at (0, 2.6) {$p$ advances when an iteration completes, so one cycle is 16 blocks (7.68 s); an update ends the iteration and restarts at 10.};
\end{tikzpicture}

%% file: figs/tikz_serving_layout.tex
\begin{tikzpicture}[x=1mm, y=1mm, font=\scriptsize,
  card/.style={draw=neoMuted, line width=0.5pt, rounded corners=2pt, fill=neoSurface},
  lane/.style={draw=neoMuted, line width=0.5pt, rounded corners=1pt, fill=white, minimum width=27mm, minimum height=4.4mm, inner sep=0pt},
  proc/.style={lane, rounded corners=2.0mm, minimum height=4.0mm},
  dec/.style={draw=neoAccent, line width=0.9pt, rounded corners=2pt, fill=white, minimum width=24.5mm, minimum height=13.4mm, inner sep=0pt},
  box/.style={draw=neoMuted, line width=0.5pt, rounded corners=2pt, fill=white, minimum height=5.4mm, inner xsep=1.8mm, inner ysep=0pt, align=center},
  arr/.style={-{Latex[length=1.8mm]}, line width=0.6pt, color=neoMuted},
  bus/.style={line width=0.6pt, color=neoMuted, rounded corners=1.4pt},
  tag/.style={font=\tiny\bfseries, color=white, fill=neoPrimary, rounded corners=0.8pt, inner xsep=1.5pt, inner ysep=1.2pt},
  note/.style={font=\tiny, color=neoMuted, inner sep=0pt},
  ttl/.style={font=\scriptsize\bfseries, color=neoPrimary, anchor=base west, inner sep=0pt}]

  \node[ttl] at (0, 33.4) {H100 $\cdot$ MIG};
  \node[note, anchor=base east] at (63.5, 33.4) {2g DiT\,$\times$\,3 + 1g shared INT8 VAE};
  \draw[card] (0, 8.4) rectangle (63.5, 31.8);
  \foreach \i/\y in {0/26.3, 1/21.1, 2/15.9} {
    \node[lane] (L\i) at (16.0, \y) {};
    \node[anchor=west, inner sep=0pt] at (4.4, \y) {Stream \the\numexpr\i+1\relax{} $\cdot$ DiT};
    \node[tag, anchor=east] at (28.4, \y) {2g};
  }
  \node[dec] (LD) at (48.6, 21.1) {};
  \node[anchor=north, inner sep=0pt, align=center] at (48.6, 26.3) {Shared INT8 VAE\\[-1pt]{\tiny\color{neoMuted}decoder service}};
  \node[anchor=west, inner sep=0pt, font=\tiny, color=neoLink] at (38.4, 16.6) {B1 requests};
  \node[tag, anchor=east] at (58.9, 16.6) {1g};
  \draw[bus] (L0.east) -| (32.9, 21.1);
  \draw[bus] (L2.east) -| (32.9, 21.1);
  \draw[arr] (L1.east) -- (LD.west);
  \node[note, font=\tiny\itshape, anchor=south] at (33.0, 28.9) {host IPC};
  \node[note, anchor=base west] at (2.5, 10.2) {Hard MIG slices; card-level power still shared};

  \begin{scope}[xshift=66.5mm]
    \node[ttl] at (0, 33.4) {RTX PRO 6000 $\cdot$ MPS};
    \node[note, anchor=base east] at (63.5, 33.4) {MIG off $\cdot$ one common pool};
    \draw[card] (0, 8.4) rectangle (63.5, 31.8);
    \draw[draw=neoMuted, line width=0.4pt, dashed, rounded corners=2.6pt, fill=white] (1.6, 12.8) rectangle (61.9, 29.4);
    \foreach \i/\y in {0/25.9, 1/21.1, 2/16.3} {
      \node[proc] (R\i) at (16.6, \y) {};
      \node[anchor=west, inner sep=0pt] at (5.6, \y) {Stream \the\numexpr\i+1\relax{} $\cdot$ DiT};
    }
    \node[dec, minimum height=12.4mm, minimum width=24mm] (RD) at (48.2, 21.1) {};
    \node[anchor=north, inner sep=0pt, align=center] at (48.2, 25.9) {Shared INT8 VAE\\[-1pt]{\tiny\color{neoMuted}decoder service}};
    \node[anchor=base, inner sep=0pt, font=\tiny, color=neoLink] at (48.2, 16.4) {B1 requests};
    \draw[bus] (R0.east) -| (33.2, 21.1);
    \draw[bus] (R2.east) -| (33.2, 21.1);
    \draw[arr] (R1.east) -- (RD.west);
    \node[note, font=\tiny\itshape, anchor=south] at (33.2, 29.8) {host IPC};
    \node[note, anchor=base west] at (2.5, 10.2) {MPS: 3 DiT processes + VAE share one pool};
  \end{scope}

  \node[box, anchor=west] (f1) at (0, 3.0) {Stream-tagged latents};
  \node[box, draw=neoAccent, line width=0.9pt, anchor=west] (f2) at ($(f1.east)+(10.1, 0)$) {Shared decode};
  \node[box, anchor=west] (f3) at ($(f2.east)+(10.1, 0)$) {CPU frames to originating stream};
  \node[box, dashed, anchor=west] (f4) at ($(f3.east)+(10.1, 0)$) {Publisher / receiver};
  \draw[arr] (f1) -- (f2);
  \draw[arr, color=neoAccent] (f2) -- (f3);
  \draw[arr] (f3) -- (f4);
\end{tikzpicture}

%% file: figs/tikz_measurement_boundaries.tex
\begin{tikzpicture}[x=1mm, y=1mm, font=\scriptsize,
  box/.style={draw=neoMuted, line width=0.5pt, rounded corners=2pt, fill=white, inner sep=0pt, minimum height=9.4mm},
  pend/.style={box, dashed, fill=neoSurface},
  side/.style={draw=neoMuted, line width=0.5pt, rounded corners=2pt, fill=neoSurface, inner sep=0pt, minimum width=54.5mm, minimum height=10.6mm},
  arr/.style={-{Latex[length=1.8mm]}, line width=0.6pt, color=neoMuted},
  note/.style={font=\tiny, color=neoMuted, inner sep=0pt},
  met/.style={font=\tiny, color=neoLink, inner sep=0pt},
  ttl/.style={font=\scriptsize\bfseries, color=neoPrimary, anchor=base west, inner sep=0pt}]

  \node[ttl] at (0, 58.4) {Measurement boundaries};
  \draw[line width=0.7pt, color=neoPrimary] (84.5, 59.2) -- (90.5, 59.2);
  \node[note, anchor=base west] at (91.8, 58.4) {defined boundary};
  \draw[line width=0.7pt, color=neoMuted, dashed] (110.5, 59.2) -- (116.5, 59.2);
  \node[note, anchor=base west] at (117.8, 58.4) {delivery boundary};
  \fill[neoLink] (146.0, 58.3) rectangle (147.9, 60.2);
  \node[note, anchor=base west] at (149.2, 58.4) {metric at boundary};

  \node[ttl] at (0, 53.9) {Delivery boundary $\cdot$ {\mdseries input $\rightarrow$ receiver}};
  \node[met, anchor=base east] at (168, 53.9) {received FPS $\cdot$ PTS gap p95/max $\cdot$ drops};
  \draw[line width=0.7pt, color=neoMuted, dashed] (0, 51.0) -- (0, 52.2) -- (168, 52.2) -- (168, 51.0);

  \node[ttl] at (34, 48.5) {Clip RTF};
  \node[met, anchor=base west] at (46.2, 48.5) {$T$(gen + decode) / clip duration $\cdot$ excl.\ init};
  \draw[line width=0.7pt, color=neoPrimary] (34, 45.7) -- (34, 46.9) -- (102, 46.9) -- (102, 45.7);

  \node[box, minimum width=27mm] (in) at (13.5, 40.3) {};
  \node[anchor=base, inner sep=0pt] at (13.5, 41.0) {Input / admission};
  \node[note, anchor=base] at (13.5, 37.7) {request $\cdot$ conditions};

  \node[box, minimum width=28mm] (dit) at (48, 40.3) {};
  \node[anchor=base, inner sep=0pt] at (48, 41.0) {DiT};
  \node[note, anchor=base] at (48, 37.7) {causal block generation};

  \node[box, minimum width=33mm] (vae) at (85.5, 40.3) {};
  \node[anchor=base, inner sep=0pt] at (85.5, 41.0) {VAE + output prep};
  \node[note, anchor=base] at (85.5, 37.7) {queue $\cdot$ decode $\cdot$ D2H};

  \node[pend, minimum width=23mm] (pub) at (126.5, 40.3) {};
  \node[anchor=base, inner sep=0pt] at (126.5, 41.0) {Publisher};
  \node[note, anchor=base] at (126.5, 37.7) {stream out};

  \node[pend, minimum width=23mm] (rcv) at (156.5, 40.3) {};
  \node[anchor=base, inner sep=0pt] at (156.5, 41.0) {Receiver};
  \node[note, anchor=base] at (156.5, 37.7) {received frames $\cdot$ PTS};

  \draw[arr] (in) -- (dit);
  \draw[arr] (dit) -- (vae);
  \draw[arr] (vae) -- (pub);
  \draw[arr] (pub) -- (rcv);

  \node[box, minimum width=53mm, minimum height=11.4mm] (sink) at (141.5, 26.5) {};
  \node[anchor=base west, inner sep=0pt] at (117.2, 28.9) {Engine-only paced sink};
  \node[note, anchor=base west] at (117.2, 25.9) {fixed playback deadlines $\cdot$ 12 f = 0.48 s blocks};
  \node[met, anchor=base west] at (117.2, 23.3) {block deadline / availability misses};
  \fill[neoMuted] (85.5, 35.6) circle (0.55);
  \draw[arr, rounded corners=1.5pt] (85.5, 35.6) -- (85.5, 26.5) -- (sink.west);
  \node[note, font=\tiny\itshape, anchor=base east] at (83.6, 30.2) {separate consumer,};
  \node[note, font=\tiny\itshape, anchor=base east] at (83.6, 27.8) {not in publisher path};

  \node[side] (n1) at (27.25, 11.5) {};
  \node[anchor=base west, inner sep=0pt] at (2.2, 13.6) {Start lead $\neq$ first-frame latency};
  \node[note, anchor=base west] at (2.2, 10.7) {Lead is configured buffering, not measured};
  \node[note, anchor=base west] at (2.2, 8.2) {first-frame time; no stable minimum declared.};

  \node[side] (n2) at (84, 11.5) {};
  \node[anchor=base west, inner sep=0pt] at (58.95, 13.6) {Clip RTF without pacing};
  \node[note, anchor=base west] at (58.95, 10.7) {Measured with the real-time limit off;};
  \node[note, anchor=base west] at (58.95, 8.2) {receiver runs pace at real time.};

  \node[side] (n3) at (140.75, 11.5) {};
  \node[anchor=base west, inner sep=0pt] at (115.7, 13.6) {RTX PRO 6000 MPS, three streams};
  \node[note, anchor=base west] at (115.7, 10.7) {Clip-RTF streams start 60 s apart;};
  \node[note, anchor=base west] at (115.7, 8.2) {the receiver run admits clips in real time.};

  \node[note, font=\tiny\itshape, anchor=base west] at (0, 2.6) {A result at an earlier boundary does not certify a later one.};
\end{tikzpicture}

%% file: sections/06_evaluation.tex
\section{Evaluation}
\label{sec:evaluation}

We evaluate \baram along five questions: does the mouth follow the speech, does the avatar remain the person in the reference image, is the video clean and temporally stable, does the avatar perform the action that the prompt requests, and which system do viewers prefer.
Automatic metrics answer the first three questions only in part, and they do not agree with viewers on every axis.
We therefore treat pairwise human preference as the primary signal for visual preference; lip sync is evaluated automatically, and the other automatic metrics serve as supporting evidence.
All systems receive the same reference image, speech audio, and text prompt for each test case, with the exceptions listed in \cref{sec:baselines}.

\subsection{Benchmarks}
\label{sec:benchmarks}\label{sec:eval_sets}

\paragraph{Action-prompt set.}
Public talking-avatar benchmarks mostly contain frontal portraits that only speak.
Our target use also includes gestures, hand-held objects, varied clothing, and non-human characters, so we built an evaluation set that varies these factors one at a time.
The set contains 190 reference images at 480$\times$832 and 282 test cases.
The reference images start from 26 original portraits: 20 are photorealistic and 6 are stylized (anime, 3D, and game art). %
For each original we created four outfit variants (104 images, 12 outfit styles) and two variants in which the person holds an object (52 images, 13 distinct objects drawn from a pool of 15) with a hosted image-editing model.
The edit prompt changes only the clothing or the held object and asks the model to keep identity, pose, framing, and background.
Eight generated animal characters complete the set.
The original portraits also served, with different captions, as the reference images on which the Stage 2 checkpoint was selected (\cref{sec:stage2}), so the cases built on them are not fully independent of that choice; the animal characters were not part of the selection. %

Each test case pairs one reference image with one action, one speech clip, and one caption.
The seven actions are talking (138 cases), expressive talking with lively body movement (34), waving (34), holding or using the object (52), making a heart sign (8), making a V sign (8), and nodding (8).
The caption joins a description of the reference image with a fixed action sentence.
The same vision-language model and prompt template that caption the training data write the description, so test captions follow the training caption distribution (79 to 164 words).
Three synthetic speech clips drive all cases: two in English (9.0~s and 12.4~s) and one in Korean (12.2~s).
Every system generates the full clip, and the human study compares the first 8.8~s.
No training phase reads this set, and no test case reuses a training window (\cref{sec:data_phases}); we did not check the identities of the original portraits against the training videos, so identity overlap with the training data cannot be excluded.
\Cref{tab:benchmarks} lists the composition.

\paragraph{Evaluation subsets.}
We report results on three subsets of the 282 cases.
The \emph{four-arm set} holds the 183 cases for which all four systems have an output.
We hold a retained clip of Company~A for 197 of the 282 cases and of Company~B for 183 of these 197; the captures of the hosted services were collected in several campaigns and were not extended to every case (\cref{sec:baselines}).
Automatic metrics that compare systems use this set.
The remaining 99 cases form the \emph{two-arm set}: 85 have no hosted-service clip and 14 have a Company~A clip only.
On this set we compare only \baram and the open-weight baseline, and we report it separately.
The \emph{human-study set} holds 52 cases of the four-arm set: the 16 talking and expressive-talking cases of the eight animal characters, and 36 cases on portraits, drawn at random inside the categories of \cref{tab:benchmarks} without reading any study result.
Ten of the 36 use a stylized portrait, so the set contains 26 stylized cases (16 animal-character and 10 stylized-portrait cases), on which we also report the crowd results separately; this subset was fixed before the study ran. %
The set uses 43 distinct reference images, because each animal character and one portrait serve two cases.
Every \baram clip in all three subsets is generated with the serving configuration of \cref{sec:optimization}, so the reported numbers describe the deployed system rather than a research sampler.
The crowd study compares the four systems pairwise on the human-study set, which gives 6 pairs per case and 312 unique pairs; each pair is assigned to two of the 52 raters.

\begin{table}[H]
  \centering
  \caption{Composition of the action-prompt set and of its evaluation subsets. The 26 original portraits appear in several rows, so the reference column does not sum to the 190 distinct images.}
  \label{tab:benchmarks}
  \begin{tabular}{llrrrr}
    \toprule
    \textbf{Reference type} & \textbf{Action} & \textbf{References} & \textbf{Test cases} & \textbf{Four-arm set} & \textbf{Human study} \\
    \midrule
    Original portrait & Talk                    & 26 & 26  & 26  & 4 \\
    Original portrait & Expressive talk         & 26 & 26  & 26  & 0 \\
    Original portrait & Wave                    & 26 & 26  & 20  & 4 \\
    Original portrait & Heart, V sign, nod      & 8 each & 24 & 16 & 3 \\
    Outfit edit       & Talk                    & 104 & 104 & 48 & 17 \\
    Object edit       & Hold or use the object  & 52 & 52  & 28  & 8 \\
    Animal character  & Talk                    & 8  & 8   & 8   & 8 \\
    Animal character  & Expressive talk         & 8  & 8   & 8   & 8 \\
    Animal character  & Wave                    & 8  & 8   & 3   & 0 \\
    \midrule
    \textbf{Total}    &                         & 190 & 282 & 183 & 52 \\
    \bottomrule
  \end{tabular}
\end{table}

\subsection{Metrics}
\label{sec:metrics}

\paragraph{Lip sync.}
We measure lip sync with SyncNet~\citep{chung2016syncnet}.
Sync-C is the SyncNet confidence, where higher is better, and Sync-D is the minimum audio-visual embedding distance, where lower is better.
We use the public SyncNet~v2 checkpoint with the S3FD face detector at a confidence threshold of 0.9 and an image scale of 0.25.
The face boxes are median-filtered over 13 frames, the mouth-centered crop of the public SyncNet pipeline (crop scale 0.4) is resized to 224$\times$224, and the audio is resampled to 16~kHz mono.
Sync-C is the median minus the minimum of the mean audio-visual distance over offsets of up to $\pm$10 frames, and Sync-D is that minimum.
A clip counts only if the detector finds a face in every frame.
Systems that do not consume the source audio are excluded from this metric.

\paragraph{Identity.}
ID-sim is the cosine similarity between ArcFace~\citep{deng2019arcface} embeddings of the generated frames and of the input reference image.
We use the InsightFace \texttt{buffalo\_l} models for detection and embedding and keep the largest face.
We sample frames at 5~fps plus the final frame and exclude frame 0.
The clip score is the mean over sampled frames with a detected face.
A clip without any detected face counts as missing rather than zero, and animal characters are not scored.
System means use only the clips that are valid for every system.

\paragraph{Video quality.}
We report three dimensions of VBench~\citep{huang2024vbench}: imaging quality, aesthetic quality, and dynamic degree.
Imaging quality is the MUSIQ score of each frame, and aesthetic quality is the LAION aesthetic predictor applied to CLIP ViT-L/14 image embeddings and divided by 10; both are averaged over the frames of a clip.
Dynamic degree marks a clip as dynamic when RAFT optical flow detects motion, and a system score is the share of dynamic clips.
It measures whether motion is present, not whether the motion is good, so we treat it as a descriptor rather than a quality score.
We also computed subject consistency, temporal flickering, and motion smoothness.
Across the four systems their ranking is almost exactly the reverse of the dynamic-degree ranking, so they mainly measure how little a video moves, and we do not report them.

\paragraph{Motion stability.}
Global motion instability (GMI), which is also a reward term of \cref{sec:rl}, quantifies camera-like shake from the frame-wide translation between consecutive frames.
Let $g_t\in\mathbb{R}^2$ be the median displacement across spatial image blocks, set to zero when too few blocks move or their displacements are inconsistent. Let $h$ be a 7-frame moving average. We take the magnitude of the high-pass residual, apply a 3-point temporal median filter $\operatorname{med}_3$, and compute the maximum RMS over sliding 25-frame windows $\mathcal{W}$:
\begin{align}
  r_t &= \lVert g_t-(h*g)_t\rVert_2,\quad s_t=\operatorname{med}_3(r)_t, \label{eq:gmi_highpass}\\
  \mathrm{GMI} &= \max_{w\in\mathcal{W}} \Big( \frac{1}{|w|} \sum_{t\in w} s_t^2 \Big)^{1/2}. \label{eq:gmi}
\end{align}
GMI measures frame-wide camera-like jitter in pixels at 480$\times$832. We classify a clip as \emph{unstable} when GMI exceeds 0.8; this label does not assess overall video quality or natural motion.
As a reward it uses flow-network estimates~\citep{zhang2024neuflow2}; evaluation uses block-matching vectors from the FFmpeg vid.stab detector. Both compute the componentwise median over spatial blocks, retaining it only when at least 70\% of blocks move and at least 60\% are coherent; otherwise the displacement $g_t$ of that frame pair is set to zero. Moving-block thresholds are $L_1$ displacement of 0.5 pixels for flow and 1 pixel for integer block-matching vectors. Coherence requires each vector component to lie within $\max(1.5,0.35\lVert m\rVert_2)$ of the corresponding component of the median vector $m$. The resolution comparison of \cref{sec:shake_details} retains native 24~fps, so its 25-frame window spans approximately 1.04~s rather than the 1~s of the 25~fps comparison clips.
The threshold was set during development on a pilot study in which one annotator flagged frame-wide shake in the clips of three systems on 30 cases.
It is a high-precision operating point on these flags, and it coincides with the boundary found by sorting the clips of the full evaluation set by GMI and inspecting them: the inspected clips at 0.799 and below appeared stable.
On the same flags GMI separates flagged from unflagged clips with a ROC-AUC of 0.93, and in the 17 same-reference pairs in which only one clip is flagged it is higher for the flagged clip in all 17; in a later pilot with five systems it agrees in 27 of 28 such pairs.
The threshold was chosen and checked on the same flags, from one annotator and on reference images of the same family as the benchmark, so it is not calibrated on held-out data.
Because GMI is also a reward term, \cref{sec:shake_details,sec:rl_effect} report a second measure that is not, the \emph{background jitter}.
It takes the dense optical flow of DIS~\citep{kroeger2016dis} between consecutive frames at 480$\times$832 and uses the median flow vector in a border band of the frame, the top 15\% of the rows and the outer 12\% of the columns in the upper 60\%, where a portrait shows background, as the camera motion.
The 7-frame moving average of this vector is subtracted, and the jitter is the RMS of the residual over the clip, in pixels per frame.
The optical-flow figures use RAFT~\citep{teed2020raft}.

Brightness drift uses CIELAB $L^*$ on a $6\times6$ spatial grid at approximately 5~fps. Each cell is compared with its mean over the first second of the generated clip. At each time, the median cellwise change is weighted by $\max(2q-1,0)$, where $q$ is the fraction of cells with the same change sign as that median. We smooth this signed trajectory over one second and report the 95th percentile of its absolute value, in $L^*$ units. The input reference image is not the baseline. For clips shorter than three seconds, the baseline uses the first third of the sampled duration.

From VBench-2.0~\citep{zheng2025vbench2} we report human anatomy, on the clips with a human subject.
A YOLO-World detector finds each person in every frame and the face and hands inside the person box, and ViT classifiers judge each person, face, and hand crop as normal or abnormal.
The clip score is the share of person detections without an abnormal crop.
In the four-arm set every clip of every system has a detected person, and a person is found in at least 99.8\% of the frames on average; the coverage of the face and hand detections was not measured.
We do not report the VBench-2.0 human identity dimension: it is undefined on 20--30\% of the clips with a human subject, mostly because two faces or none are detected in the first frame, and most valid clips score exactly 1.

We verified each reported dimension against the unmodified official code: imaging quality, dynamic degree, and human anatomy on 31 videos, and aesthetic quality on the same 31 videos and on 20 clips of this study.
All values match exactly.

\paragraph{Human preference.}
Raters see two videos generated from the same test case by two systems, with the reference image between them.
System names are hidden, and the left-right position and the order of pairs are randomized per rater.
Both videos start together and loop over the first 8.8~s.
Raters answer four comparison questions with \emph{left}, \emph{tie}, or \emph{right} (the tie button reads ``Similar''): which video is better overall, which has more movement, which better preserves the person and clothing of the reference image, and which has better visual quality.
The movement question asks about the amount of motion, not its quality, so its win-share is a descriptor, like dynamic degree, rather than a preference.
Raters then mark defects for each video on a checklist: distorted hands, distorted face, sudden flicker, gradual brightness or color shift, camera shake, unnatural motion, missing action, and implausible object handling.
For a system $a$ and a question, the win-share is
\begin{equation}
\mathrm{WS}(a) = \frac{W_a + 0.5\,T_a}{N_a},
\label{eq:winshare}
\end{equation}
where $W_a$ and $T_a$ count the comparisons that $a$ wins and ties, and $N_a$ counts all comparisons that include $a$.
For a defect, we report the clean rate, which is the share of a system's appearances without that defect.

The study is a single crowd round on the 52 cases of the human-study set.
Raters recruited on a crowdsourcing platform judge muted clips, re-encoded at 25~fps and trimmed to at most 9~s.
A session holds two tutorial pairs, a comprehension quiz of three questions, twelve study pairs, three gold pairs and one repeated pair.
Two gold pairs show a clip next to a visibly degraded copy of itself, and one shows a clip with a clear hand defect.
A rater continues only after both videos have played once.
We drop raters by rules fixed before the round (\cref{sec:appendix_protocol}): 34 of the 52 raters and 408 judgments per question remain, on 252 of the 312 pairs and on all 52 cases (\cref{tab:human_ab}).
Confidence intervals use a bootstrap over raters with 2{,}000 resamples. Aggregate win-share pools all retained judgments involving each system across its three opponents, using judgment-count weighting rather than an unweighted mean of opponent-specific win-shares.

\paragraph{Participants and consent.}
Participants were adults recruited through Prolific. %
Before accepting, they read a description of the task, its expected duration, the attention checks and the payment rule, and they confirmed the instructions before the first pair; they could leave at any time by returning the submission.
Participation was voluntary: each participant consented by accepting the study on the platform after reading this description, and we used no separate consent form.
Every completed submission was paid, whether or not the rater passed our checks; the median completion time was 32.5~minutes.
We store the answers, the viewing and response times and the pseudonymous identifier of the platform, and we use no demographic information.
The study was not reviewed by an institutional review board: our organization has no such board, and the study poses minimal risk, since participants only watch generated videos and give preference judgments.

\paragraph{Efficiency.}
The real-time factor (RTF) is the wall-clock generation time divided by the duration of the generated video, measured over generation plus decoding.
An RTF below 1 allows real-time streaming.
\Cref{sec:optimization} gives the exact timing boundary of the clip RTF and reports it per GPU type and stream count.

\subsection{Baselines}
\label{sec:baselines}

We compare \baram with one open-weight model and two hosted real-time avatar services.
For \baram we evaluate the final checkpoint, which is the distilled 3-step model with the RL adapter merged, at 480$\times$832 and 25~fps with a fixed seed.
For the comparison across systems, we generate every \baram{} clip with the H100 serving path of \cref{sec:optimization}, so that the evaluated clips match what is served.
On this path the DiT linear layers run in FP8 and the Q/K projections of blocks 0--9 stay in BF16, the decoder is the INT8 Turbo-VAED decoder~\citep{turbovaed2026}, the K/V of the last denoising step is reused for the next block, and block compilation and CUDA-graph replay are on. %
We evaluate the selective NVFP4 recipe separately on matched clips in \cref{tab:nvfp4_quality}.
Each clip covers the full source speech and is encoded once from the decoder output with H.264 at CRF~12.

\paragraph{LongCat-Video-Avatar.}
LongCat-Video-Avatar~1.5~\citep{longcatavatar2026} is an open-weight audio-driven avatar model built on LongCat-Video~\citep{longcatvideo2025}.
We run the released weights with the released distillation adapter at 8 sampling steps, INT8 quantization, and the 480p setting, which outputs 480$\times$832 at 25~fps.
We use our caption as the prompt.
Audio and text guidance are 1.0: with the distillation adapter the released script itself disables guidance, and its default of 4.0 applies only to the path without the adapter.
One setting differs from the released default: we set the mask frame range to 0 instead of 3, which keeps the reference latent visible throughout the generated clip. %
We fixed this setting before the comparison to favor identity preservation, and we did not measure its effect on the benchmark.
The model generates 13.3~s per test case; we pad the shorter speech clip with silence.
The benchmark clips were generated with two H100 GPUs per clip.
The speed that we quote for this baseline is a separate measurement of the same configuration on one H100: after one model load and one excluded warm-up run, three runs take a mean of 231.83~s from the start of generation to the decoded 13.32~s of frames, an RTF of 17.40.
Its transformer has 15.85B parameters~\citep{longcatavatarweights2026}, $2.58\times$ the 6.14B of \baram, and its RTF is $59.4\times$ the 0.293 of a single \baram{} stream on one H100 (\cref{tab:serving}); the clip workloads differ.
This configuration is not real time.

\paragraph{Company A.}
Company~A is a hosted real-time avatar service.
We call its session API with the default flagship model in September 2026 and record the returned audio-video stream.
The API does not report the served model version. %
The service receives the reference image, the source speech audio, and our caption as the agent prompt.
Its native output is 336$\times$608 at about 16~fps.

\paragraph{Company B.}
Company~B is a hosted real-time interactive video service in beta at the time of access (September 2026).
The interface that we use takes text, not speech audio.
We therefore send the transcript as text, and the service speaks it with its own voice and timing; we replace the Korean clip by an English translation.
The caption is passed once as a non-spoken visual direction.
Its native output is 544$\times$952 at about 24~fps.

\paragraph{Parity and limitations.}
Every system receives the same reference image and caption, and we keep exactly one output per test case.
We retry a hosted request only after an infrastructure failure, such as a failed session or a corrupt recording, and never because the output looks weak.
Five differences remain.
First, Company~B does not use the source audio, so we exclude it from lip-sync metrics and treat its preference results as visual only.
Second, native resolution and frame rate differ; we resize and center-crop every video to 480$\times$832, which upsamples Company~A and downsamples Company~B, and we resample Company~A and Company~B to 25~fps.
The human study and the automatic metrics use the same policy; the motion, brightness and lip-sync measures assume a 25~fps input.
Third, the hosted services are optimized for live conversation and follow action prompts on a best-effort basis; we did not enable any provider feature for precise action control.
Fourth, the hosted services change over time, so results hold for the access dates above.
Fifth, Company~B sets its own response length. All 52 of its clips covered the full 8.8~s playback window in the crowd study, including 9.0~s clips for both cases with responses under 7~s in an earlier pilot.

%% file: sections/07_results.tex
\section{Results}
\label{sec:results}

\subsection{Main Results}
\label{sec:main_results}

\Cref{tab:main_results} compares the final \baram{} model with three contemporary avatar systems on the four-arm set of \cref{sec:eval_sets}, the cases of the action-prompt set that all four arms cover; the two-arm set, the remaining cases, on which only \baram{} and LongCat-Video-Avatar are compared, is in the lower block of the table. \baram{} preserves identity better than LongCat-Video-Avatar on both sets and better than Company~A on the four-arm set, where only Company~B scores higher. The two commercial systems have the lowest motion instability, and Company~B also leads on identity similarity, imaging quality, and brightness stability, but their dynamic degree is low (0.11 and 0.03). In the examples of \cref{sec:additional_qualitative}, Company~B moves its body without speech articulation and Company~A speaks while its body remains still; the stability metrics reward the small amount of motion. Identity and stability scores alone therefore do not capture animation quality. Among the moving arms, \baram{} has the best aesthetic score on both sets and the lower motion instability on the four-arm set, while it trails LongCat-Video-Avatar on anatomy and on brightness drift. Hand artifacts are its main visible defect and recur in the human study; both weaknesses are examined in \cref{sec:qualitative}. On lip sync, \baram{} and LongCat-Video-Avatar are level on Sync-C and \baram{} has the lower Sync-D, and both lead Company~A by a wide margin; Company~B does not consume the source audio and has no lip-sync entry. The paired differences of \cref{tab:paired_diff} give these readings with bootstrap intervals over cases.

LongCat-Video-Avatar, the only other arm that runs locally, does not run in real time in the evaluated configuration (\cref{sec:baselines}).

\begin{table}[htbp]
  \centering
  \caption{Automatic metrics on the two evaluation sets of \cref{sec:eval_sets}: the upper block on the four-arm set, the 183 cases that all four arms cover, the lower block on the two-arm set, the 99 remaining cases, on which only \baram{} and LongCat-Video-Avatar are compared. ID-sim, anatomy and lip sync are computed on the cases with a human subject, and each mean uses only the clips that are valid for every arm of its block (\cref{sec:metrics}). Company~B does not consume the source audio and has no lip-sync entry. Company~A and Company~B are measured on 25~fps re-encodes of their output (\cref{sec:baselines}).
  ID-sim, lip sync and dynamic degree are defined in \cref{sec:evaluation}, GMI in \cref{sec:metrics}; brightness drift (Bright.) is the 95th-percentile drift of CIELAB lightness within a clip. Dynamic degree (Dyn.) is a descriptor rather than a quality score. The row below the rule is the bidirectional Stage 2 teacher, which does not run in real time and is measured on clips of the same 183 cases from the research sampler. Best among the arms of each block in \textbf{bold} and second-best of the four-arm block \underline{underlined}; the Stage 2 base row is not ranked. For Dyn.\ the marks give the most motion, not a better score. The transformer of LongCat-Video-Avatar has 15.85B parameters and that of \baram{} 6.14B; the hosted services do not disclose theirs. Paired differences with bootstrap intervals are in \cref{tab:paired_diff}.}

  \label{tab:main_results}
  \small\setlength{\tabcolsep}{3pt}
  \begin{tabular}{lrrrrrrrrr}
    \toprule
    \textbf{System} & \textbf{ID-sim} $\uparrow$ & \textbf{Aesthetic} $\uparrow$ & \textbf{Imaging} $\uparrow$ & \textbf{GMI} $\downarrow$ & \textbf{Bright.} $\downarrow$ & \textbf{Anatomy} $\uparrow$ & \textbf{Sync-C} $\uparrow$ & \textbf{Sync-D} $\downarrow$ & \textbf{Dyn.} \\
    \midrule
    \multicolumn{10}{l}{\textit{Four-arm set}} \\
    LongCat-Video-Avatar & 0.805 & 0.605 & \underline{0.733} & 0.463 & \underline{0.249} & \underline{0.909} & \textbf{8.48} & \underline{7.69} & \textbf{0.57} \\
    Company A       & 0.814 & 0.600 & 0.727 & \underline{0.277} & 0.702 & \textbf{0.923} & 5.62 & 9.70 & 0.11 \\
    Company B              & \textbf{0.860} & \underline{0.613} & \textbf{0.736} & \textbf{0.244} & \textbf{0.182} & 0.908 & -- & -- & 0.03 \\
    \midrule
    \baram{} (distilled + RL) & \underline{0.829} & \textbf{0.652} & 0.732 & 0.403 & 0.358 & 0.869 & \underline{8.47} & \textbf{7.16} & \underline{0.34} \\
    \midrule
    Stage 2 base (teacher) & 0.773 & 0.645 & 0.724 & 0.624 & 0.744 & 0.863 & 8.45 & 7.08 & 0.41 \\
    \midrule
    \multicolumn{10}{l}{\textit{Two-arm set}} \\
    LongCat-Video-Avatar & 0.818 & 0.609 & \textbf{0.736} & 0.412 & \textbf{0.188} & \textbf{0.897} & \textbf{8.29} & 7.90 & \textbf{0.35} \\
    \baram{} (distilled + RL) & \textbf{0.833} & \textbf{0.660} & \textbf{0.736} & \textbf{0.399} & 0.325 & 0.813 & 8.20 & \textbf{7.44} & 0.26 \\
    \bottomrule
  \end{tabular}
\end{table}

\subsection{Human Preference}
\label{sec:human_pref}

Because automatic metrics cannot rank systems that differ mainly in how much they move, the primary signal for visual preference is a pairwise human study of muted clips (\cref{sec:metrics}); lip sync is evaluated automatically. Raters compare two arms on the same case and give an overall preference, per-axis judgments and a defect checklist. The study is a single four-arm round on a crowdsourcing platform (\cref{tab:human_ab}). \baram{} has the highest overall win-share and LongCat-Video-Avatar the second, with Company~A and Company~B behind; the intervals of the two leaders overlap. In the direct pairs \baram{} is preferred over Company~A in 70.6\% [61.0, 79.4] of the judgments and over Company~B in 89.0\% [80.9, 95.6]; against LongCat-Video-Avatar its direct win-share is 47.8\% [35.3, 60.3], which shows no clear preference for either model and does not establish equivalence. LongCat-Video-Avatar is judged to move more and leads the identity and quality questions by a few points, while \baram{} receives the fewest missing-action flags and is the most reliable at performing the instructed action (clean rate 82.8\% against 73.5\%, 65.7\% and 34.8\% for Company~A, LongCat-Video-Avatar and Company~B); \baram{} and Company~A draw more hand-defect flags than the other two systems. On the 26 stylized cases (16 animal-character and 10 stylized-portrait cases; \cref{tab:human_ab_animation}) the order of the two leaders reverses: LongCat-Video-Avatar has the higher overall win-share and \baram{} has a direct win-share of 33.3\% [19.0, 48.3] against it, while \baram{} stays ahead of Company~A (68.2\% [53.8, 81.2]) and Company~B (98.4\% [94.6, 100.0]). With the rater checks reduced to the gold pairs alone (42 raters, 504 judgments) the overall order on the full set is unchanged (\baram{} 67.7\%, LongCat-Video-Avatar 60.7\%, Company~A 52.2\%, Company~B 19.4\%), and on the stylized cases the direct win-share of \baram{} against LongCat-Video-Avatar is 42.9\% [29.5, 56.0] under that rule, against 33.3\% [19.0, 48.3] under the study rule; \cref{tab:human_sensitivity} gives this check and the photorealistic half of the set. %

\begin{table}[htbp]
  \centering
  \caption{Human pairwise study: a single four-arm crowd round with 52 raters, 52 cases and six pairs per case; 34 raters and 408 judgments per question remain after the rater checks of \cref{sec:metrics}. Overall is the win-share (\%) of \cref{eq:winshare} with its 95\% bootstrap interval over raters in brackets; identity and quality are the win-shares of the per-axis preference questions, and movement is the win-share of the question which video moves more, a descriptor rather than a preference (\cref{sec:metrics}). Action and hands are clean rates, the share of a system's appearances without a missing-action or distorted-hands flag in the defect checklist. The clean rate for implausible object handling, an axis of \cref{fig:benchmark_overview}, is 97.5, 97.5, 98.0 and 95.6 in the row order of the table. The highest value of each column is in \textbf{bold} and the second-highest \underline{underlined}; for movement this marks the most motion, not a preference.}
  \label{tab:human_ab}
  \small
  \begin{tabular}{lrrrrrr}
    \toprule
    & \multicolumn{4}{c}{\textbf{Win-share (\%)}} & \multicolumn{2}{c}{\textbf{Clean rate (\%)}} \\
    \cmidrule(lr){2-5} \cmidrule(lr){6-7}
    \textbf{System} & \textbf{Overall} & \textbf{Movement} & \textbf{Identity} & \textbf{Quality} & \textbf{Action} & \textbf{Hands} \\
    \midrule
    \baram{} (distilled + RL) & \textbf{69.1} [64.2, 74.5] & \underline{68.1} & \underline{56.4} & \underline{57.8} & \textbf{82.8} & 91.7 \\
    LongCat-Video-Avatar      & \underline{63.2} [56.9, 69.9] & \textbf{83.1} & \textbf{58.8} & \textbf{61.5} & 65.7 & \underline{96.6} \\
    Company A            & 49.3 [44.9, 53.9] & 37.0 & 49.0 & 47.3 & \underline{73.5} & 91.2 \\
    Company B                   & 18.4 [14.0, 22.8] & 11.8 & 35.8 & 33.3 & 34.8 & \textbf{99.0} \\
    \bottomrule
  \end{tabular}
\end{table}

\begin{table}[htbp]
  \centering
  \caption{The same crowd round restricted to the 26 stylized cases of the human-study set (16 animal-character cases and 10 cases on stylized portraits; 197 judgments per question). Columns and marks as in \cref{tab:human_ab}. The subset was fixed before the round ran.}
  \label{tab:human_ab_animation}
  \small
  \begin{tabular}{lrrrrrr}
    \toprule
    & \multicolumn{4}{c}{\textbf{Win-share (\%)}} & \multicolumn{2}{c}{\textbf{Clean rate (\%)}} \\
    \cmidrule(lr){2-5} \cmidrule(lr){6-7}
    \textbf{System} & \textbf{Overall} & \textbf{Movement} & \textbf{Identity} & \textbf{Quality} & \textbf{Action} & \textbf{Hands} \\
    \midrule
    \baram{} (distilled + RL) & \underline{67.4} [58.8, 75.8] & \underline{73.2} & \underline{56.3} & \underline{58.4} & \textbf{87.4} & \underline{97.9} \\
    LongCat-Video-Avatar      & \textbf{75.0} [68.4, 81.4] & \textbf{84.7} & \textbf{60.2} & \textbf{64.3} & 76.5 & 96.9 \\
    Company A            & 52.0 [44.0, 60.4] & 29.4 & 49.0 & 48.0 & \underline{83.3} & 93.1 \\
    Company B                   & 6.6 [2.7, 10.6] & 14.6 & 34.8 & 29.8 & 23.2 & \textbf{98.0} \\
    \bottomrule
  \end{tabular}
\end{table}

\subsection{Camera Shake and Generation Resolution}
\label{sec:shake_details}

The unadapted backbone also shows camera-like shake at low resolution.
We generated 5-second clips with the unadapted backbone~\citep{wan2025} for the 282 benchmark cases, each from its reference image and caption, at 720p, the resolution the backbone is released for, and at 540p and 480p, with the released sampler settings (50 steps, guidance scale 5, 121 frames at 24~fps).
Every clip is resized to 480$\times$832 before measurement, so displacements have one unit.
The seed is the same for every clip, so the three clips of a case differ only in resolution. The pipeline selects sizes based on the aspect ratio of the 480$\times$832 reference image and the target area limit, yielding 704$\times$1248, 544$\times$928 and 480$\times$832.

\begin{figure}[htbp]
  \centering
  \includegraphics[width=0.95\textwidth]{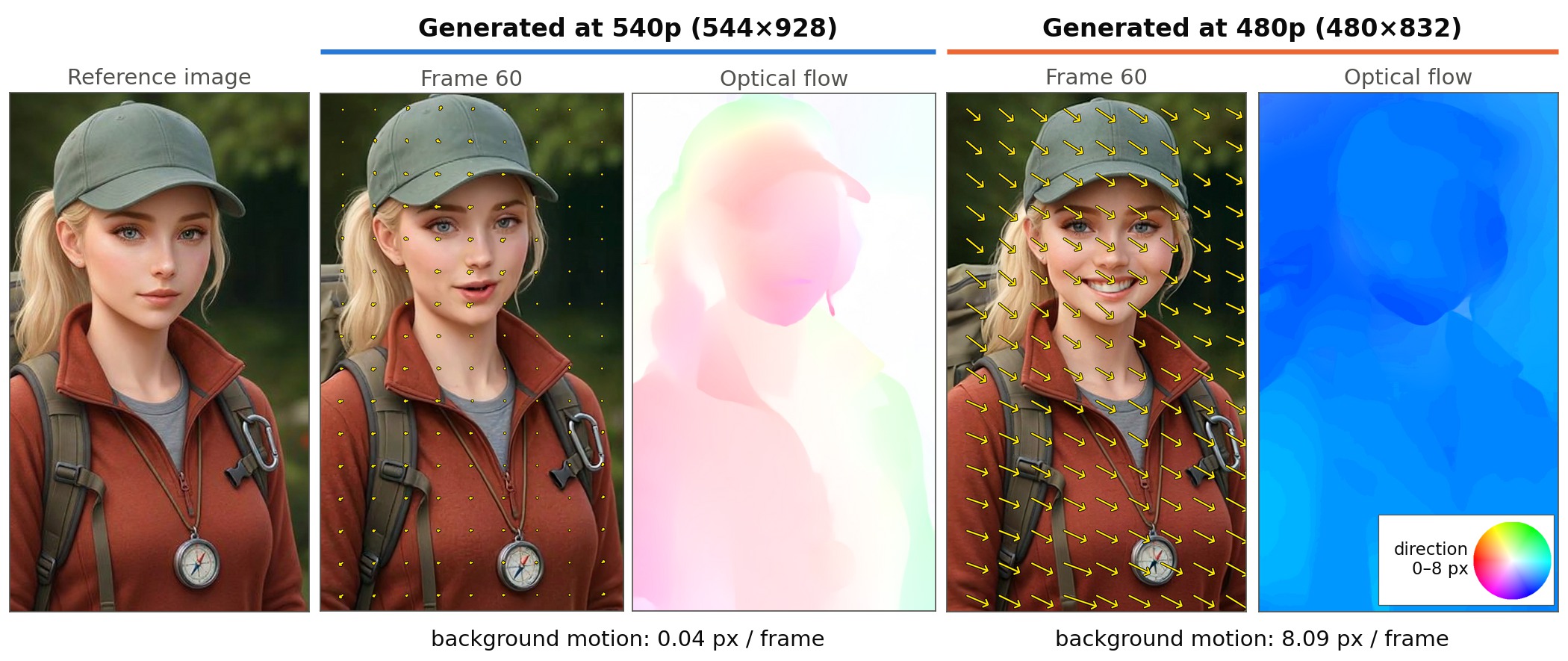}
  \caption{The unadapted backbone on one benchmark case, with the same reference image, prompt and seed, generated at 540p and at 480p. Arrows are the optical flow to the next frame, drawn four times longer, and a dot marks less than half a pixel; in the flow panels hue is the direction and saturation the magnitude, so white is no motion. Displacements are in pixels of a 480$\times$832 frame. At 480p, the whole frame moves by 8.1 pixels per frame, against 0.04 at 540p.}
  \label{fig:shake_resolution_flow}
\end{figure}

Both measures of \cref{sec:metrics} grow as the resolution falls (\cref{tab:shake_resolution}).
From 540p to 480p the background jitter rises in 269 of the 282 cases, by 0.83 pixels per frame on average (95\% bootstrap interval over cases 0.75 to 0.91), and the GMI rises in 255 of them, by 0.86 (0.77 to 0.95); from 720p to 540p the jitter rises in 238 cases, by 0.22 (0.18 to 0.25), and the GMI in 226, by 0.27 (0.23 to 0.32).
The direction is the same for human subjects, where the jitter is higher at 480p in 246 of the 258 cases, and for animal characters, in 23 of the 24. \Cref{fig:shake_resolution_flow} shows the flow field of one benchmark case at 540p and at 480p.
The intermediate resolution is not stable in absolute terms: 24\% of the 540p clips exceed the instability threshold, against 4.6\% at 720p.

\begin{table}[htbp]
  \centering
  \caption{Camera shake of the unadapted backbone against generation resolution, with the reference image and the prompt fixed. GMI and jitter are means over cases, in pixels and in pixels per frame of a 480$\times$832 frame; the unstable share is the fraction of clips with $\mathrm{GMI} > 0.8$. The first block has all 282 benchmark cases; the other blocks split them by subject. Within each block, the lowest value of each column is in \textbf{bold} and the second-lowest \underline{underlined}.}
  \label{tab:shake_resolution}
  \small
  \begin{tabular}{llrrrrr}
    \toprule
    \textbf{Cases} & \textbf{Resolution} & \textbf{$n$} & \textbf{GMI} $\downarrow$ & \textbf{Unstable (\%)} $\downarrow$ & \textbf{Jitter} $\downarrow$ & \textbf{Jitter median} $\downarrow$ \\
    \midrule
    All & 704$\times$1248 & 282 & \textbf{0.377} & \textbf{4.6} & \textbf{0.169} & \textbf{0.104} \\
                       & 544$\times$928 & 282 & \underline{0.650} & \underline{24.1} & \underline{0.385} & \underline{0.321} \\
                      & 480$\times$832  & 282 & 1.509 & 77.0 & 1.216 & 1.191 \\
    \midrule
    Human subjects & 704$\times$1248 & 258 & \textbf{0.391} & \textbf{4.7} & \textbf{0.180} & \textbf{0.112} \\
                       & 544$\times$928 & 258 & \underline{0.653} & \underline{24.0} & \underline{0.415} & \underline{0.346} \\
                      & 480$\times$832  & 258 & 1.563 & 78.7 & 1.284 & 1.217 \\
    \midrule
    Animal characters & 704$\times$1248 & 24 & \textbf{0.222} & \textbf{4.2} & \textbf{0.048} & \textbf{0.039} \\
                       & 544$\times$928 & 24 & \underline{0.617} & \underline{25.0} & \underline{0.065} & \underline{0.045} \\
                      & 480$\times$832  & 24 & 0.936 & 58.3 & 0.487 & 0.250 \\
    \bottomrule
  \end{tabular}
\end{table}

\subsection{Effect of RL Post-training}
\label{sec:rl_effect}

The RL adapter of \cref{sec:rl} is trained on the Stage 2 base model and merged into the distilled student, so its effect is measured at both points on the action-prompt evaluation set of \cref{sec:evaluation}. Inside each pair the inference command, the seed, the audio and the caption are the same, and only the adapter differs. On the base model the adapter raises the identity similarity on 224 of 258 human-subject clips, lowers the mean GMI, nearly halves the share of unstable clips (20.2\% to 10.6\%) and lowers the observed maximum GMI from 3.15 to 1.19 (\cref{tab:rl_effect}, second row), while the SyncNet confidence on the selection set of \cref{sec:rl} is unchanged. Because GMI is a reward term, the table also reports the background jitter of \cref{sec:metrics}, which is not: it falls with the adapter as well, in 212 of the 282 cases (\cref{tab:rl_paired}).

\begin{figure}[htbp]
  \centering
  \includegraphics[width=0.95\textwidth]{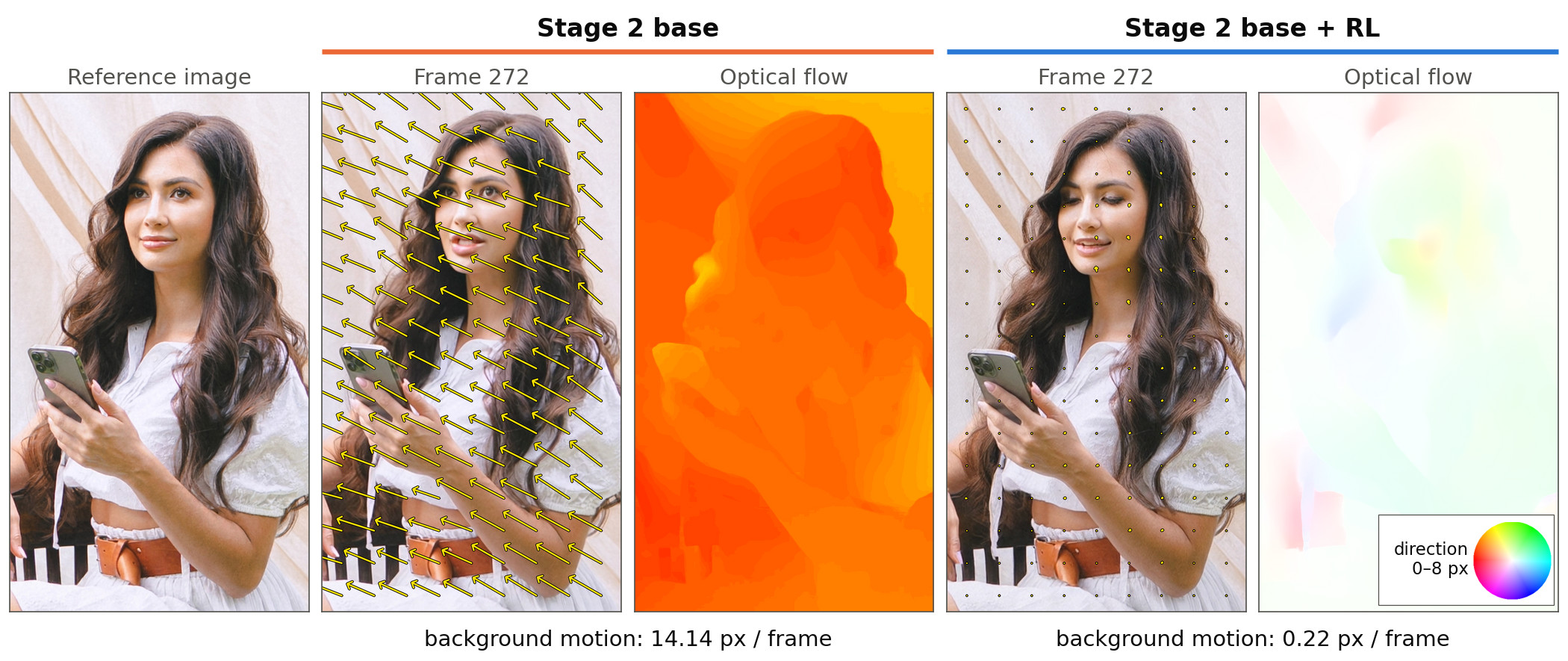}\\[4pt]
  \includegraphics[width=0.95\textwidth]{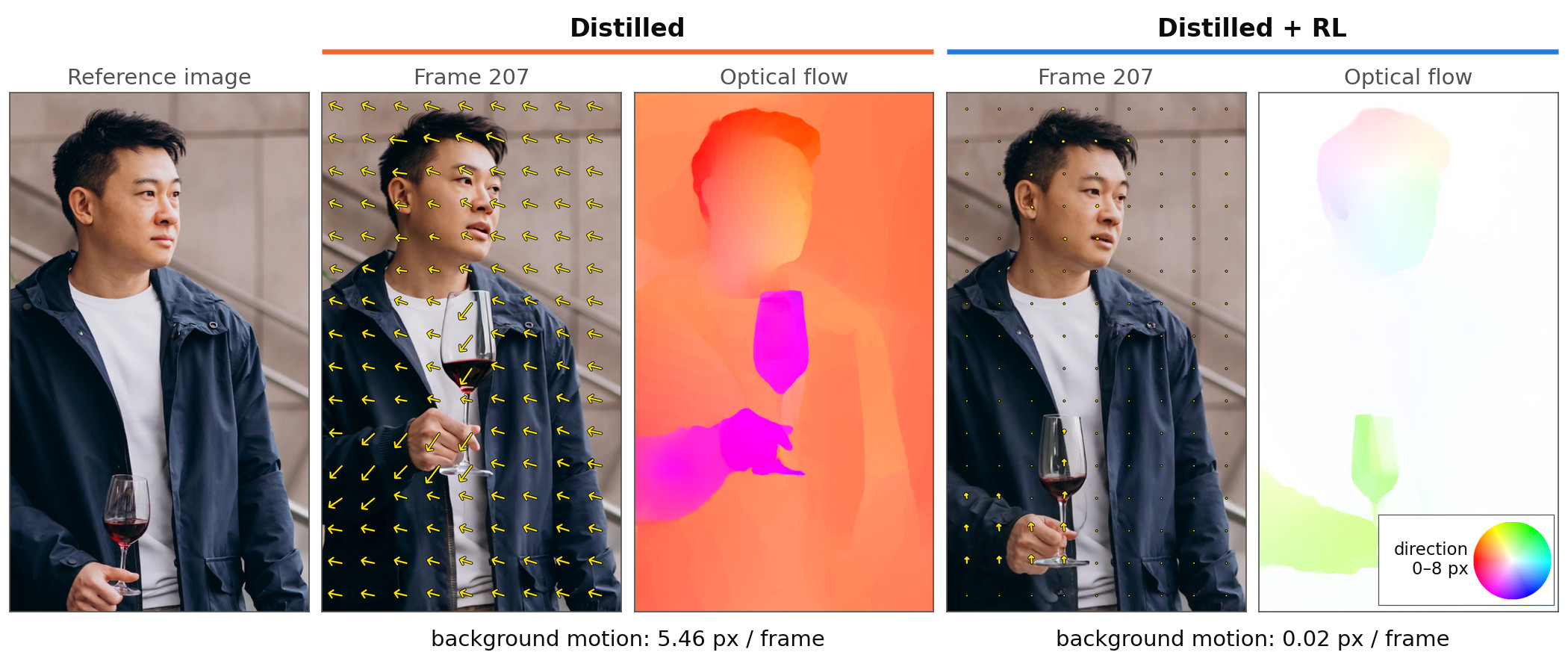}
  \caption{Optical flow to the next frame without and with the RL adapter, on the same case, frame and seed: the Stage 2 base model (top) and the distilled student (bottom). Without the adapter the whole frame translates; with it the background is still and only the subject moves. On the student, the background moves by 5.5 pixels per frame without the adapter and by 0.02 pixels with it, and only the head and the hand move. Arrows, colors and units as in \cref{fig:shake_resolution_flow}.}
  \label{fig:rl_flow}
\end{figure}

Before the adapter merge, the distilled student already has a lower unstable share than the base model. The merge reduces the observed maximum GMI from 2.67 to 1.20, while the mean difference interval includes zero and the unstable share rises from 4.6\% to 5.3\%; these observations do not establish a general improvement in the tail of the distribution. The student's background jitter falls from 0.176 to 0.126, in 219 of 282 cases, and moving-pixel share does not decrease (41.6\% to 42.7\%). This is a motion-amount observation, not evidence of preserved natural motion (\cref{fig:rl_flow}). Identity similarity rises on every human-subject clip (mean 0.754 to 0.822). Like GMI, ArcFace similarity is a reward term (\cref{sec:rl}), so this gain is measured on an optimized quantity. Brightness drift increases on both models after combined-reward post-training; it is largest on the base model with the adapter and attenuated, though not removed, in the merged student (0.412 to 0.685).

\begin{table}[htbp]
  \centering

  \caption{Effect of the RL adapter on the action-prompt set of \cref{sec:eval_sets}. Every row covers all 282 cases. ID-sim is the ArcFace similarity to the reference of \cref{sec:metrics}, on the 258 clips with a human subject; the unstable share is the fraction of clips with $\mathrm{GMI} > 0.8$; jitter is the mean background jitter of \cref{sec:metrics} in pixels per frame; brightness drift is the 95th-percentile drift of CIELAB lightness. The Stage 2 base + RL row applies the RL adapter to the base model with the multi-step sampler. The Distilled + RL row is measured on research inference clips of the final model, whereas the \baram{} row of \cref{tab:main_results} is measured on clips generated with the serving path of \cref{sec:optimization}, so the two rows do not match: the research sampler runs in BF16 with the original VAE and clean-cache updates, while the serving path uses FP8, last-step K/V reuse and the INT8 distilled decoder; both student paths use three steps and periodic reference recovery. Best in \textbf{bold} and second-best \underline{underlined}.}
  \label{tab:rl_effect}
  \small
  \begin{tabular}{lrrrrrr}
    \toprule
    \textbf{Variant} & \textbf{ID-sim} $\uparrow$ & \textbf{GMI mean} $\downarrow$ & \textbf{GMI max} $\downarrow$ & \textbf{Unstable (\%)} $\downarrow$ & \textbf{Jitter} $\downarrow$ & \textbf{Brightness} $\downarrow$ \\
    \midrule
    Stage 2 base              & 0.774 & 0.608 & 3.15 & 20.2 & 0.277 & 0.702 \\
    Stage 2 base + RL         & \textbf{0.831} & 0.491 & \textbf{1.19} & 10.6 & \underline{0.166} & 1.421 \\
    Distilled                 & 0.754 & \underline{0.451} & 2.67 & \textbf{4.6} & 0.176 & \textbf{0.412} \\
    Distilled + RL (final)    & \underline{0.822} & \textbf{0.428} & \underline{1.20} & \underline{5.3} & \textbf{0.126} & \underline{0.685} \\
    \bottomrule
  \end{tabular}
\end{table}

\begin{table}[htbp]
  \centering
  \caption{Paired differences of the RL adapter on the 282 cases of \cref{tab:rl_effect}: the mean over cases of the value with the adapter minus the value without it, with the 95\% bootstrap interval over cases (10{,}000 resamples), and the number of cases in which the value is lower with the adapter. Moving pixels is the share of pixels that move at least half a pixel between consecutive frames, in percentage points.}
  \label{tab:rl_paired}
  \small
  \begin{tabular}{llrlr}
    \toprule
    \textbf{Model} & \textbf{Measure} & \textbf{Mean difference} & \textbf{95\% interval} & \textbf{Lower with adapter} \\
    \midrule
    Stage 2 base & Background jitter & $-$0.111 & [$-$0.138, $-$0.087] & 212 \\
                 & GMI               & $-$0.117 & [$-$0.160, $-$0.076] & 160 \\
                 & Moving pixels     & $-$2.4   & [$-$3.3, $-$1.5]     & 184 \\
                 & Brightness drift  & +0.719   & [0.537, 0.906]       & 103 \\
    \midrule
    Distilled    & Background jitter & $-$0.050 & [$-$0.066, $-$0.037] & 219 \\
                 & GMI               & $-$0.023 & [$-$0.054, 0.003]    & 140 \\
                 & Moving pixels     & +1.1     & [0.4, 1.7]           & 97 \\
                 & Brightness drift  & +0.272   & [0.232, 0.314]       & 60 \\
    \bottomrule
  \end{tabular}
\end{table}

\FloatBarrier
\subsection{Ablations}
\label{sec:ablations}
The two streaming choices of \cref{sec:distillation}, the content of the attention sink and block-causal attention within the chunk, are ablated at inference time on the final student, so that each variant keeps the trained weights and changes one setting of the streaming configuration while seeds, audio and conditions stay matched (\cref{tab:ablation}). The served configuration fills the sink with copies of the reference latent (\cref{sec:distillation}); the first variant instead fills it as during training, with the reference latent and the first latents the student generates; the second attends bidirectionally within the whole chunk, which is the attention pattern of the teacher at the sampling budget of the student. Filling the sink with copies of the reference latent, as served, gives a higher identity similarity (0.831 against 0.803) and a lower GMI (0.402 against 0.496) than the training-time sink, at a slightly lower Sync-C (8.36 against 8.44); the brightness drift of the two does not differ. Attending bidirectionally within the chunk gives the highest Sync-C and the lowest brightness drift of the three, but the lowest identity similarity and the highest GMI, and it cannot emit a block before the whole chunk is denoised. In the paired differences over cases, the 95\% bootstrap interval excludes zero for every difference from the final configuration named here and includes it for the brightness drift of the training-time sink. The served configuration therefore trades a small amount of lip sync for identity and motion stability. The training-time choice of where to apply RL is covered by \cref{tab:rl_effect}, and the serving-time controls of \cref{sec:optimization}, namely condition updates and periodic recovery, are evaluated separately in \cref{tab:condition_control}.

\begin{table}[htbp]
  \centering
  \caption{Inference-time ablations of the final student on the 282 cases of the action-prompt set (\cref{sec:eval_sets}). Each mean uses only the cases that are valid for all three variants: 258 human-subject cases for ID-sim, 254 for Sync-C, and all 282 for GMI and brightness drift. Each row changes one setting of the streaming configuration of \cref{sec:distillation}: the final configuration is block-causal with the sink block holding copies of the reference latent, as served; the second row fills the sink as during training, with the reference latent and the first generated latents; the third attends bidirectionally within the whole chunk. The table reports quality only. The sink content changes neither the attention window nor the number of sampling steps, and the speed of block-causal against bidirectional attention within the chunk is compared separately in \cref{tab:causal_latency}. Best in \textbf{bold} and second-best \underline{underlined}.}
  \label{tab:ablation}
  \small
  \begin{tabular}{lrrrr}
    \toprule
    \textbf{Variant} & \textbf{ID-sim} $\uparrow$ & \textbf{Sync-C} $\uparrow$ & \textbf{GMI} $\downarrow$ & \textbf{Brightness} $\downarrow$ \\
    \midrule
    Final configuration & \textbf{0.831} & 8.36 & \textbf{0.402} & 0.346 \\
    Sink: reference and first generated latents & \underline{0.803} & \underline{8.44} & \underline{0.496} & \underline{0.335} \\
    Bidirectional within the chunk & 0.789 & \textbf{8.54} & 0.509 & \textbf{0.302} \\
    \bottomrule
  \end{tabular}
\end{table}

\begin{table}[htbp]
  \centering
  \caption{Automatic metrics of the three serving-time controls on the final checkpoint, with the metric definitions of \cref{sec:metrics}. Within one case or pair, the conditions share the reference, the audio and the seed. Each value is the mean over the cases or pairs that are valid for every condition of its block; ID-sim and Sync-C use photorealistic references only. Emotion: the prompt changes at 6.24~s of a 12~s clip; ID-sim is taken over 7.2--12~s against the neutral image, the other metrics over the whole clip; 15 pairs of 10 characters. Recovery: the sixty-minute clips of \cref{tab:recovery_long60}, scored on 21 one-minute windows per clip, which start at every minute of the first ten minutes, at every fifth minute from minute 10 to minute 55, and at 3530~s; 20 cases for ID-sim and Sync-C, 26 for GMI and brightness drift; Ours is the eight-iteration cycle of \cref{fig:taeu_streaming}. Motion: three captions that differ in the instructed amount of body movement; 9 cases for ID-sim and Sync-C, 12 for GMI and brightness drift. The emotion, recovery and motion blocks use two, one and three audio clips. Human judgements of emotion, motion and defects were not collected. In the recovery block, the best value of each column is in \textbf{bold} and the second-best \underline{underlined}.}
  \label{tab:condition_control}
  \small
  \begin{tabular}{llrrrr}
    \toprule
    \textbf{Control} & \textbf{Condition} & \textbf{ID-sim} $\uparrow$ & \textbf{Sync-C} $\uparrow$ & \textbf{GMI} $\downarrow$ & \textbf{Brightness} $\downarrow$ \\
    \midrule
    Emotion update & Image and text & 0.685 & 5.38 & 0.316 & 0.375 \\
                   & Text only      & 0.797 & 5.67 & 0.312 & 0.445 \\
    \midrule
    Recovery, 60 minutes & Fixed $p=1$     & 0.693 & \textbf{8.57} & 0.601 & 0.460 \\
                         & Fixed $p=12$    & 0.759 & \underline{8.55} & \textbf{0.536} & \underline{0.371} \\
                         & Recovery $P=16$ & \underline{0.778} & 8.52 & 0.543 & 0.387 \\
                         & Ours ($P=8$)    & \textbf{0.794} & 8.47 & \underline{0.540} & \textbf{0.361} \\
    \midrule
    Motion prompt & Static   & 0.873 & 8.40 & 0.362 & 0.257 \\
                  & Moderate & 0.851 & 8.59 & 0.412 & 0.256 \\
                  & Active   & 0.842 & 8.60 & 0.470 & 0.250 \\
    \bottomrule
  \end{tabular}
\end{table}

\FloatBarrier
\subsection{Qualitative Analysis}
\label{sec:qualitative}
\begin{figure}[htbp]
  \centering
  \includegraphics[width=0.6\textwidth]{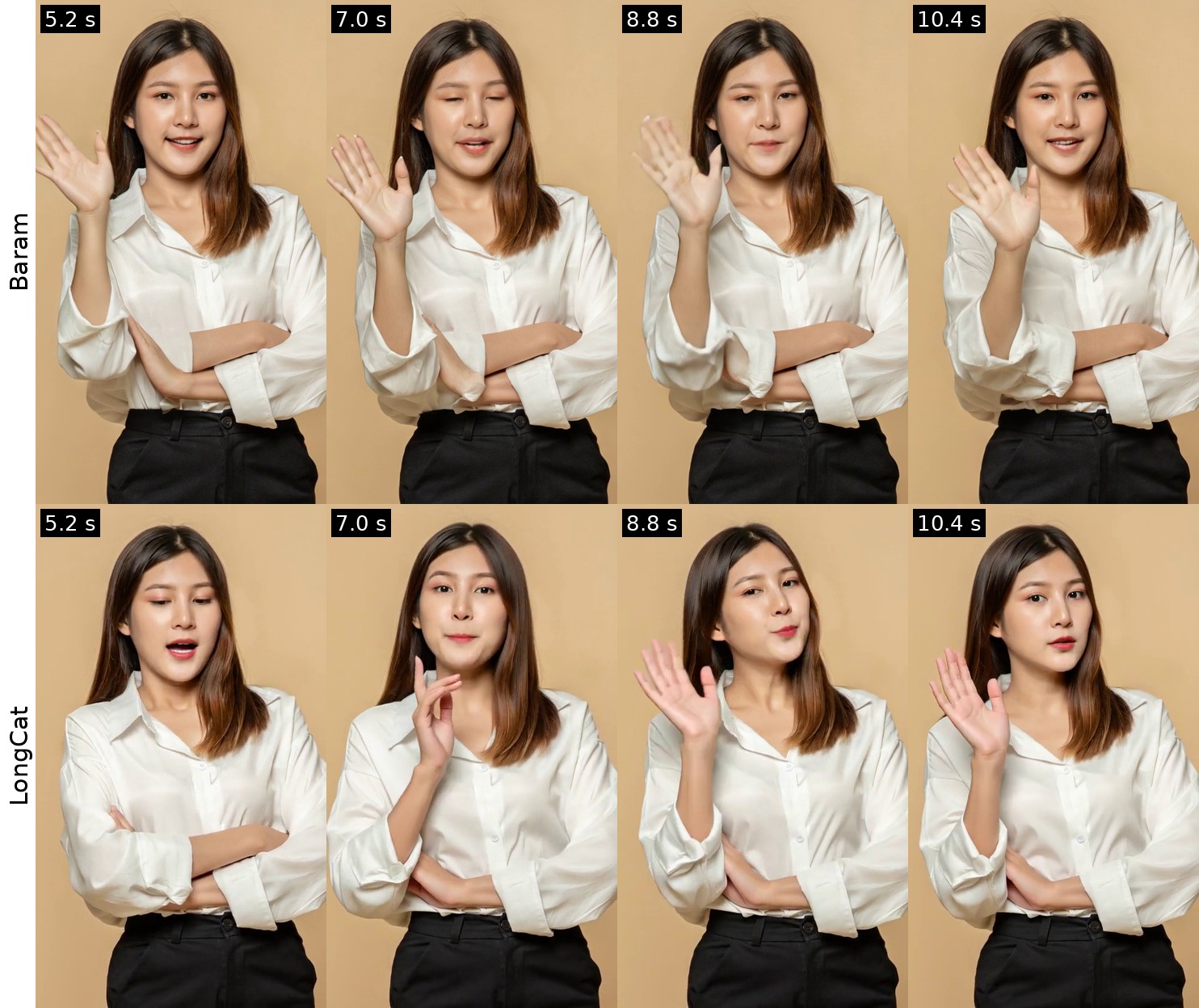}
  \caption{A hand failure of \baram{}, with LongCat-Video-Avatar on the same case at the same playback times. The prompt asks for a wave. \baram{} raises a third arm and keeps both crossed arms of the reference, whereas LongCat-Video-Avatar uncrosses one arm. The case was chosen by the authors from the benchmark cases with a low anatomy score of \baram{}; it illustrates the failure and does not estimate its rate.}
  \label{fig:qualitative_failures}
\end{figure}

\paragraph{Anatomy and long-clip failures.}
Three weaknesses of the final model recur across the measurements. The first is hands. Anatomy is the automatic metric on which \baram{} trails LongCat-Video-Avatar on both evaluation sets (\cref{tab:main_results}), and in the human study \baram{} and Company~A have the lowest clean rates for distorted hands (\cref{tab:human_ab}); on the stylized cases the clean rate of \baram{} is higher than on the full set (\cref{tab:human_ab_animation}). \Cref{fig:qualitative_failures} shows one case in which \baram{} adds a third arm for the instructed wave while the crossed arms of the reference stay in place. The anatomy score of the Stage 2 base model is close to that of the final model, so the table gives no indication that distillation or the RL adapter introduced the defect. Our attempts to optimize hand quality on the distilled student with a dedicated reward did not produce a usable model (\cref{sec:appendix_rl}), and the defect remains open.

The second is a slow change of brightness within a clip. The brightness drift of \baram{} is above that of LongCat-Video-Avatar on both sets (\cref{tab:main_results}). \Cref{tab:rl_effect} attributes part of it to RL post-training: the adapter raises the drift on the base model and on the distilled student, and no reward term penalizes it (\cref{sec:rl}). The increase is smaller on the student than on the base model but is not removed.

The third is the change of appearance over long rollouts. With a fixed read position of the reference key, the distance to the reference over sixty minutes is larger than with the periodic recovery schedule of \cref{sec:optimization} (\cref{tab:recovery_long60}), and \cref{fig:recovery_long60_case032,fig:recovery_long60_case023} show frames at matched times for two cases. These values are distances to the reference sampled once per minute; they are not failure rates, and a static output also lowers them.

\paragraph{Condition control.}
In development comparisons, paired image-and-text emotion updates were more reliable than text-only updates, which sometimes changed expression but also introduced hand or body artifacts. Periodic reference recovery reduced some long-clip drift, although difficult cases remained. \Cref{tab:condition_control} measures the three controls with the automatic metrics; the differences below are paired over cases or pairs, with 95\% bootstrap intervals. Time-varying prompts are aligned to their applied generation blocks; only renders with corrected time-to-chunk mappings are used.

For the emotion update, the image-and-text condition has a lower ID-sim than the text-only condition after the switch ($-0.112$, $[-0.155,-0.077]$) and a lower Sync-C ($-0.29$, $[-0.40,-0.20]$); the intervals for GMI and brightness drift include zero. The ID-sim is taken against the neutral image, and the image-and-text condition is conditioned on the image of the target emotion after the switch, so part of this difference follows from the changed reference. The reported pairs are 15 pairs of photorealistic characters from a random sample of the 449 rendered pairs; pairs with stylized characters are not reported, because the face detector of the lip-sync metric fails on most of their clips (53 of the 70 clips in the sample). None of the metrics measures whether the target emotion is shown. %

For recovery, the ID-sim of every other policy is below that of Ours over the sixty minutes: $-0.102$ $[-0.149,-0.060]$ for fixed $p=1$, $-0.035$ $[-0.052,-0.022]$ for fixed $p=12$ and $-0.016$ $[-0.023,-0.011]$ for recovery $P=16$. The order agrees with the ID distance of \cref{tab:recovery_long60}, which samples one frame per minute. The ID-sim advantage of the recovery schedule appears early, within the first 15~s of the clip, and is maintained over the sixty minutes: in every policy the mean ID-sim of minutes 10 to 60 differs from that of minutes 0 to 10 by at most 0.003. Fixed $p=1$ also has a higher GMI ($+0.061$, $[+0.031,+0.099]$) and a higher brightness drift ($+0.099$, $[+0.037,+0.171]$) than Ours. The Sync-C of Ours is the lowest of the four, 0.10 below fixed $p=1$ ($[0.07,0.14]$). These metrics respond to a change of the face and do not locate the start of a defect. In an unblinded inspection by one author of sampled frames (one per minute for the first ten minutes, then one per five minutes), a defect was noted in 9 of the 26 cases for fixed $p=1$, 7 for fixed $p=12$, 3 for recovery $P=16$ and 1 for Ours. A second author who watched 18 fifteen-second segments of three cases under recovery $P=16$ and Ours saw short defects in two further clips of Ours that the frames had not shown, so these counts are not failure rates.

For the motion prompt, GMI rises from Static to Active ($+0.108$, $[+0.046,+0.165]$), and ID-sim falls ($-0.031$, $[-0.040,-0.022]$). Sync-C is higher for Moderate and Active than for Static ($+0.19$, $[+0.07,+0.30]$ and $+0.20$, $[+0.01,+0.39]$), and the brightness drift does not differ. GMI measures instability of the whole frame and is not a measure of body movement alone. The historical demonstration spans 54 characters and 432 emotion assets but occupies only 11 of 15 category-by-framing cells; it is demonstration coverage rather than benchmark accuracy. %

%% file: sections/08_conclusion.tex
\section{Conclusion}
\label{sec:conclusion}

\baram{} brings together the data, training, and inference methods needed to turn a 5B video backbone into an efficient streaming avatar system: an audio-driven talking-avatar model that streams 480p portrait video from one image, a speech track, and a prompt faster than real time on a single GPU. Three things made it work. The data pipeline turned a large and heterogeneous pool of portrait video into a curated corpus with cached conditioning for every training window (\cref{sec:dataset,sec:preprocessing}). The training recipe adapted a strong video backbone to speech in two stages, distilled it into a causal few-step student, and improved identity similarity and background jitter with reinforcement learning on the bidirectional model, whose adapter is merged into the student without further distillation (\cref{sec:training}). The inference stack then made the student cheap enough to serve three real-time streams per GPU on H100 and RTX PRO 6000, and scheduled reference-position updates further improve reference preservation over 60-minute rollouts (\cref{sec:optimization}). In a muted crowd study, raters prefer \baram{} to two commercial real-time services (direct win-shares of 70.6\% and 89.0\%) and show no clear preference between it and the offline LongCat-Video-Avatar (47.8\%), which remains preferred on stylized characters (\cref{sec:results}). Together, these components provide a practical foundation for expressive avatars with lower computation per stream. %

Several limitations remain. Hands are the main visible defect, and they recur in both the automatic anatomy scores and the human study (\cref{sec:results}). Brightness drifts within a clip, and RL post-training increases the drift (\cref{sec:rl_effect}). Over long streams the appearance moves away from the reference; periodic recovery of the reference position reduces that distance at sampled time points, at a small cost in lip sync, and the sampled comparisons do not establish continuous motion or lip-sync quality over an hour, nor do they show whether the gain over a fixed position comes from the periodic return or from the positions used at the start (\cref{sec:optimization}). On stylized characters raters prefer the offline model to \baram{}, and we have no ablation that isolates the effect of the synthetic animation corpus. The human study measures visual preference in a single muted crowd round on 52 of the 282 evaluation cases, whose original portraits also served to select the Stage 2 checkpoint (\cref{sec:benchmarks}), and we have no matched public streaming baseline. Three synthetic speech clips drive all 282 cases. The serving measurements exclude network transport and do not establish end-to-end latency including the lookahead of the audio encoder. We measure selective NVFP4 quality on short B300 clips with K/V reuse enabled (\cref{tab:nvfp4_quality}). Quality on RTX PRO 6000, on long NVFP4 streams, and with K/V reuse disabled remains unmeasured for this recipe. The audio mask is placed by face detection on the reference image and can miss the face of a stylized or animal character (\cref{sec:additional_qualitative}). Generation is limited to 480p, and the model has been tuned for upper-body portraits rather than full-body or multi-person scenes.

Future work includes a hand-quality reward and finer hand supervision, reinforcement learning without guidance distillation, a longer effective context for the causal student, and pruning of the student for lower-end GPUs. We release the distilled student with the reinforcement-learning adapter merged and the inference code for non-commercial use, both under the CC BY-NC-SA 4.0 license, and this report under CC BY 4.0; the reviewed synthetic animation clips are public (\cref{sec:data_synthetic}), while the training code, the data pipeline, and the evaluation portraits are not released. The non-commercial term follows the terms of the public datasets and curation tools used in training (\cref{sec:dataset}), which the model card states explicitly. The release is meant to support further research and development. %

\section*{Safety and Responsible Use}
A model that animates any face from a single image can be misused to impersonate real people. We release \baram{} for research and non-commercial use only, and the model card asks users to obtain consent from the person whose image or voice is used and to disclose generated media where it could be mistaken for a recording. We do not operate a public service on this model. The released inference code does not watermark its output, attach provenance metadata, or verify identity and consent, so applications built on it should add safeguards suited to their users; misuse can be reported to the authors at the addresses on the title page. %

%% file: sections/09_contributions.tex
\section{Contributions}
\label{sec:contributions}

Geonsu Lee$^{*}$, Hyuk-Gi Lee$^{*}$, Junseo Park$^{*}$, Seongtae Kim$^{*}$, Taewoo Kim$^{*}$, Younggun Lee$^{\dagger}$

{\small $^{*}$ Equal contribution. $^{\dagger}$ Corresponding author. All authors are with Neosapience.} %

Geonsu Lee led the project and the report, and built the VideoSF data pipeline and the training corpus (\cref{sec:dataset,sec:preprocessing}). Seongtae Kim trained the base model (\cref{sec:stage1,sec:stage2}), developed the reinforcement-learning stage (\cref{sec:rl}), and designed and ran the evaluation, including the human study (\cref{sec:evaluation}). Hyuk-Gi Lee developed the distillation and reinforcement-learning stages (\cref{sec:distillation,sec:rl}). Junseo Park built the real-time serving stack, including the low-precision transformer inference, the shared decoder, and the multi-stream deployment (\cref{sec:optimization}). Taewoo Kim contributed synthetic-data generation, captioning and latent preprocessing, prompt conditioning, integration into the internal avatar API, and the scheduled reference-position updates for long streams (\cref{sec:optimization}). Younggun Lee advised the project, giving feedback on its direction and results throughout.

\section*{Acknowledgements}
Part of this work was carried out under the Advanced GPU Utilization Support Program (April 1 to July 15, 2026) of the National IT Industry Promotion Agency (NIPA) and the Korea Association for ICT Promotion (KAIT), which provided the B200 nodes used for Stage 1 and the first part of Stage 2 (\cref{tab:compute}); all other compute was provided by Neosapience. %

\section*{LLM Usage Statement}
OpenAI and Anthropic tools assisted the preparation of this report. Coding assistants from OpenAI and Anthropic were used to write and run scripts for measurements, evaluation statistics, and figures. Qwen3-VL generated training-window captions and evaluation prompts; GPT-4o generated captions for the Stage 2 selection references. Qwen3-VL captioned the character images of the synthetic corpus (\cref{sec:data_synthetic}), and a Gemini image model created and edited reference images of the evaluation set (\cref{sec:benchmarks}). Gemini~2.5~Flash compared the prompts of the evaluation set with their reference images (\cref{sec:data_eval_sets}). Qwen3-VL-8B labeled pairs of hand crops for the hand reward model of \cref{sec:appendix_rl}. That model was used only in attempts that are not part of the final model. Generative image-editing and video-generation models were used for the synthetic corpus and evaluation variants described in \cref{sec:dataset,sec:data_captions,sec:data_eval_sets}. The speech clips of the evaluation set and of the Stage~2 checkpoint selection were synthesized with a text-to-speech system (\cref{sec:benchmarks,sec:stage2}). The authors remain responsible for all scientific claims, citations, and reported results.

%% file: sections/10_appendix.tex
\section{Appendix}
\label{sec:appendix}

\subsection{Distillation Schedule}
\label{sec:appendix_distill}
The student of \cref{sec:distillation} denoises each block in three steps of a shifted schedule; \cref{tab:distill_config} lists the configuration of the student and of the training rollout.

\begin{table}[htbp]
  \centering
  \caption{Student, rollout and optimization configuration for distillation (\cref{sec:distillation}). The regression stage precedes DMD.}
  \label{tab:distill_config}
  \begin{tabular}{lr}
    \toprule
    \textbf{Setting} & \textbf{Value} \\
    \midrule
    Student denoising steps per block   & 3 \\
    Student timesteps (shift 5)         & 1000, 952, 636 \\
    Teacher guidance scale (text / audio) & 5 / 3 \\
    Block size (latent frames)          & 3 \\
    KV cache                            & sink block + previous block \\
    Sink block (train / serve)          & ref + 2 generated / 3$\times$ref \\
    Chunk length (latent frames)        & 12 \\
    ODE pairs (animation share)         & 4{,}000 (50\%) \\
    ODE regression                      & 1{,}000 steps, batch 384 \\
    DMD                                 & 3{,}500 steps, batch 256 \\
    Fake-score updates per generator update & 5 \\
    Learning rate (generator / fake score) & $2\times10^{-6}$ / $4\times10^{-7}$ \\
    Optimizer                           & AdamW, $\beta=(0, 0.999)$ \\
    Generator EMA decay                 & 0.99 \\
    Score timestep range                & 2--98\% \\
    Hardware                            & 8$\times$ B300, FSDP, bf16 \\
    \bottomrule
  \end{tabular}
\end{table}

\subsection{Reinforcement Learning Details}
\label{sec:appendix_rl}
\Cref{tab:rl_config} lists the configuration of the final adapter of \cref{sec:rl}. The final run used an identity reward weight of 5 and a KL coefficient of $3\times10^{-4}$. The longer run in \cref{fig:rl_reward} used 2.5 and $4\times10^{-3}$, respectively. We compared checkpoints from the two runs on 294 development cases, measuring identity similarity, motion instability and brightness drift. Rewards are computed on the decoded rollout including the clean motion-prefix frames, so that continuity across the prefix boundary is scored as well. An epoch is dominated by sampling and reward computation rather than by the parameter update.
We set the GMI reward weight from 256 rollouts, 16 for each of 16 prompts sampled from the training catalog. The variation in GMI across rollouts gave a weight of 2.85, which we capped at 2.0.

\paragraph{Attempts on the distilled student.}
Before settling on the base model as the policy, we applied three families of methods directly to the few-step student, each with a LoRA on the student and a hand-quality reward described below, since hand defects were the most visible failure of the student. GRPO with the windowed SDE sampler did not change the hand quality: in a paired comparison with matched inputs and noise, the causal effect of the learned weights was indistinguishable from zero, the apparent reward gain of the rollouts was a selection effect of the stochastic sampler, and a larger learning rate degraded the whole frame into blur. A second GRPO variant with a bounded structural reward and a looser trust region did move the policy, but only along the stochastic rollouts: on the deterministic inference sampler the defect rate worsened. We attribute this to the gap between the SDE training distribution and the ODE serving path, which is wide for a three-step student because later steps cannot absorb the injected noise and because the Self Forcing student has only seen its own deterministic trajectories. Reward-gradient fine-tuning in the manner of ReFL~\citep{refl2023}, which back-propagates through the deterministic sampler, did move the student on the inference path, but the unguarded objective collapsed all hands to a single template within a few hundred steps; a guarded variant with a reward cap, a KL anchor and diversity monitoring lowered the defect rate on fixed evaluation clips at its best checkpoint before the same exploitation reappeared. Online DPO on best-of-$N$ pairs pushed the student toward blur. We therefore moved RL to the base model, where multi-step stochastic sampling is the regular inference path, and merged the result into the student.

\paragraph{Hand reward model.}
The hand reward used in these attempts is a pairwise ranker over hand crops. Crops from generated clips were compared within clip groups by a vision--language model, Qwen3-VL-8B~\citep{qwen3vl2025}, with an order-consistency filter, and the accepted pairs were split by source video into training, validation and a gold set. A SigLIP image encoder~\citep{siglip2023} with a linear head was trained with a Bradley--Terry loss on these pairs; \cref{tab:hand_reward} summarizes the data and its agreement with human judgments. The model proved reliable as a measurement but exploitable as an optimization target, and the hand defects reported in \cref{sec:results} remain open.

\begin{table}[htbp]
  \centering
  \caption{Hand reward model used in the attempts on the distilled student: training data and agreement with human judgments. Label precision is measured on a human-checked sample of 150 accepted pairs, on the 95 pairs for which a direction could be judged; the other 55 were judged as ties or undecidable; pair agreement on a separate set of human-labeled pairs; the AUC separates unselected real hands from defective generated hands.}
  \label{tab:hand_reward}
  \begin{tabular}{lr}
    \toprule
    \textbf{Item} & \textbf{Value} \\
    \midrule
    Pair labeler                         & Qwen3-VL-8B, order-consistency filter \\
    Accepted pairs                       & $\approx$31k \\
    Label precision, human-checked sample & 90 of 95 (94.7\%) \\
    Encoder                              & SigLIP, 384 px, linear head \\
    Agreement with human pairs           & 86.8\% of 1{,}781 \\
    Real vs.\ defective hands (AUC)      & 0.875 \\
    \bottomrule
  \end{tabular}
\end{table}

\paragraph{Guidance-free rollouts.}
We also trained a variant whose rollouts use a single unguided forward pass, following the observation of \citet{flowgrpo2025} that RL effectively performs guidance distillation. It reduced the epoch time by about 30\% and matched the guided run at equal steps when evaluated through the guided inference pipeline, but it is not part of the final model.

\begin{table}[htbp]
  \centering
  \caption{RL post-training setup of the final adapter (\cref{sec:rl}). Reward weights are the $w_i$ of \cref{eq:rl_adv}; $\epsilon$ and $\beta$ are the clip range and the KL weight of \cref{eq:rl_grpo}.}
  \label{tab:rl_config}
  \begin{tabular}{lr}
    \toprule
    \textbf{Setting} & \textbf{Value} \\
    \midrule
    Policy                              & Stage 2 base + LoRA on the attention projections \\
    LoRA targets                        & self/cross-attn $q,k,v,o$ (audio attn frozen) \\
    LoRA rank / $\alpha$                 & 128 / 64 \\
    Rollout sampler                     & guided multi-step sampler of the base \\
    Rollout steps; guidance (text / audio) & 16; 5 / 3 \\
    Stochastic window                   & 2 steps, placed within the first 6 \\
    Group size; conditions per epoch    & 16; 128 \\
    Samples per update; updates per epoch & 1{,}024; 2 \\
    Clip range $\epsilon$; KL weight $\beta$ & $10^{-3}$; $3\times10^{-4}$ \\
    Optimizer; learning rate            & AdamW; $10^{-4}$ \\
    Adapter EMA decay                   & 0.9 \\
    Selected checkpoint                 & 100 updates (50 epochs) \\
    Reward terms                        & HPSv3 (mean and top-30\%), VideoAlign MQ and TA, \\
                                        & identity, sync, GMI \\
    Reward weights                      & HPSv3 mean 1, HPSv3 top-30\% 1, MQ 1, TA 1, \\
                                        & identity 5, sync 1, GMI 2 \\
    GMI reward                          & NeuFlow v2 flow, coherent block-flow median, \\
                                        & max RMS high-frequency motion over 1 s windows \\
    Hardware                            & 8$\times$ B300, bf16, 50 min per epoch \\
    \bottomrule
  \end{tabular}
\end{table}

\subsection{Evaluation Protocol Details}
\label{sec:appendix_protocol}
The construction of the test cases and their captions is given in \cref{sec:benchmarks}, and the face detector, the crop and the checkpoint of the lip-sync metric in \cref{sec:metrics}. This section gives the protocol of the crowd study.

\paragraph{Recruitment.}
The study was open to participants of the platform who are fluent in English, have an approval rate of at least 95\% and at least 10 approved submissions, and use a desktop browser. Participants of our five earlier pilot studies were not eligible. All 52 places were completed.

\paragraph{Session.}
A session has 18 comparison pages: two tutorial pairs with an explained answer, twelve study pairs, three gold pairs and one repeated pair. The instructions ask raters to compare videos A and B against the reference image and the motion instruction, to answer each question only on what it asks, and to choose ``Similar'' when the two videos are alike on that axis. After the tutorial, a quiz asks what the movement question measures, when ``No defects'' may be confirmed, and whether sound counts; a rater needs three correct answers and has two attempts. The left-right position and the page order are randomized per rater, and each system appears equally often on each side over the study. The videos are muted, loop over the first 8.8~s, and pause when the browser tab is hidden.

\paragraph{Questions.}
The four comparison questions are ``Which video is better overall?'', ``Which video has more movement?'', ``Which video better preserves the person and clothing in the reference image?'' and ``Which video has better visual quality (sharper, cleaner picture)?''. The defect checklist has eight rows, each answered with left, none, right or both: ``Distorted or extra hands, fingers, or arms (e.g., a third arm)'', ``Distorted face, eyes, teeth, or mouth'', ``Sudden flickering'', ``Gradual change in brightness or color across the whole image'', ``Camera shake or drifting composition'', ``Unnatural movement'', ``Does not perform the requested motion'' and ``Physically implausible behavior of a held object''.

\paragraph{Rater checks.}
\Cref{tab:rater_checks} lists the checks. We wrote the rules and thresholds before the study was published, and they affect only the analysis: every completed submission was paid. A gold failure excludes a rater alone, and the softer flags exclude a rater when two or more apply. The repeat flag alone applies to 30 of the 52 raters, which is why it does not exclude by itself.

\begin{table}[htbp]
  \centering
  \caption{Rater checks of the crowd study and the number of raters that each rule excludes. Of 52 raters, 10 fail a gold rule and 8 further raters carry two or more soft flags, which leaves 34.}
  \label{tab:rater_checks}
  \small
  \begin{tabular}{lll}
    \toprule
    \textbf{Check} & \textbf{Rule for exclusion} & \textbf{Raters} \\
    \midrule
    \multicolumn{3}{l}{\textit{Gold rules (one failure excludes)}} \\
    Degraded gold, 2 pairs & the degraded copy is not judged worse in visual quality in both pairs & 2 \\
    Defect gold, 1 pair    & the hand defect of the marked clip is not reported & 6 \\
    Both gold rules        & & 2 \\
    \midrule
    \multicolumn{2}{l}{\textit{Soft flags (two or more exclude)}} & 8 \\
    Repeated pair          & fewer than 4 of the 4 comparison answers are repeated & \\
    Side bias              & share of ``left'' answers outside 0.15--0.85 & \\
    Ties                   & share of ``Similar'' answers above 0.60 & \\
    No defects             & share of defect rows answered ``none'' above 0.95 & \\
    Answer pattern         & one complete answer pattern on more than half of the pairs & \\
    Speed                  & more than half of the pairs answered within 1.5~s after one loop & \\
    Burst                  & all answers of a pair given within 2~s, on more than half of the pairs & \\
    Peer agreement         & agreement with the second rater of the same pairs below 0.40 & \\
    \bottomrule
  \end{tabular}
\end{table}

\subsection{Additional Results}
\label{sec:appendix_results}
\paragraph{Causal versus bidirectional inference.}
\Cref{tab:causal_latency} compares block-causal inference of the final student with bidirectional attention within the 12-latent chunk, the third variant of \cref{tab:ablation}, on the same checkpoint, clips, FP8 precision and decoder, with the same eager DiT execution (no block compilation, CUDA graphs or K/V reuse). In this setting the bidirectional variant is the faster of the two: clip RTF 1.38 versus 2.01, and 369 versus 622~ms of steady producer time per 12 frames. In this execution the block-causal student runs four forwards over a three-latent block for every 12 frames (three denoising steps and the K/V cache write), whereas the bidirectional variant runs three forwards over a 12-latent chunk for every 24 frames. The comparison does not include the block compilation, CUDA graphs and last-step K/V reuse with which the block-causal student is served; its serving speed is reported in \cref{tab:serving}. Block compilation of the bidirectional 12-latent chunk was not measured, and last-step K/V reuse does not apply to it because it keeps no K/V cache. The order of the eager rows is specific to this setting. On the producer boundary of \cref{tab:dit_optimization_ladder}, where both students run eager BF16 in separate runs, the bidirectional student takes 465.5~ms per 12 frames against 245.2~ms for the block-causal student; those two runs also differ in reference, motion and window handling (\cref{sec:inference_optimizations}), so neither comparison isolates precision. Independently of execution speed, the bidirectional schedule must receive 1.44~s of audio before it can emit any frame (the first 36 frames at once) and then emits 24 frames for every 0.96~s of audio, whereas the block-causal schedule emits 12 frames for every 0.48~s of audio. These timings establish no quality equivalence; quality is compared in \cref{tab:ablation}.

\paragraph{Sensitivity of the human study.}
\Cref{tab:human_sensitivity} repeats the overall win-share of \cref{tab:human_ab} under a weaker exclusion rule that applies only the gold-pair rules of \cref{tab:rater_checks} (both the degraded-copy and the marked-defect gold pairs) and retains 42 raters, and on the two halves of the human-study set. The order of the four systems on all 52 cases does not change under the weaker rule. On the 26 cases with a photorealistic portrait \baram{} leads LongCat-Video-Avatar, and on the 26 stylized cases LongCat-Video-Avatar leads, as reported in \cref{sec:results}.

\begin{table}[htbp]
  \centering
  \caption{Overall win-share (\%) of the crowd study with 95\% bootstrap intervals over raters, under the exclusion rule of the study (34 raters) and under the gold-pair rules only (degraded-copy and marked-defect gold pairs; 42 raters), on all cases and on the photorealistic and stylized halves of the human-study set. The last column is the win-share of \baram{} in its direct pairs with LongCat-Video-Avatar. In each row the highest win-share of the four systems is in \textbf{bold} and the second-highest \underline{underlined}; the last column is not ranked.}
  \label{tab:human_sensitivity}
  \footnotesize\setlength{\tabcolsep}{4pt}
  \resizebox{\textwidth}{!}{%
  \begin{tabular}{llrrrrrr}
    \toprule
    \textbf{Rule} & \textbf{Cases} & \textbf{Judgments} & \textbf{\baram{}} & \textbf{LongCat} & \textbf{Company A} & \textbf{Company B} & \textbf{\baram{} vs.\ LongCat} \\
    \midrule
    Study rule & All 52 & 408 & \textbf{69.1} [64.2, 74.5] & \underline{63.2} [56.9, 69.9] & 49.3 [44.9, 53.9] & 18.4 [14.0, 22.8] & 47.8 [35.3, 60.3] \\
    Study rule & Photorealistic 26 & 211 & \textbf{70.6} [62.1, 77.7] & \underline{52.4} [43.7, 62.4] & 46.6 [39.3, 54.2] & 29.5 [21.9, 37.4] & 59.2 [43.6, 73.8] \\
    Study rule & Stylized 26 & 197 & \underline{67.4} [58.8, 75.8] & \textbf{75.0} [68.4, 81.4] & 52.0 [44.0, 60.4] & 6.6 [2.7, 10.6] & 33.3 [19.0, 48.3] \\
    \midrule
    Gold only & All 52 & 504 & \textbf{67.7} [62.7, 72.8] & \underline{60.7} [54.8, 66.9] & 52.2 [47.4, 56.9] & 19.4 [15.5, 23.8] & 50.0 [39.3, 60.1] \\
    Gold only & Photorealistic 26 & 254 & \textbf{68.6} [60.9, 75.6] & \underline{52.4} [43.6, 61.2] & 48.8 [42.3, 55.4] & 30.2 [23.1, 37.6] & 57.1 [42.4, 70.8] \\
    Gold only & Stylized 26 & 250 & \underline{66.7} [59.0, 73.5] & \textbf{69.2} [62.5, 76.3] & 55.4 [47.9, 63.1] & 8.1 [4.5, 12.1] & 42.9 [29.5, 56.0] \\
    \bottomrule
  \end{tabular}}
\end{table}

\paragraph{Breakdown by action and by speech clip.}
\Cref{tab:breakdown} splits the automatic metrics of \baram{} and LongCat-Video-Avatar over the 282 cases by the requested action and by the language of the speech clip. \baram{} has the higher identity similarity on the talking and expressive-talking cases, and LongCat-Video-Avatar on the waving cases; the two are level on the other actions. Sync-D is lower for \baram{} in every group. Brightness drift of \baram{} is highest on the waving cases and on the Korean clip.

\begin{table}[htbp]
  \centering
  \caption{Automatic metrics of \baram{} (B) and LongCat-Video-Avatar (L) on the 282 cases, by action and by the language of the speech clip. Each cell is the mean over the cases of the group that are valid for both systems; identity similarity and lip sync are not scored on animal characters. The two English clips are pooled.}
  \label{tab:breakdown}
  \footnotesize\setlength{\tabcolsep}{4pt}
  \begin{tabular}{lrrrrrrrrrrr}
    \toprule
    & & \multicolumn{2}{c}{\textbf{ID-sim} $\uparrow$} & \multicolumn{2}{c}{\textbf{Sync-C} $\uparrow$} & \multicolumn{2}{c}{\textbf{Sync-D} $\downarrow$} & \multicolumn{2}{c}{\textbf{GMI} $\downarrow$} & \multicolumn{2}{c}{\textbf{Bright.} $\downarrow$} \\
    \cmidrule(lr){3-4} \cmidrule(lr){5-6} \cmidrule(lr){7-8} \cmidrule(lr){9-10} \cmidrule(lr){11-12}
    \textbf{Group} & \textbf{Cases} & B & L & B & L & B & L & B & L & B & L \\
    \midrule
    Talk               & 130 & 0.849 & 0.807 & 8.58 & 8.50 & 7.12 & 7.73 & 0.340 & 0.427 & 0.313 & 0.171 \\
    Expressive talk    & 26  & 0.832 & 0.803 & 8.50 & 8.32 & 7.31 & 7.89 & 0.404 & 0.468 & 0.360 & 0.287 \\
    Wave               & 26  & 0.792 & 0.808 & 8.25 & 8.44 & 7.32 & 7.76 & 0.523 & 0.469 & 0.508 & 0.404 \\
    Hold or use object & 52  & 0.820 & 0.824 & 7.92 & 8.17 & 7.57 & 7.88 & 0.442 & 0.437 & 0.343 & 0.204 \\
    Heart, V sign, nod & 24  & 0.794 & 0.794 & 8.23 & 8.54 & 7.27 & 7.56 & 0.464 & 0.501 & 0.344 & 0.432 \\
    Animal character   & 24  & --    & --    & --   & --   & --   & --   & 0.454 & 0.459 & 0.350 & 0.122 \\
    \midrule
    English            & 204 & 0.832 & 0.810 & 8.40 & 8.45 & 7.33 & 7.91 & 0.412 & 0.456 & 0.313 & 0.236 \\
    Korean             & 78  & 0.827 & 0.807 & 8.31 & 8.30 & 7.05 & 7.36 & 0.374 & 0.416 & 0.433 & 0.206 \\
    \bottomrule
  \end{tabular}
\end{table}

\paragraph{Attention-head pruning.}
We measured the speed effect of removing self-attention heads from the bidirectional Stage 2 model, without retraining and without a quality measurement. Removing 6 of the 24 self-attention heads of every block removes 4.6\% of the transformer parameters (6.13B to 5.85B, not counting the audio projection). On one H100, at 30 sampling steps with guidance, the median transformer forward time falls from 180.0 to 163.4~ms (9.2\%) and the time for a 9~s clip from 139.6 to 128.9~s (7.7\%). In a run with 4 sampling steps the transformer takes a smaller share of the clip time and the gain is 4.9\%, so the benefit shrinks for a few-step student. The final model keeps all heads.

\begin{table}[htbp]
  \centering
  \caption{Block-causal versus bidirectional inference of the final student on one H100 (80\,GB): 12 action-prompt clips (9--12~s, $480\!\times\!832$, 25~fps), two timed passes per clip, mean and p95 over the 24 passes. Both rows share the checkpoint, inputs, seed, three sampling steps, FP8 DiT linears, the INT8 Turbo-VAED decoder~\citep{turbovaed2026} and eager DiT blocks without block compilation, CUDA graphs or K/V reuse, and differ only in attention: block-causal over three-latent blocks with a K/V cache, or bidirectional within each 12-latent chunk as in the third variant of \cref{tab:ablation}. Generation is the synchronized producer time, decode the time of the decoder requests, and clip RTF their sum divided by the audio duration, including the slower first generation calls of each pass and excluding per-clip conditioning and output writing; steady generation is the median producer time per 12 output frames after the first three output-producing calls. Audio before first output is fixed by the schedule; the serving configuration of the block-causal student is measured in \cref{tab:serving}.}
  \label{tab:causal_latency}
  \small\setlength{\tabcolsep}{4pt}
  \begin{tabular}{lrrrrrr}
    \toprule
    \textbf{Attention} & \multicolumn{2}{c}{\textbf{Clip RTF} $\downarrow$} & \makecell{\textbf{Generation}\\\textbf{RTF}} & \makecell{\textbf{Decode}\\\textbf{RTF}} & \makecell{\textbf{Steady generation}\\\textbf{(ms / 12 frames)}} & \makecell{\textbf{Audio before first}\\\textbf{output (s)}} \\
     & mean & p95 & mean & mean & median & \\
    \midrule
    Block-causal & 2.011 & 2.137 & 1.912 & 0.099 & 622 & 0.48 \\
    Bidirectional within the chunk & 1.384 & 1.503 & 1.290 & 0.094 & 369 & 1.44 \\
    \bottomrule
  \end{tabular}
\end{table}

\paragraph{Paired comparison with the baselines.}
\Cref{tab:paired_diff} gives, for each metric of \cref{tab:main_results}, the mean per-case difference between \baram{} and each baseline with a 95\% bootstrap interval. Because every arm is scored on the same cases, the paired difference removes the variation between cases that the per-arm means of \cref{tab:main_results} carry. Against LongCat-Video-Avatar, the only other arm with substantial motion, \baram{} is ahead on identity similarity, aesthetic quality and Sync-D and behind on brightness drift and anatomy on both evaluation sets; its lower motion instability holds on the four-arm set but not on the two-arm set, and Sync-C does not separate the two. Against the two hosted services, the stability differences follow their near-static output (\cref{tab:main_results}, dynamic degree); on identity similarity \baram{} is ahead of Company~A and behind Company~B, and it leads Company~A by a wide margin on both lip-sync metrics.

\begin{table}[htbp]
  \centering
  \caption{Paired differences between \baram{} and each baseline on the automatic metrics of \cref{tab:main_results}: the mean over cases of \baram{} minus the baseline, with the 95\% bootstrap interval over cases (10{,}000 resamples) in brackets. Each comparison uses the cases valid for both arms. Arrows give the better direction of the metric. \textbf{Bold}: the interval excludes zero in favor of \baram{}; \textit{italic}: it excludes zero in favor of the baseline. Company~B does not consume the source audio and has no lip-sync entry.}
  \label{tab:paired_diff}
  \footnotesize\setlength{\tabcolsep}{4pt}
  \begin{tabular}{lllll}
    \toprule
    & \multicolumn{3}{c}{\textbf{Four-arm set}} & \textbf{Two-arm set} \\
    \cmidrule(lr){2-4} \cmidrule(lr){5-5}
    \textbf{Metric} & \textbf{vs.\ LongCat} & \textbf{vs.\ Company A} & \textbf{vs.\ Company B} & \textbf{vs.\ LongCat} \\
    \midrule
    ID-sim $\uparrow$ & \textbf{+0.026} {\scriptsize[0.017, 0.034]} & \textbf{+0.015} {\scriptsize[0.003, 0.027]} & \textit{$-$0.032} {\scriptsize[$-$0.045, $-$0.017]} & \textbf{+0.016} {\scriptsize[0.006, 0.025]} \\
    Aesthetic $\uparrow$ & \textbf{+0.047} {\scriptsize[0.042, 0.052]} & \textbf{+0.051} {\scriptsize[0.047, 0.056]} & \textbf{+0.039} {\scriptsize[0.033, 0.045]} & \textbf{+0.052} {\scriptsize[0.046, 0.057]} \\
    Imaging $\uparrow$ & $-$0.001 {\scriptsize[$-$0.003, 0.000]} & \textbf{+0.004} {\scriptsize[0.002, 0.007]} & \textit{$-$0.004} {\scriptsize[$-$0.006, $-$0.002]} & $-$0.001 {\scriptsize[$-$0.003, 0.002]} \\
    GMI $\downarrow$ & \textbf{$-$0.060} {\scriptsize[$-$0.083, $-$0.038]} & \textit{+0.126} {\scriptsize[0.100, 0.151]} & \textit{+0.159} {\scriptsize[0.114, 0.202]} & $-$0.013 {\scriptsize[$-$0.042, 0.017]} \\
    Brightness $\downarrow$ & \textit{+0.109} {\scriptsize[0.058, 0.160]} & \textbf{$-$0.344} {\scriptsize[$-$0.431, $-$0.258]} & \textit{+0.176} {\scriptsize[0.122, 0.224]} & \textit{+0.138} {\scriptsize[0.091, 0.182]} \\
    Anatomy $\uparrow$ & \textit{$-$0.041} {\scriptsize[$-$0.065, $-$0.019]} & \textit{$-$0.054} {\scriptsize[$-$0.084, $-$0.025]} & \textit{$-$0.039} {\scriptsize[$-$0.072, $-$0.007]} & \textit{$-$0.084} {\scriptsize[$-$0.127, $-$0.046]} \\
    Sync-C $\uparrow$ & $-$0.01 {\scriptsize[$-$0.10, 0.09]} & \textbf{+2.86} {\scriptsize[2.73, 2.99]} & -- & $-$0.09 {\scriptsize[$-$0.29, 0.09]} \\
    Sync-D $\downarrow$ & \textbf{$-$0.53} {\scriptsize[$-$0.60, $-$0.46]} & \textbf{$-$2.53} {\scriptsize[$-$2.65, $-$2.42]} & -- & \textbf{$-$0.45} {\scriptsize[$-$0.64, $-$0.23]} \\
    \bottomrule
  \end{tabular}
\end{table}

\paragraph{Lip sync and motion of the recovery policies.}
\Cref{tab:recovery_sync_motion} reports lip sync, GMI and brightness drift for the 130 one-minute clips of \cref{tab:recovery_drift,tab:recovery_events}, with the metric definitions of \cref{sec:metrics}. Each clip is scored over its full 60.96~s. Lip sync uses the 20 photorealistic references, and all 100 of their clips have a valid score. GMI and brightness drift use all 26 references. Lip sync is not reported on the six stylized references, where SyncNet scores are less reliable (Sync-C between 7.44 and 7.79 on average in every configuration, and one clip without a score because the face detector misses some frames); in a visual check of the 14 stylized clips that have no score or a Sync-C in the lowest tenth of the 130 clips, the lip motion follows the speech in all 14.

\begin{table}[htbp]
  \centering
  \caption{Lip sync and motion of the recovery configurations of \cref{tab:recovery_drift,tab:recovery_events} on the one-minute clips. Optimized $P=8$ uses the schedule of Ours with the optimized implementation of \cref{tab:recovery_events} and is not part of the policy comparison. Each value is the mean over cases: 20 photorealistic references for Sync-C and Sync-D, 26 references for GMI and brightness drift. Among the four policies the best value is in \textbf{bold} and the second-best \underline{underlined}; tied values share the mark, and the optimized row is not ranked.}
  \label{tab:recovery_sync_motion}
  \small\setlength{\tabcolsep}{4pt}
  \begin{tabular}{lrrrr}
    \toprule
    \textbf{Policy} & \textbf{Sync-C} $\uparrow$ & \textbf{Sync-D} $\downarrow$ & \textbf{GMI} $\downarrow$ & \textbf{Bright.} $\downarrow$ \\
    \midrule
    Fixed $p=1$     & \textbf{8.63} & \textbf{7.08} & 0.607 & 1.279 \\
    Fixed $p=12$    & \underline{8.61} & \underline{7.14} & \textbf{0.530} & 0.941 \\
    Recovery $P=16$ & 8.53 & 7.20 & \textbf{0.530} & \underline{0.828} \\
    Ours ($P=8$)    & 8.48 & 7.27 & \textbf{0.530} & \textbf{0.790} \\
    \midrule
    Optimized $P=8$ & 8.53 & 7.24 & 0.589 & 0.521 \\
    \bottomrule
  \end{tabular}
\end{table}

\subsection{Sample Prompts and Outputs}
\label{sec:appendix_samples}
A caption of the action-prompt set joins the description of the reference image with a fixed sentence group for the action (\cref{sec:benchmarks}). The caption of the waving case in \cref{fig:sample_outputs} reads as follows; the first five sentences describe the image and the remaining ones the action.

\noindent
\begin{minipage}[t]{0.42\textwidth}
  \vspace{0pt}\small\raggedright
  A young woman with long, dark brown hair stands centered, wearing a white ribbed turtleneck crop top and beige button-front pants. Her hands are not visible, likely at her sides. The background is a softly blurred natural setting with green foliage and white blossoms. Lighting is even and diffused, highlighting her neutral expression and the clean lines of her attire. The framing is a medium shot, capturing her from the waist up. One hand rises to shoulder height and waves side to side toward the camera in a moderate, smooth, fluid motion, while the other hand stays relaxed in its initial position. The facial expression turns happy with a gentle smile and steady eye contact. The head and body stay in their initial pose with only subtle movement. No object interaction occurs. The overall motion is moderate and friendly, like greeting the viewer.

  The action sentences of the other rows are, in shortened form: for talking (first and last rows), ``The lips move naturally in clear sync with the speech while the body stays still with only subtle, smooth movements \ldots''; for holding or using an object, ``The holding hand lifts the open folding hand fan slightly upward in a moderate, smooth, fluid motion, the gaze drops to it briefly, and then it is lowered back to its initial position \ldots''; and for expressive talking, ``A person delivering speech with expressive and engaging body movement, showing clear enthusiasm and lively rhythm while remaining controlled and natural''. The three actions not shown in \cref{fig:sample_outputs} use, in shortened form: for making a heart sign, ``One hand rises toward the camera in a moderate, smooth, fluid motion and forms a Korean finger heart at chest level \ldots''; for making a V sign, ``One hand rises in a moderate, smooth, fluid motion and forms a V sign near the cheek \ldots''; and for nodding, ``The head nods clearly and rhythmically, tilting downward and back up several times \ldots''.
\end{minipage}\hfill
\begin{minipage}[t]{0.55\textwidth}
  \vspace{0pt}\centering
  \captionsetup{type=figure}
  \includegraphics[width=\linewidth]{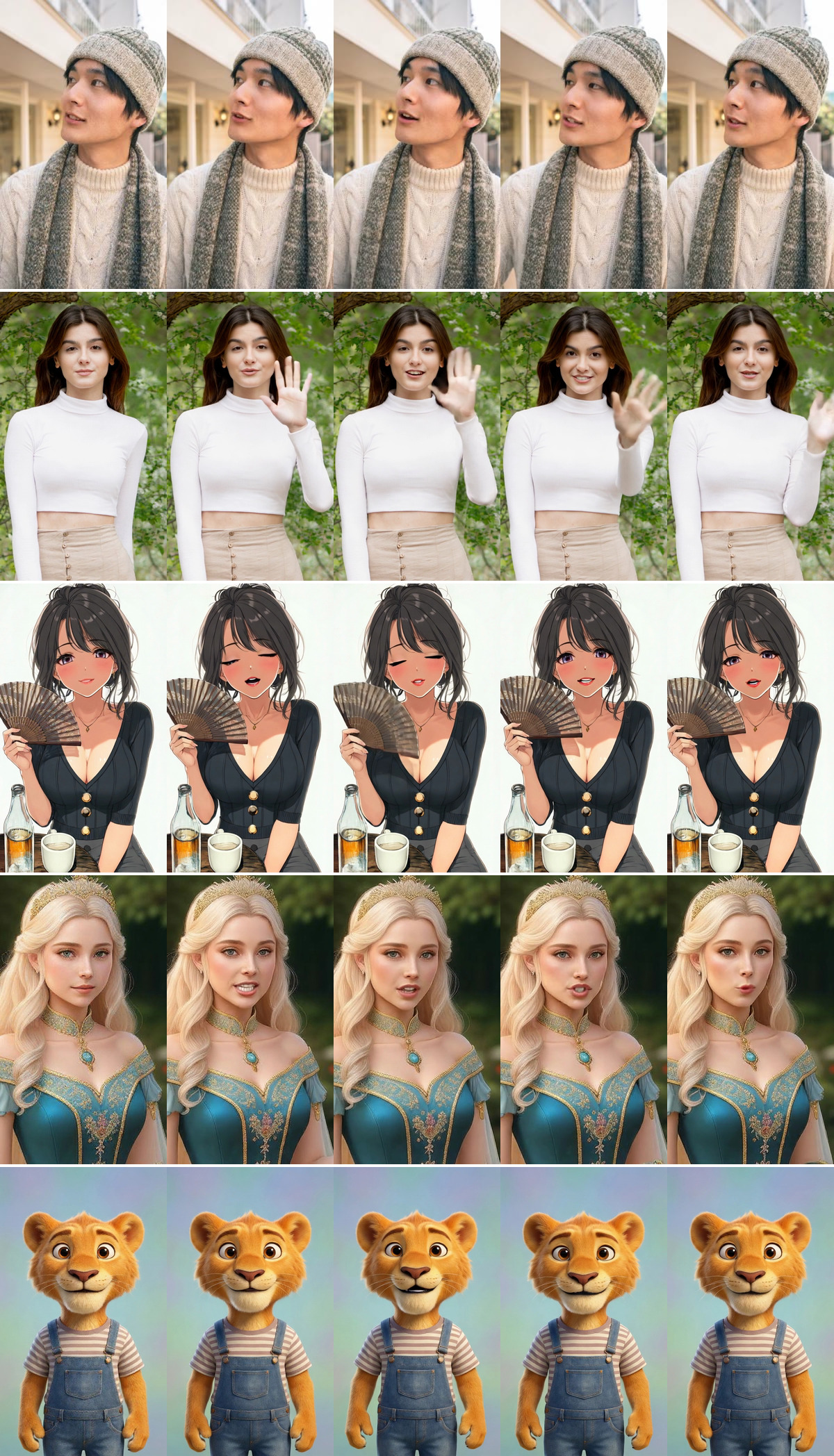}
  \caption{Outputs of the final \baram{} model in the serving configuration on five cases of the action-prompt set, at 0, 2, 4, 6 and 8~s. From top to bottom: talking on an outfit edit and waving on photorealistic references, holding or using an object and expressive talking on stylized portraits, and talking on an animal character.}
  \label{fig:sample_outputs}
\end{minipage}\par

\FloatBarrier
\subsection{Additional Qualitative Comparisons}
\label{sec:additional_qualitative}
\begin{figure}[htbp]
  \centering
  \includegraphics[width=\textwidth]{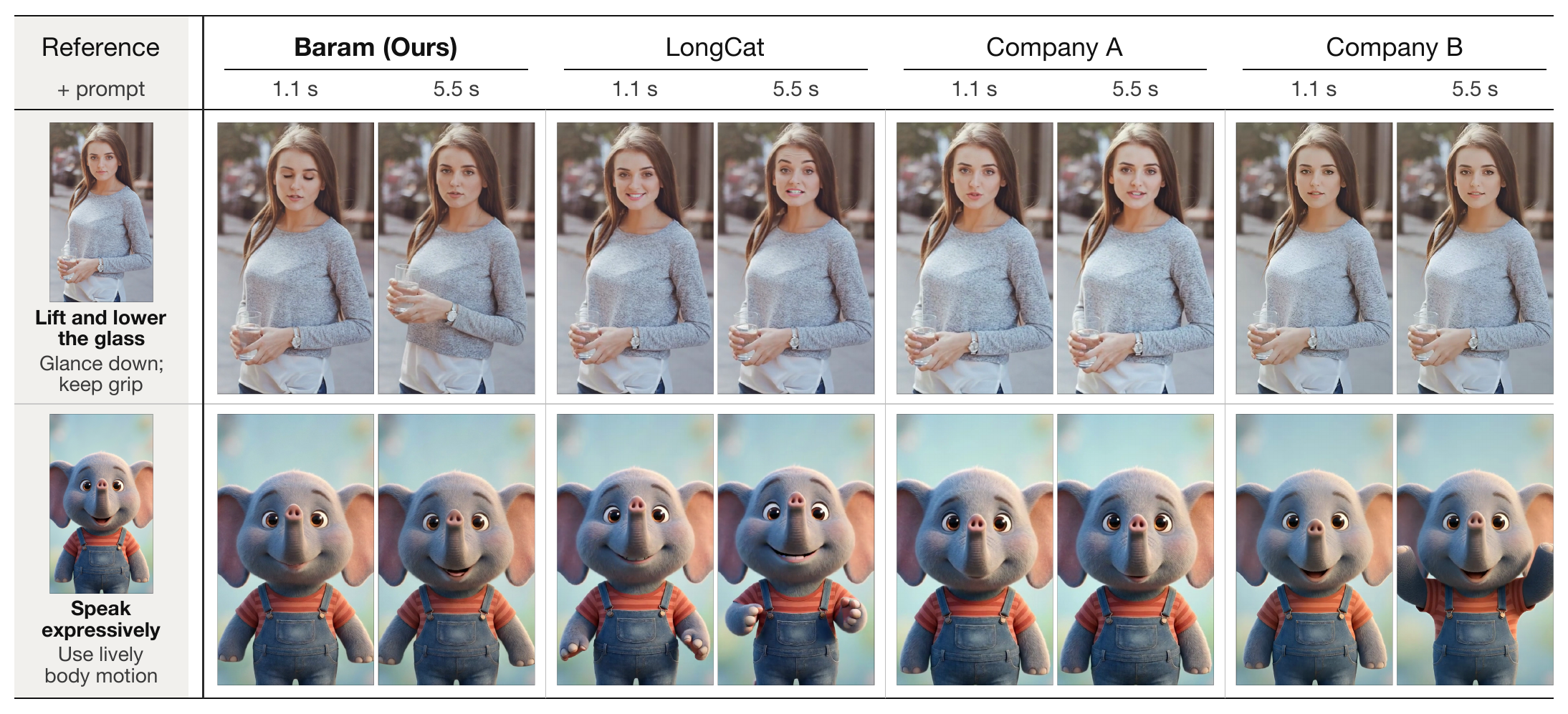}
  \caption{Qualitative comparison at 1.1 and 5.5\,s. Top: \baram{} raises and lowers the glass; the other systems keep it fixed. Bottom: \baram{} and LongCat-Video-Avatar combine speech articulation with natural body motion. Company~B moves its body without speech articulation, whereas Company~A speaks while its body remains still. Similar patterns are observed in additional animated-character cases; see the comparison videos and the further cases of this section.}
  \label{fig:qualitative_comparison}
\end{figure}

\Cref{fig:qualitative_comparison} compares the four systems on two cases. We provide five additional baseline cases, covering stylized and photorealistic human characters and animal characters, and four cases of the synthetic-data comparison. These case-level illustrations complement the aggregate evaluation. The figures of this section are taken from the comparison videos listed below, except the \baram{} frames of the bottom case of \cref{fig:qualitative_comparison} (see the note on that case below); the videos show the continuous motion and speech that sparse frames cannot convey. Frames within each case use the same playback times, rather than aligned action or phoneme phases. Company~B does not take the input speech and generates its own voice.

\begin{figure}[htbp]
  \centering
  \includegraphics[width=0.85\textwidth]{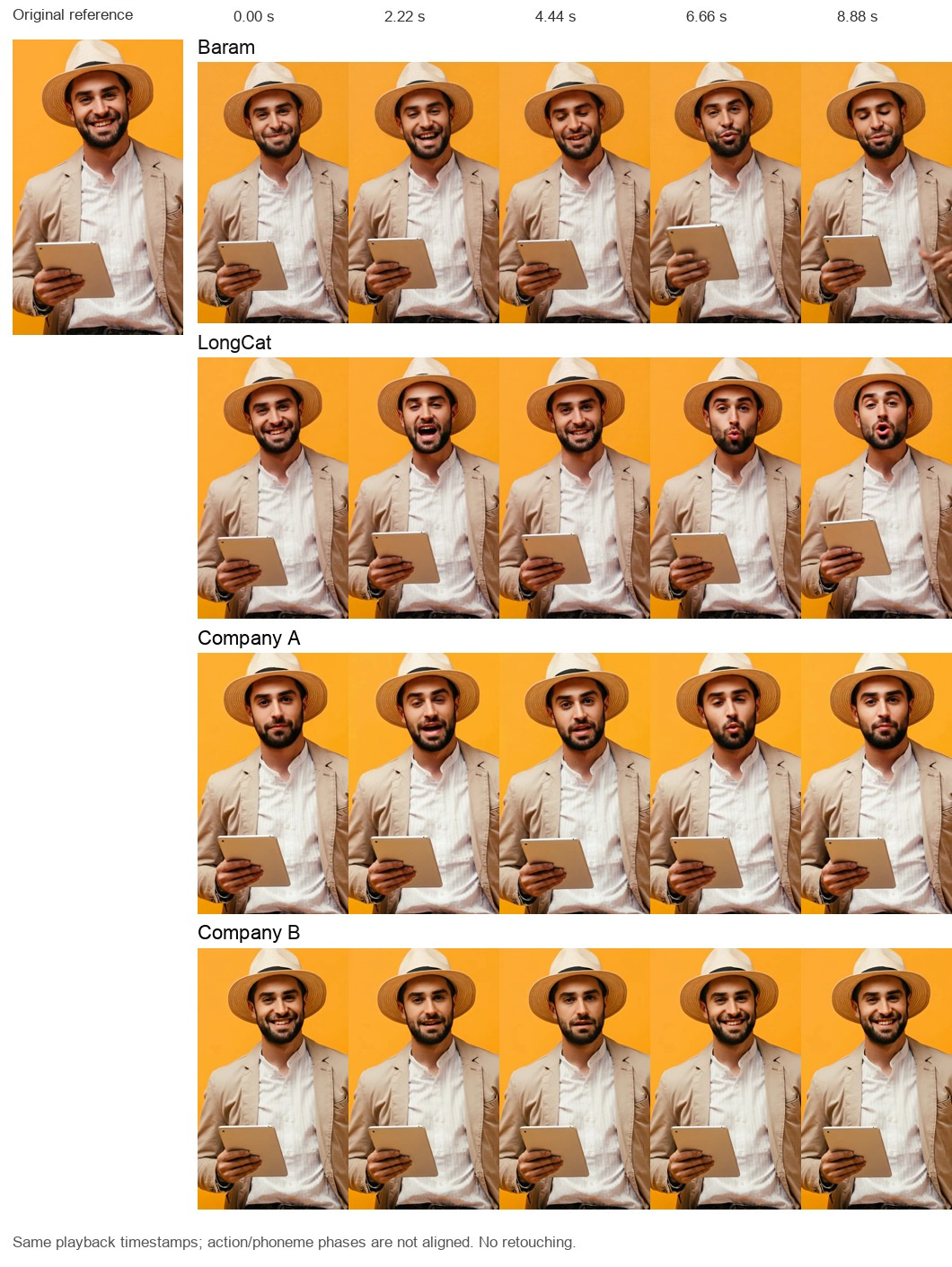}
  \caption{A photorealistic person holding a tablet. Company~A also moves the body, but the transitions look unnatural in the video. Rows are \baram{}, LongCat-Video-Avatar, Company~A, and Company~B; the original reference is at left and playback times are printed above the frames. Video: \texttt{baseline\_comparison\_7cases.mp4}, from 0:14.}
  \label{fig:additional_qualitative_1}
\end{figure}

\begin{figure}[htbp]
  \centering
  \includegraphics[width=0.85\textwidth]{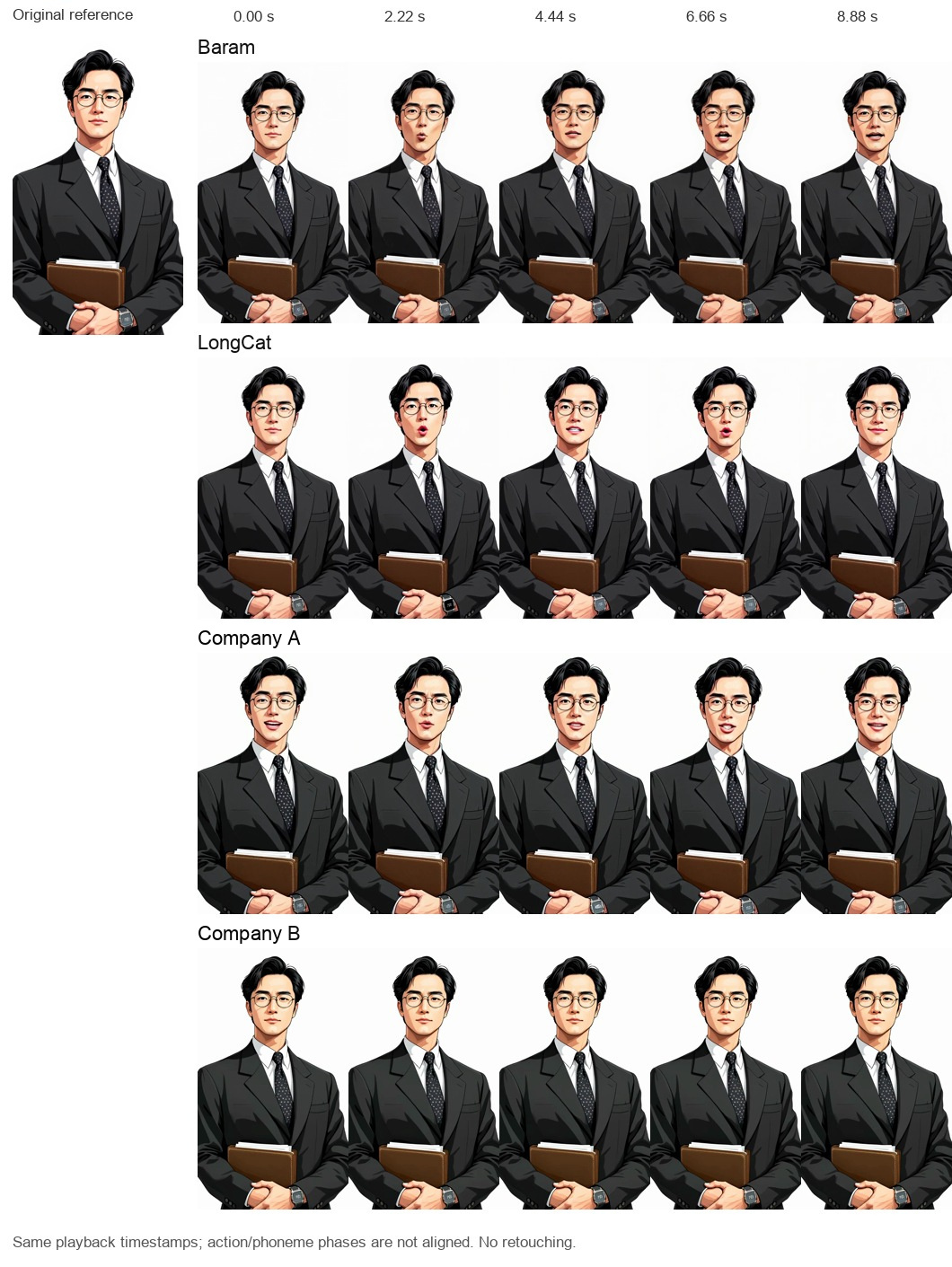}
  \caption{A stylized human speaking case, included to compare facial animation and body motion beyond animal characters. Rows are \baram{}, LongCat-Video-Avatar, Company~A, and Company~B; the original reference is at left and playback times are printed above the frames. Video: \texttt{baseline\_comparison\_7cases.mp4}, from 0:26.}
  \label{fig:additional_qualitative_2}
\end{figure}

\begin{figure}[htbp]
  \centering
  \includegraphics[width=0.85\textwidth]{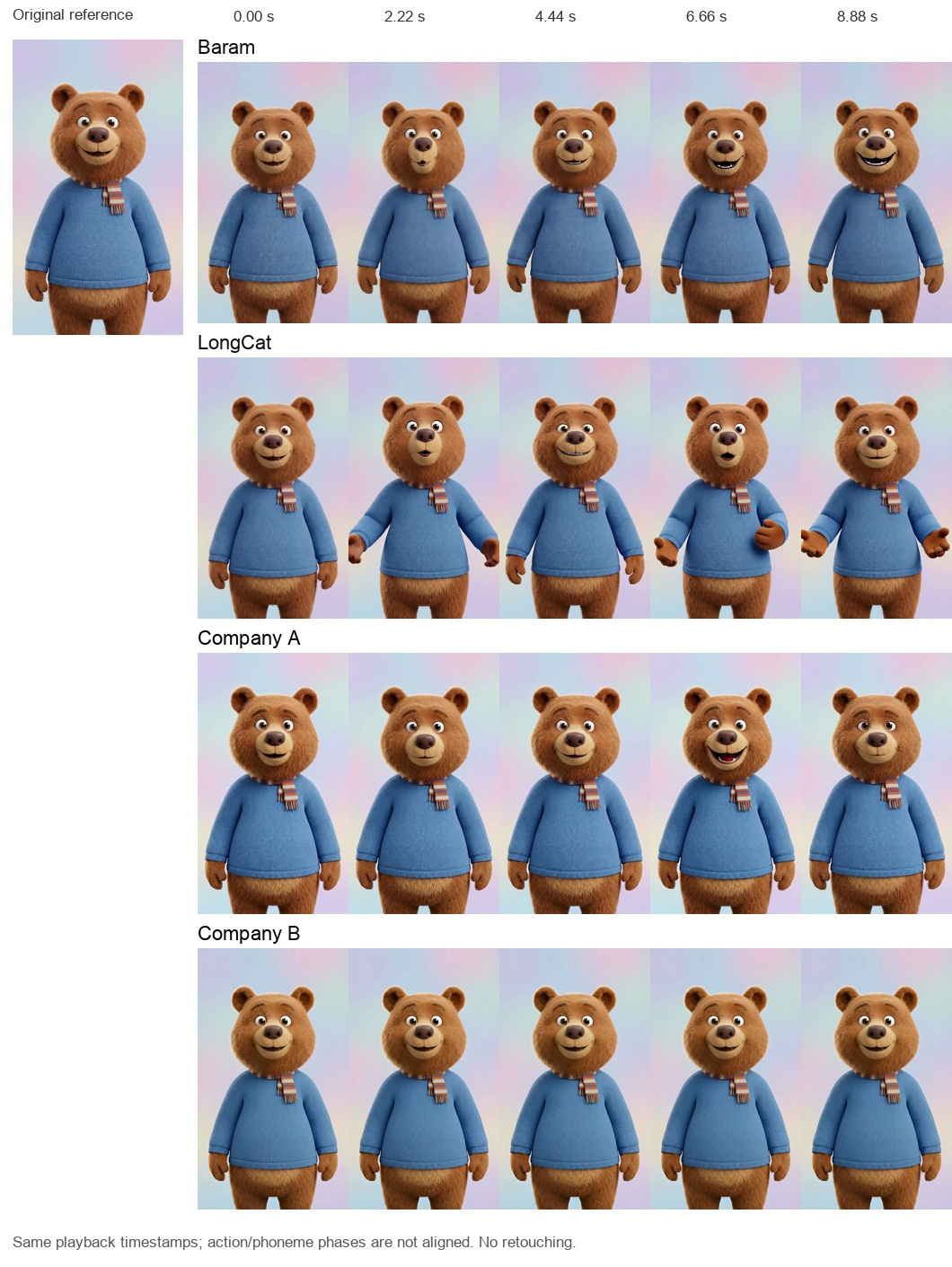}
  \caption{An animated bear with an active-motion prompt. Speech-related facial motion and the amount of body motion are best judged from the video. Rows are \baram{}, LongCat-Video-Avatar, Company~A, and Company~B; the original reference is at left and playback times are printed above the frames. Video: \texttt{baseline\_comparison\_7cases.mp4}, from 0:35.}
  \label{fig:additional_qualitative_3}
\end{figure}

\begin{figure}[htbp]
  \centering
  \includegraphics[width=0.85\textwidth]{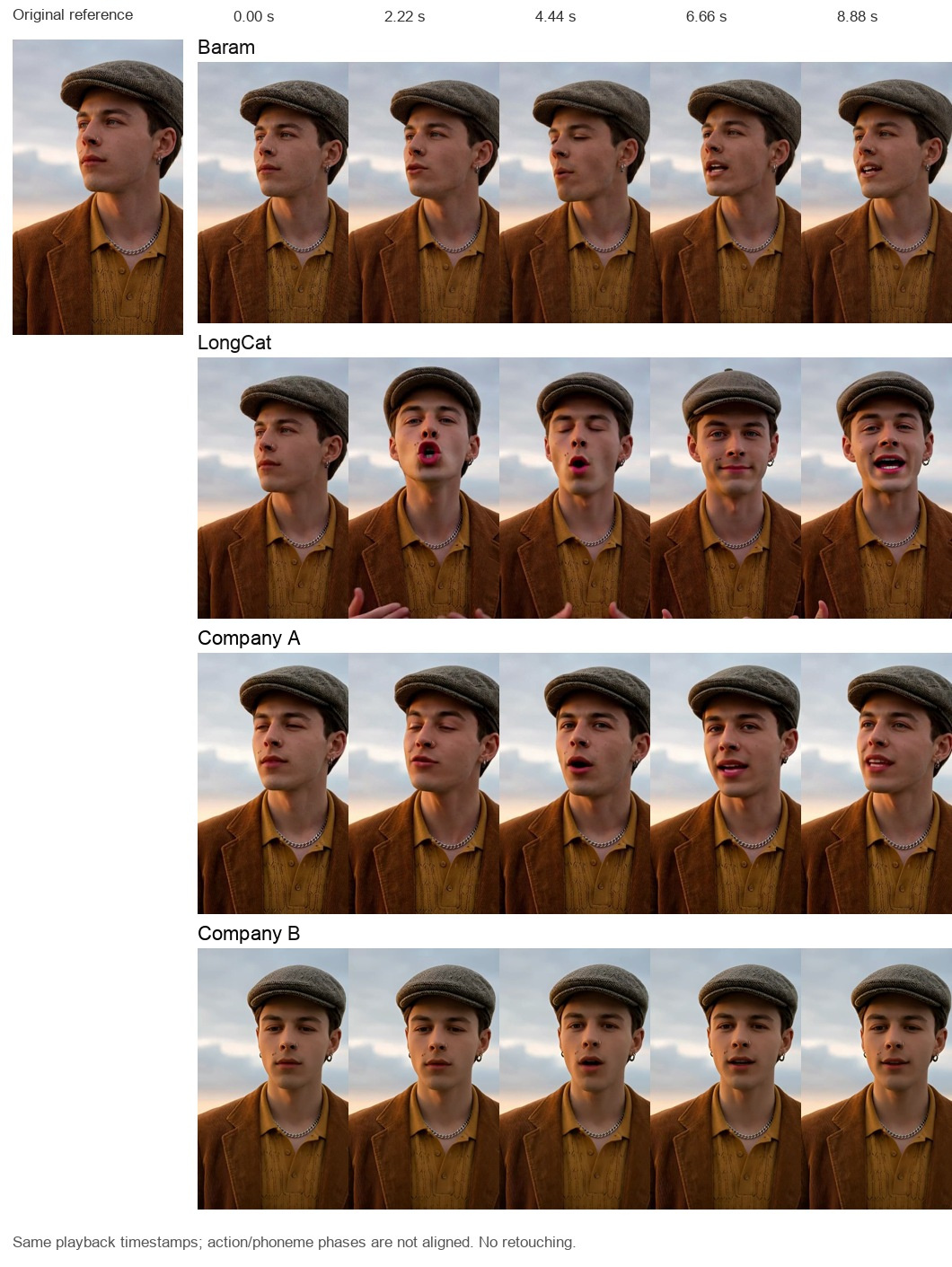}
  \caption{A photorealistic person in a clothing variant. In the video, LongCat-Video-Avatar shows abrupt local appearance changes, particularly in lip color. Rows are \baram{}, LongCat-Video-Avatar, Company~A, and Company~B; the original reference is at left and playback times are printed above the frames. Video: \texttt{baseline\_comparison\_7cases.mp4}, from 0:44.}
  \label{fig:additional_qualitative_4}
\end{figure}

\begin{figure}[htbp]
\centering
\includegraphics[width=0.85\textwidth]{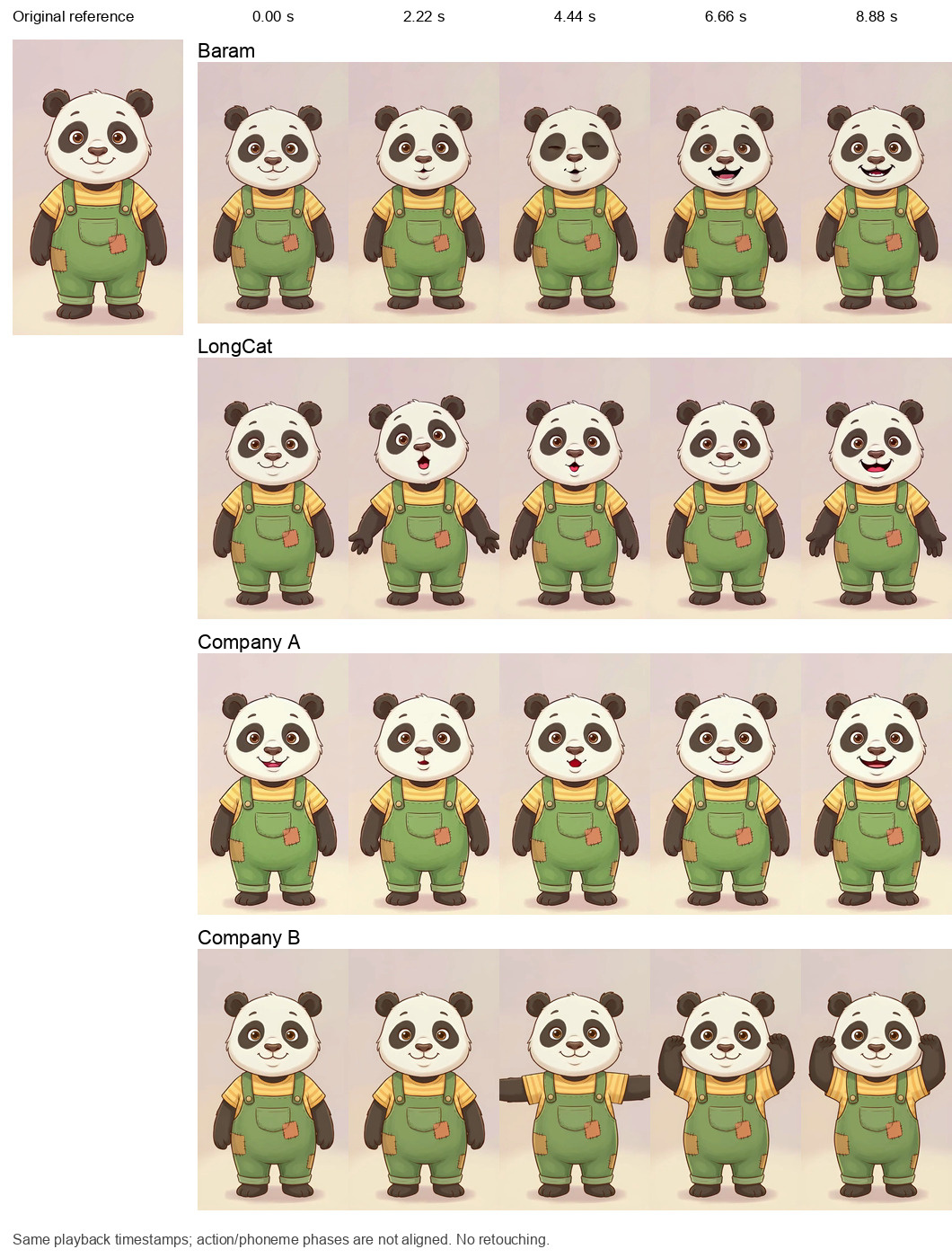}
\caption{An animated panda speaking case. In these frames, \baram{} and LongCat-Video-Avatar articulate the speech and LongCat-Video-Avatar also moves the arms, the body of Company~A stays still, and Company~B raises its arms without clear speaking motion. These are case-specific visual observations. Rows are \baram{}, LongCat-Video-Avatar, Company~A, and Company~B; the original reference is at left and playback times are printed above the frames. Video: \texttt{baseline\_comparison\_7cases.mp4}, from 0:56.}
\label{fig:additional_qualitative_5}
\end{figure}

\begin{figure}[htbp]
\centering
\includegraphics[width=\textwidth]{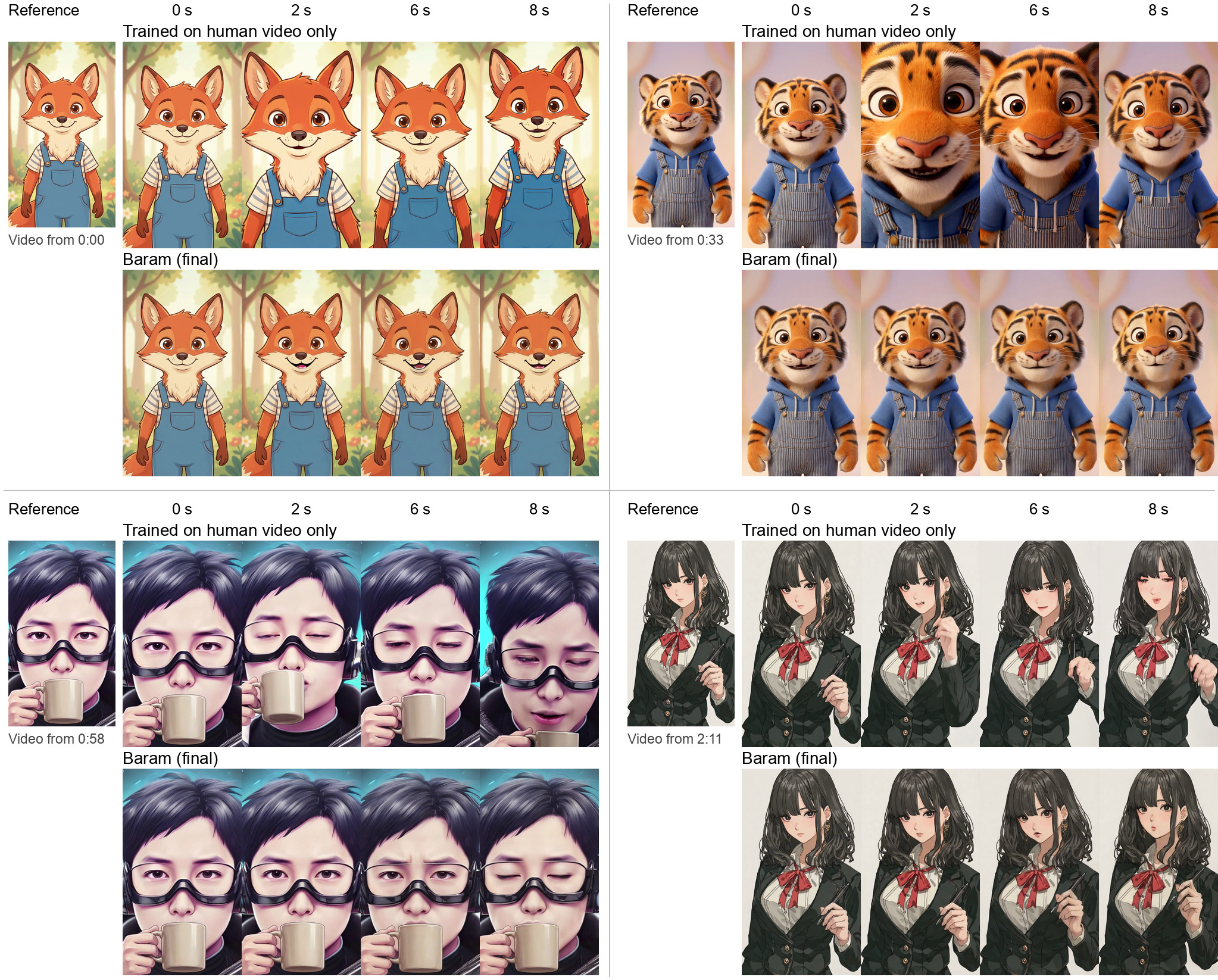}
\caption{Four cases of \texttt{synthetic\_data\_comparison\_20cases.mp4} at 0, 2, 6 and 8~s: two animal characters (top) and two stylized human characters (bottom). For each case, the upper row is the model trained on human video only and the lower row the final \baram{} model, whose training includes the synthetic corpus of \cref{sec:data_synthetic}; the start time of the case in the video is printed under its reference. On the two animal characters the model trained on human video only zooms in on the face (at 2~s, and also at 6~s on the second), and on the first stylized human its framing drifts by 8~s, while the final model keeps the framing of the reference in all four cases; on the second stylized human the two models differ less in these frames. The cases were chosen to show this difference, and the two models also differ in training resolution and schedule, so the figure is not a controlled synthetic-data ablation.}
\label{fig:synthetic_comparison}
\end{figure}

\paragraph{Comparison videos.}
The videos correspond to the figures as follows.
\begin{itemize}
  \item \texttt{baseline\_comparison\_7cases.mp4}: seven baseline comparisons in one video. In order: the two cases of \cref{fig:qualitative_comparison} (top from 0:00, bottom from 0:07), and the cases of \cref{fig:additional_qualitative_1,fig:additional_qualitative_2,fig:additional_qualitative_3,fig:additional_qualitative_4,fig:additional_qualitative_5} (from 0:14, 0:26, 0:35, 0:44 and 0:56).
  \item \texttt{synthetic\_data\_comparison\_20cases.mp4}: the audio-enabled comparison referred to in \cref{sec:data_synthetic}. It shows twenty stylized cases: eighteen drawn at random from the stylized-human and animal cases of the evaluation set, and the two cases of \cref{fig:human_only_failure}. Each case is rendered by a model trained on human video only (an earlier audio-conditioned base model for the evaluation cases, and the 540p causal student of \cref{fig:human_only_failure} for its two cases) and by the final \baram{} model, whose training includes the synthetic corpus of \cref{sec:data_synthetic}. For these videos the final model runs in BF16 without the FP8, compilation and CUDA-graph optimizations of the serving configuration, keeps the recovery schedule, and applies the speech attention mask over the whole frame. The two sides also differ in training resolution and schedule, so the comparison is not a controlled synthetic-data ablation. \Cref{fig:synthetic_comparison} shows four of its cases.
\end{itemize}
Each of the seven cases of the baseline video places the reference and the four systems side by side, highlights the action of the text prompt, named and shortened as in \cref{sec:appendix_samples} (all four systems receive the same caption), and plays the input speech; each case lasts as long as the speech, except the two cases of \cref{fig:qualitative_comparison}, which are cut at 7~s. The labels give the transformer parameters of \baram{} and LongCat-Video-Avatar and their generation speed in frames per second, 25~fps divided by the single-stream RTF on one H100 (0.293 and 17.40; \cref{sec:serving}). In the elephant case of the video, \baram{} is rendered with the speech attention mask over the whole frame, because face detection on this stylized reference placed the mask on an ear; the \baram{} frames of \cref{fig:qualitative_comparison} (bottom) are rendered with the detected mask.

\FloatBarrier
\subsection{Precision and Short-Clip Quality}
\label{sec:appendix_precision_quality}
We generated the same 282 cases with each of three serving configurations, matching the reference image, speech, prompt, seed and frame count.\footnote{The selective NVFP4 and BF16 clips were generated on B300. The FP8 reference clips were generated on H100.} All three configurations reused K/V. On B300, switching from BF16 to selective NVFP4 reduced mean ID-sim by 0.007 and brightness drift by 0.091. The 95\% interval for the GMI difference included zero. In the comparison with H100 FP8, both the hardware and the precision change (\cref{tab:nvfp4_quality}).

\begin{table}[H]
  \centering\small
  \caption{Serving precision on matched short clips. Means use the cases valid in all three configurations. Differences are B300 NVFP4 minus the indicated configuration, with paired 95\% bootstrap intervals.}
  \label{tab:nvfp4_quality}
  \setlength{\tabcolsep}{1.6pt}
  \begin{tabular}{@{}lr rrr ll@{}}
    \toprule
    & & \multicolumn{3}{c}{Mean} & \multicolumn{2}{c}{Paired difference [95\% interval]} \\
    \cmidrule(lr){3-5}\cmidrule(l){6-7}
    Metric & $n$ & H100 FP8 & B300 BF16 & B300 NVFP4 & vs.\ B300 BF16 & vs.\ H100 FP8 \\
    \midrule
    ID-sim & 258 & 0.816 & 0.815 & 0.808 & $-0.007\;[-0.009, -0.005]$ & $-0.008\;[-0.010, -0.005]$ \\
    Aesthetic & 282 & 0.653 & 0.653 & 0.653 & $+0.0001\;[-0.0010, +0.0012]$ & $+0.0003\;[-0.0010, +0.0015]$ \\
    Imaging & 282 & 0.733 & 0.733 & 0.733 & $-0.00063\;[-0.00116, -0.00014]$ & $-0.00057\;[-0.00111, -0.00003]$ \\
    GMI & 282 & 0.405 & 0.431 & 0.436 & $+0.005\;[-0.010, +0.021]$ & $+0.031\;[+0.012, +0.052]$ \\
    Brightness drift & 282 & 0.363 & 0.459 & 0.368 & $-0.091\;[-0.112, -0.070]$ & $+0.005\;[-0.015, +0.025]$ \\
    Anatomy & 258 & 0.841 & 0.844 & 0.840 & $-0.004\;[-0.012, +0.004]$ & $-0.001\;[-0.013, +0.011]$ \\
    Sync-C & 255 & 8.463 & 8.479 & 8.439 & $-0.039\;[-0.068, -0.010]$ & $-0.023\;[-0.056, +0.009]$ \\
    Sync-D & 255 & 7.160 & 7.152 & 7.165 & $+0.013\;[-0.013, +0.040]$ & $+0.005\;[-0.024, +0.035]$ \\
    Dynamic degree & 282 & 0.326 & 0.294 & 0.262 & --- & --- \\
    \bottomrule
  \end{tabular}
  \par\smallskip\footnotesize Paired counts equal $n$ except for Sync-C (256, 255), Sync-D (256, 255). Counts are given in column order.
\end{table}